\documentclass{article} 
\usepackage{iclr2027_conference,times}

\usepackage{amsmath,amsfonts,bm}

\def\eqref#1{equation~\ref{#1}}

\def\1{\bm{1}}

\DeclareMathAlphabet{\mathsfit}{\encodingdefault}{\sfdefault}{m}{sl}
\SetMathAlphabet{\mathsfit}{bold}{\encodingdefault}{\sfdefault}{bx}{n}

\usepackage{amsthm}
\theoremstyle{definition}
\newtheorem{definition}{Definition}
\newtheorem{proposition}{Proposition}

\usepackage{hyperref}
\usepackage{url}
\usepackage{xurl} 
\usepackage{graphicx}
\usepackage{booktabs}
\usepackage{placeins} 
\usepackage{array,longtable,colortbl}
\usepackage{letltxmacro}
\LetLtxMacro{\mageLatinSelectfont}{\selectfont}
\usepackage{CJKutf8}
\LetLtxMacro{\mageCJKSelectfont}{\selectfont}
\LetLtxMacro{\selectfont}{\mageLatinSelectfont}
\newenvironment{mageJapanese}{\LetLtxMacro{\selectfont}{\mageCJKSelectfont}\begin{CJK*}{UTF8}{min}}{\end{CJK*}}
\definecolor{mageErrorRow}{RGB}{255,239,239}
\hypersetup{
    pdftitle={MAGE: Matrix-Weighted Attention Graph Energies for LLM Family Fingerprinting},
    pdfauthor={Taekyun Lee, Chanyeong Jeong, Younho Jin, Hyo-Sung Ahn},
    colorlinks=true,
    linkcolor=cyan,
    citecolor=cyan,
    urlcolor=cyan
}

\title{MAGE: Matrix-Weighted Attention Graph \\Energies for LLM Family Fingerprinting}

\author{Taekyun Lee, Chanyeong Jeong, Younho Jin \& Hyo-Sung Ahn\thanks{Corresponding author.} \\
Department of Mechanical and Robotics Engineering\\
Gwangju Institute of Science and Technology (GIST)\\
Jeonnam-Gwangju 61005, Korea\\
\texttt{\{masca3027,hana2036,younho2436\}@gm.gist.ac.kr}\\
\texttt{hyosung@gist.ac.kr}
}

\iclrfinalcopy 
\begin{document}

\maketitle
\lhead{Preprint} 

\begin{abstract}
Limited transparency in large language model (LLM) development motivates provenance analysis to distinguish independently developed models from derivatives.
We introduce Matrix-weighted Attention Graph Energies (MAGE), a framework for extracting attention metrics that can be used as model fingerprints.
MAGE represents self-attention as a matrix-weighted graph, with tokens as nodes and attention-weighted value--output projection matrices as edge weights.
Inspired by this representation and the Laplacian quadratic energy form, we define three attention energy metrics.
Each metric's layerwise profiles show high within-model Pearson correlations across the evaluated prompts.
This consistency despite input-dependent attention supports their use as model fingerprints.
To evaluate the utility of these profiles, we construct a model family classifier that compares the three metrics' z-score-normalized layerwise profiles using Dynamic Time Warping (DTW).
With a fixed bank of 23 reference models from six families, the classifier achieves 25/30 accuracy on models outside the bank.
Separately, predictions for three of four DeepSeek distilled models match their documented Qwen or Llama base lineages rather than their DeepSeek product identity.
We also evaluate robustness under LoRA-based supervised fine-tuning: the fixed classifier retains correct family predictions for all 32 post-training checkpoints from 8 source models.
These results suggest that MAGE captures consistent attention characteristics across prompts useful for model family identification and base-lineage analysis.
Our code will be available at: \url{https://github.com/piberius0421/mage_llm_fingerprint} after acceptance.
\end{abstract}

\section{Introduction}
\label{sec:introduction}

Limited disclosure of LLM development makes model origins and lineages difficult to verify. OpenAI raised concerns about DeepSeek's potential distillation in 2025, while Anthropic alleged unauthorized distillation by companies including Moonshot AI in 2026 \citep{nellis2025deepseek,anthropic2026distillation}. Publicly released derivatives may also have product identities distinct from their base lineages, motivating the study of model characteristics that can be examined independently of names or developers' accounts.

\begin{figure}[t]
\begin{center}
\includegraphics[width=\linewidth]{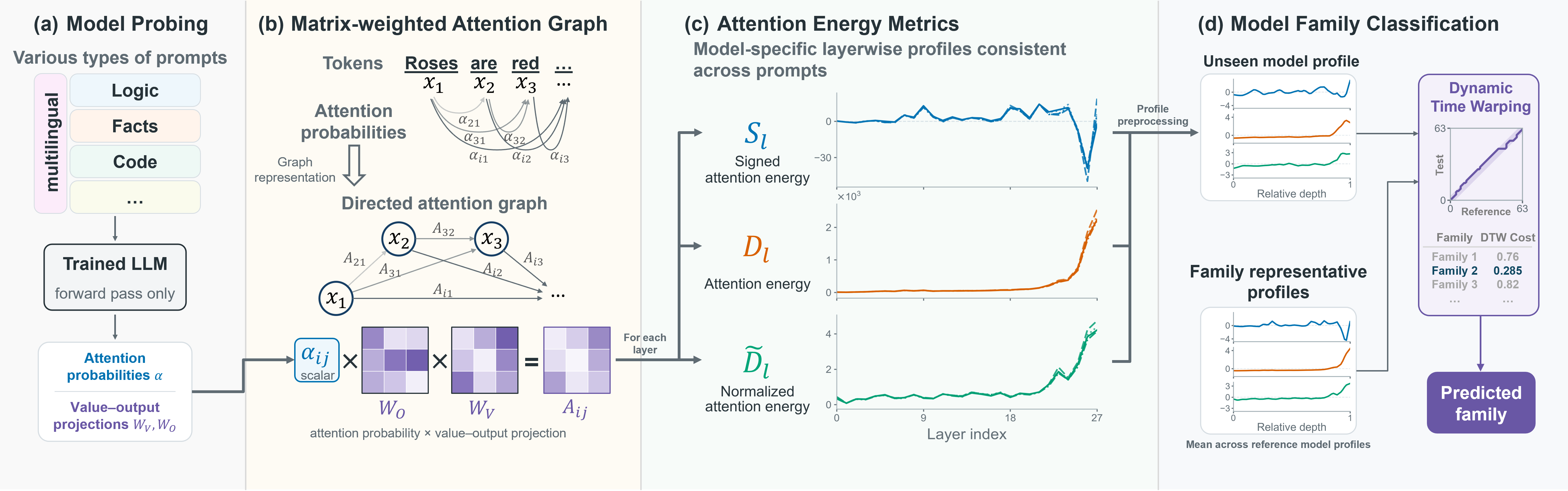}
\end{center}
\caption{Overview of MAGE. (a) Diverse prompts probe a trained LLM via forward passes. (b) Attention probabilities and value--output projections define matrix-weighted edges between token nodes. (c) Three attention energy metrics reveal model-specific layerwise profiles consistent across prompts. (d) DTW matches an unseen model's profile to family representatives for classification.}
\label{fig:mage-overview}
\end{figure}

We examine token interactions in self-attention through a matrix-weighted graph representation. Self-attention aggregates token values according to attention probabilities, admitting a graph interpretation with tokens as nodes and information transfer as weighted edges \citep{vaswani2017attention}. Our central question is whether input-dependent computations reveal recurring structures characteristic of a model. Model family classification provides an application for evaluating the identifying information and utility of these characteristics.

Existing LLM fingerprinting approaches insert identifying signals into models or extract signatures from trained models \citep{xu2024instructional,jin2024proflingo}. We examine internal forward-pass characteristics in models with accessible weights and attention, without inserting fingerprints. \citet{noel2025graph} uses the Dirichlet energy of scalar-weighted attention graphs for hallucination diagnosis; a subsequent study analyzes model-specific spectral fingerprints through attention-graph spectra \citep{noel2026spectral}. These scalar edge weights reflect attention probabilities but do not explicitly incorporate the value projection \(W_V\) and output projection \(W_O\) that transform the transmitted messages.

We introduce Matrix-weighted Attention Graph Energies (MAGE), a framework for extracting attention metrics that can be used as model fingerprints. It represents self-attention as a matrix-weighted graph whose edge weights combine attention probabilities governing token aggregation with value--output projections transforming the transmitted vectors. Inspired by this representation and the Laplacian quadratic energy form, we use quadratic forms to measure differences between token states connected by attention edges. We define three layerwise attention energy metrics---Signed Attention Energy \(S_l\), Attention Energy \(D_l\), and Normalized Attention Energy \(\widetilde{D}_l\)---that aggregate these quantities using attention probabilities as weights. They respectively summarize signed inner products between token state differences and their value--output-projected counterparts, squared magnitudes of the projected differences, and the same squared magnitudes after normalizing each head's projection by its Frobenius norm.

For each prompt's forward pass, we compute the three metrics at every layer to obtain their layerwise profiles. We examine whether the profile shapes recur across prompts and whether similarities extend to models within the same family. Across 23 models evaluated with the same 1,000 diverse prompts, each metric's layerwise profiles generally exhibit high Pearson correlations within the same model. This observation suggests recurring model-specific layerwise structure despite input-dependent attention. Comparisons across models also show a tendency toward within-family similarity and between-family differences.

To evaluate the utility of these characteristics, we combine the three metrics into a layerwise fingerprint vector and construct a model family classifier that compares z-score-normalized profiles using Dynamic Time Warping (DTW). With a fixed bank of 23 reference models, the classifier correctly identifies the families of 25 of 30 models outside the bank. In a separate evaluation, predictions for three of four DeepSeek distilled models match their publicly documented base lineages \citep{deepseek2025modelcard}.

Our contributions are as follows: (1) \textbf{Representation and metrics.} We define three metrics inspired by a matrix-weighted graph representation of self-attention and the Laplacian quadratic energy form. (2) \textbf{Recurring profile characteristics.} We identify recurring layerwise profiles across prompts within a model and similarities among models in the same family. (3) \textbf{Utility evaluation.} We assess the identifying information and scope of the proposed fingerprint through model family classification and base-lineage attribution for distilled models.

\section{Related Work and Research Setting}
\label{sec:background}

\subsection{Relation to Prior Work}
\label{sec:background-fingerprinting}

LLM fingerprinting constructs and verifies identifying signals to analyze model identity, ownership, or provenance \citep{xu2024instructional,jin2024proflingo}. Instructional fingerprinting learns a backdoor associating private-key instructions with responses through lightweight instruction tuning for ownership verification \citep{xu2024instructional}. MergePrint learns fingerprints with pseudo-merged models to support black-box ownership verification after model merging \citep{yamabe2025mergeprint}.

Among approaches extracting signals from existing models, ProFLingo optimizes queries through white-box access without changing the original model's parameters, then tests whether suspect models are derived from it through black-box responses \citep{jin2024proflingo}. HuRef exploits the relative stability of parameter-vector directions during subsequent training, converting quantities invariant to parameter rearrangements into human-readable image fingerprints for base model identification \citep{zeng2024huref}. REEF compares internal representations on shared inputs using centered kernel alignment \citep{zhang2025reef}.

Scalar attention-graph analyses use attention probabilities as edge weights to study token interactions \citep{noel2025graph,noel2026spectral}. MAGE incorporates value--output transformations in these edge weights and defines attention energy metrics inspired by the Laplacian quadratic energy form \citep{trinh2018matrixweighted,trinh2026matrixweightedgraphs}. Further details on related work and the graph-theoretic background for this study are provided in Appendices~\ref{app:detailed-related-work} and~\ref{app:metric-mathematics}, respectively.

\subsection{Research Setting}
\label{sec:background-attention}

We examine the self-attention mechanism in LLMs through a matrix-weighted graph representation, with tokens as nodes and their interactions represented by matrix-valued edge weights.

Let \(x_i^{(l)}\in\mathbb{R}^{C}\) be the column vector for token \(i\) at layer \(l\), and \(X^{(l)}\) the block collecting these vectors, where \(C\) is the model's hidden dimension. Normalized inputs are denoted by \(\bar{X}^{(l)}=\mathcal{N}_l(X^{(l)})\), with token representations \(\bar{x}_i^{(l)}\) and a normalization operation \(\mathcal{N}_l\) such as LayerNorm or RMSNorm \citep{ba2016layernorm,zhang2019rmsnorm}.

For head dimension \(d_h\), \(W_V^{(l,h)}\in\mathbb{R}^{d_h\times C}\) maps tokens into the head's value space, and the column block \(W_O^{(l,h)}\in\mathbb{R}^{C\times d_h}\) of the output projection maps back into token space. Attention probabilities \(\alpha_{ij}^{(l,h)}\ge0\) sum to one over allowed key positions and satisfy \(\alpha_{ij}^{(l,h)}=0\) for \(j>i\) under causal masking. Omitting biases, the attention output is \citep{vaswani2017attention}

\begin{equation}
\label{eq:background-attention-output}
\sum_h\sum_{j\le i}\alpha_{ij}^{(l,h)}
W_O^{(l,h)}W_V^{(l,h)}\bar{x}_j^{(l)}.
\end{equation}

Here, \(\alpha_{ij}^{(l,h)}\) determines aggregation weights between tokens, while \(W_O^{(l,h)}W_V^{(l,h)}\) linearly transforms the transmitted vector information. With \(\bar{x}_i^{(l)}\) as the node state, the directed edge \(j\to i\) therefore carries the matrix weight \(\alpha_{ij}^{(l,h)}W_O^{(l,h)}W_V^{(l,h)}\in\mathbb{R}^{C\times C}\). Query, key, and value definitions and the causal softmax formulation are given in Appendix~\ref{app:token-attention-extraction}.

\section{MAGE: Matrix-Weighted Attention Graph Energies}
\label{sec:mage}

MAGE combines token representations and attention probabilities obtained from a model's forward pass with its value--output projections. Inspired by this matrix-weighted graph representation and the Laplacian quadratic energy form, we define three attention energy metrics.

\subsection{Matrix-Weighted Graph Representation of Self-Attention}
\label{sec:mage-graph}

For the normalized attention input \(\bar{X}^{(l)}\) in Section~\ref{sec:background-attention}, each token is a node, with \(\bar{x}_i^{(l)}\in\mathbb{R}^{C}\) as the state of node \(i\). Denoting the value--output projection of head \(h\) by \(M^{(l,h)}\), we define the matrix-valued edge weight corresponding to information transfer from token \(j\) to token \(i\) as

\begin{equation}
\label{eq:mage-edge-weight}
\begin{aligned}
M^{(l,h)}
&=W_O^{(l,h)}W_V^{(l,h)}\in\mathbb{R}^{C\times C},\\
A_{ij}^{(l,h)}\bigl(\bar{X}^{(l)}\bigr)
&=\alpha_{ij}^{(l,h)}\bigl(\bar{X}^{(l)}\bigr)M^{(l,h)}.
\end{aligned}
\end{equation}

This weight jointly represents the aggregation weight determined by the attention probability and the transformation of vector information through the value--output projection. While \(M^{(l,h)}\) is determined by the model's weights, \(A_{ij}^{(l,h)}\) depends nonlinearly on the input through the attention probability. For grouped-query attention, let \(g(h)\) denote the KV head corresponding to head \(h\), and use \(M^{(l,h)}=W_O^{(l,h)}W_V^{(l,g(h))}\). For standard multi-head attention, \(g(h)=h\).

When token \(i\) attends to token \(j\), information flows in the direction \(j\to i\), and the causal mask imposes \(\alpha_{ij}^{(l,h)}=0\) for \(j>i\). Thus, the representation at each layer and head is an input-dependent directed matrix-weighted attention graph. Hereafter, we omit the input argument \(\bar{X}^{(l)}\) from \(A_{ij}^{(l,h)}\) and \(\alpha_{ij}^{(l,h)}\).

\subsection{Attention Energy Metrics}
\label{sec:mage-metrics}

The Laplacian quadratic energy form in Appendix~\ref{sec:background-graphs} measures differences between connected node states using matrix weights \citep{trinh2018matrixweighted,trinh2026matrixweightedgraphs}. Inspired by this edgewise quadratic form, we aggregate contributions from token state differences \(d_{ij}^{(l)}=\bar{x}_i^{(l)}-\bar{x}_j^{(l)}\) along the directed edges of the attention graph. Its edge weights may be asymmetric, and their symmetric parts can have positive and negative eigenvalues. We therefore define a signed metric using the original weights and a nonnegative metric using a positive semidefinite weight construction.

\begin{definition}[Attention Energy Metrics]
\label{def:mage-1}
For the token state differences and edge weights above, define the following three metrics.

\noindent\textbf{(i) Signed Attention Energy \(S_l\).}
\begin{equation}
\label{eq:mage-signed-energy}
S_l
=\frac{1}{HT}\sum_{h,i,j}
\bigl(d_{ij}^{(l)}\bigr)^\top
\operatorname{sym}\!\bigl(A_{ij}^{(l,h)}\bigr)
d_{ij}^{(l)}.
\end{equation}

\noindent\textbf{(ii) Attention Energy \(D_l\).}
\begin{equation}
\label{eq:mage-attention-energy}
\begin{aligned}
B_{ij}^{(l,h)}
&=\alpha_{ij}^{(l,h)}
\bigl(M^{(l,h)}\bigr)^\top M^{(l,h)}\succeq0,\\
D_l
&=\frac{1}{HT}\sum_{h,i,j}
\bigl(d_{ij}^{(l)}\bigr)^\top B_{ij}^{(l,h)}d_{ij}^{(l)}
=\frac{1}{HT}\sum_{h,i,j}\alpha_{ij}^{(l,h)}
\bigl\|M^{(l,h)}d_{ij}^{(l)}\bigr\|_2^2.
\end{aligned}
\end{equation}

\noindent\textbf{(iii) Normalized Attention Energy \(\widetilde{D}_l\).}
\begin{equation}
\label{eq:mage-normalized-energy}
\begin{aligned}
\widetilde{M}^{(l,h)}
&=\frac{M^{(l,h)}}{\|M^{(l,h)}\|_F+\epsilon},\\
\widetilde{D}_l
&=\frac{1}{HT}\sum_{h,i,j}\alpha_{ij}^{(l,h)}
\bigl\|\widetilde{M}^{(l,h)}d_{ij}^{(l)}\bigr\|_2^2,
\end{aligned}
\end{equation}

where \(T\) is the number of tokens in the analyzed sequence, \(H\) is the number of query heads in layer \(l\), and the sums range over \(h=1,\ldots,H\) and \(i,j=1,\ldots,T\). Here, \(\operatorname{sym}(A)=(A+A^\top)/2\), and \(\epsilon>0\) is a constant for numerical stability, set to \(10^{-12}\) in our implementation. The factor \(1/(HT)\) averages attention-weighted terms over query tokens and heads. Masked pairs and self-loops contribute zero through \(\alpha_{ij}^{(l,h)}=0\) and \(d_{ii}^{(l)}=0\), respectively.

\end{definition}

Since \(d^\top A d=d^\top\operatorname{sym}(A)d\), \(S_l\) aggregates attention-weighted inner products between token state differences and their value--output-projected counterparts and can be positive, negative, or zero. \(D_l\ge0\) measures the projected squared magnitudes, including projection scale. \(\widetilde{D}_l\ge0\) uses the same token state differences and attention probabilities after headwise Frobenius normalization to reduce head-specific scale effects. Detailed descriptions and interpretations of the three metrics are provided in Appendices~\ref{app:signed-energy}--\ref{app:normalized-energy}.

For each head, define the attention-weighted second moment of token state differences as
\begin{equation}
\label{eq:mage-input-moment}
\Sigma^{(l,h)}
=\frac{1}{T}\sum_{i,j}\alpha_{ij}^{(l,h)}
d_{ij}^{(l)}\bigl(d_{ij}^{(l)}\bigr)^\top
\in\mathbb{R}^{C\times C}.
\end{equation}
This matrix is computed from the token representations and attention probabilities of each prompt.

\begin{proposition}[Projection--Input Form]
\label{prop:projection-input}
The three metrics in Definition~\ref{def:mage-1} satisfy, with \(\Sigma^{(l,h)}\succeq0\),
\begin{equation}
\label{eq:mage-trace-form}
\begin{aligned}
S_l
&=\frac{1}{H}\sum_h
\operatorname{tr}\!\left(M^{(l,h)}\Sigma^{(l,h)}\right),\\
D_l
&=\frac{1}{H}\sum_h
\operatorname{tr}\!\left(
\bigl(M^{(l,h)}\bigr)^\top M^{(l,h)}\Sigma^{(l,h)}
\right),\\
\widetilde{D}_l
&=\frac{1}{H}\sum_h
\frac{\operatorname{tr}\!\left(
\bigl(M^{(l,h)}\bigr)^\top M^{(l,h)}\Sigma^{(l,h)}
\right)}
{\bigl(\|M^{(l,h)}\|_F+\epsilon\bigr)^2}.
\end{aligned}
\end{equation}
For a head with \(M^{(l,h)}\ne0\) and \(\Sigma^{(l,h)}\ne0\), let
\begin{equation}
\label{eq:mage-scale-direction}
\gamma^{(l,h)}=\frac{\|M^{(l,h)}\|_F^2}{C},
\qquad
\kappa^{(l,h)}
=\frac{C\,\operatorname{tr}\!\left(
\bigl(M^{(l,h)}\bigr)^\top M^{(l,h)}\Sigma^{(l,h)}
\right)}
{\|M^{(l,h)}\|_F^2\operatorname{tr}\!\left(\Sigma^{(l,h)}\right)}.
\end{equation}
Then
\begin{equation}
\label{eq:mage-factorization}
\operatorname{tr}\!\left(
\bigl(M^{(l,h)}\bigr)^\top M^{(l,h)}\Sigma^{(l,h)}
\right)
=\gamma^{(l,h)}
\operatorname{tr}\!\left(\Sigma^{(l,h)}\right)
\kappa^{(l,h)},
\qquad 0\le\kappa^{(l,h)}\le C.
\end{equation}

\end{proposition}

Here, \(\gamma^{(l,h)}\) measures the projection scale, and \(\operatorname{tr}(\Sigma^{(l,h)})\) is the attention-weighted squared magnitude of token state differences. The factor \(\kappa^{(l,h)}\) describes how the directions of these differences align with the projection's directional weighting. This form shows how token state differences and value--output transformations jointly determine the energy at each layer. Appendix~\ref{app:projection-input-proof} provides the proof and the corresponding Frobenius-normalized expression. To provide a reference for interpreting this projection--input relation, Appendix~\ref{app:random-projection-reference} derives the expected energies under an input-independent random projection with zero mean and an isotropic second moment. The expected Signed Attention Energy is zero, while the expected Attention Energy combines projection scale with the attention-weighted squared magnitude of token state differences.

\subsection{Layerwise Fingerprint Construction}
\label{sec:mage-fingerprint}

For each prompt's forward pass, we compute the three metrics at every layer and combine their values at layer \(l\) into a layerwise fingerprint vector:

\begin{equation}
\label{eq:mage-fingerprint}
V_l=\begin{bmatrix}S_l & D_l & \widetilde{D}_l\end{bmatrix}^{\top},
\qquad l=1,\ldots,L,
\end{equation}

where \(L\) is the number of analyzed layers in the model. Each metric's layerwise profile is the sequence of its values in layer order, while \(V_1,\ldots,V_L\) retains all three metrics together. Sections~\ref{sec:prompt-consistency} and~\ref{sec:profile-structure} analyze profile consistency across prompts and profile relationships across models and families.

For the model family classifier, an application of this fingerprint, we interpolate each prompt's profile onto a common depth grid, apply z-score normalization separately to each metric, and average over prompts to obtain a representative model profile. Section~\ref{sec:classifier} describes this preprocessing, the construction of family representatives, and comparison using DTW.

\section{Model Family Identification with MAGE}
\label{sec:classifier}
To evaluate the identifying information in the layerwise profiles, we construct a model family classifier based on the layerwise fingerprint vectors of the three attention energy metrics defined in Section 3. We form family representatives from reference model profiles and identify the family of an unseen model outside the reference bank by comparing its layerwise patterns with each family representative using DTW.

\subsection{Reference Bank and Family Representatives}
\label{sec:reference-bank}

The reference bank comprises 23 models: four Llama, five Qwen, four Gemma, four SmolLM2, four Pythia, and two DeepSeek models. The complete checkpoint list and model specifications are provided in the reference bank table in Appendix~\ref{app:reference-bank}.

To compare models with different numbers of layers on a common basis, we express each prompt's metric profiles in terms of relative depth in \([0,1]\) and linearly interpolate them onto 64 uniformly spaced grid points. We then apply z-score normalization along the depth axis to each metric and average over prompts to obtain a model representative profile containing all three metrics. Family representative profiles are the equally weighted arithmetic means of the model representative profiles within each family. We apply the same preprocessing to unseen models and use a fixed reference bank and fixed family representative profiles for evaluation.

\subsection{Dynamic Time Warping (DTW) Matching}
\label{sec:classifier-dtw}

Because models have different native layer counts, similar peaks or regions of change may appear at neighboring points on the common 64-point depth grid due to differences in the original profiles, layer resolutions, and interpolation. We compare layerwise patterns using Dynamic Time Warping (DTW), which allows local positional shifts while preserving layer order \citep{sakoe1978dynamic}.

Let \(Q\) denote the representative profile of an unseen model and \(C_f\) that of family \(f\). At each grid point, we combine the three metric values into a three-component vector. DTW aligns these vector sequences using one shared path, with squared Euclidean distance as the local cost. Along an order-preserving path connecting the start and end points, we limit the difference between matched grid indices to at most three to prevent excessive depth warping. Denoting the minimum accumulated local cost over admissible paths by \(\mathcal{D}_{\mathrm{DTW}}(Q,C_f)\), we predict the family from the set of six families \(\mathcal{F}\) as

\begin{equation}
\label{eq:dtw-classification}
\hat{f}=\underset{f\in\mathcal{F}}{\operatorname{arg\,min}}\,
\mathcal{D}_{\mathrm{DTW}}(Q,C_f).
\end{equation}

The DTW recurrence, path conditions, and computational procedure are described in Appendices~\ref{app:dtw-matching}--\ref{app:classification-rule}. Section 5 presents the evaluation protocol and results for the classifier.

\section{Experiments and Analysis}
\label{sec:experiments}

We prepared a set of 1,000 prompts covering diverse languages and purposes (Section~\ref{sec:experimental-setup}). Analysis of these prompts revealed recurring layerwise profile shapes for the three attention energy metrics within the same model (Section~\ref{sec:prompt-consistency}). Comparisons across models also showed a tendency toward within-family similarity and between-family differences (Section~\ref{sec:profile-structure}). We then used a model family classifier constructed from the three metrics to compare classification methods, classify unseen models, evaluate robustness to subsequent model transformations, and attribute the base lineages of distilled models (Sections~\ref{sec:scalar-baseline}--\ref{sec:base-lineage-results}). These evaluations examine the identifying information and utility of the observed layerwise characteristics.

\subsection{Experimental Setup and Evaluation Protocol}
\label{sec:experimental-setup}

For profile analysis, we use the 23 reference models from six families described in Section~\ref{sec:reference-bank}. All models receive the same 1,000 prompts, organized into 12 categories including technical explanation, summarization, translation, coding, and reasoning. The set includes prompts in multiple languages and of varying lengths to ensure input diversity. We extract all three metrics at every layer during a forward pass under a prompt-only protocol, without applying chat templates or generating responses. The reference model list, prompt composition, and extraction settings are provided in Appendices~\ref{app:reference-bank}, \ref{app:prompt-composition}, and~\ref{app:extraction-settings}, respectively.

We measure cross-prompt consistency using Pearson correlation on each model's native layer grid. For comparisons across models and families, we construct representative profiles and compare them using the preprocessing and DTW procedure in Section~\ref{sec:classifier}. Model family classification is evaluated on 30 models outside the fixed reference bank (Table~\ref{tab:unseen-models}, Appendix~\ref{app:evaluation-protocol}). Four DeepSeek distilled models are evaluated separately for attribution to their publicly documented base lineages. The results of these two evaluations are reported in Sections~\ref{sec:family-classification-results} and~\ref{sec:base-lineage-results}, respectively. Hyperparameter sensitivity and computational costs are reported in Appendices~\ref{app:sensitivity} and~\ref{app:runtime}. Prompt budgets and settings for the comparisons and robustness evaluations are specified in the corresponding subsections.

\subsection{Within-Model Profile Consistency across Prompts}
\label{sec:prompt-consistency}

To quantify the consistency of layerwise profile shapes across prompts within a model, we compute Pearson correlations between profiles from distinct prompts for each model and metric. Correlations are computed on the native layer grid without interpolation or DTW alignment. We summarize the 499,500 distinct prompt pairs formed by 1,000 prompts using the median of these Pearson correlations.

\begin{figure}[htbp]
\begin{center}
\includegraphics[width=\linewidth]{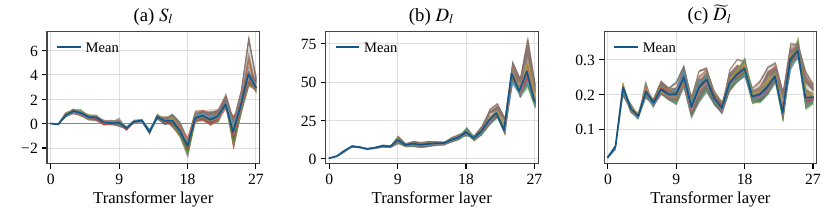}
\end{center}
\caption{Layerwise profiles of attention energy metrics for Llama-3.2-3B across 1,000 prompts on 28 native layers. Thin curves show individual prompts; thick blue curves show their mean.}
\label{fig:prompt-profiles}
\end{figure}

Table~\ref{tab:prompt-correlations} summarizes the median prompt-pair Pearson correlations of the three metrics for example models from each family. Figure~\ref{fig:prompt-profiles} shows the layerwise profiles obtained from 1,000 prompts on the 28 native layers of Llama-3.2-3B. All 23 evaluated models exhibited high median prompt-pair Pearson correlations for all three metrics. These results show that consistent layerwise profile shapes recur within each model across different prompts. Correlation distribution summaries for all models and profiles of example models from the remaining families are provided in Appendices~\ref{app:native-correlations} and~\ref{app:example-profiles}, respectively.

\begin{table}[htbp]
\caption{Median prompt-pair Pearson correlations on native layer grids for one example model per family (499,500 pairs per metric).}
\label{tab:prompt-correlations}
\begin{center}
\begin{tabular}{llrrr}
\toprule
Family & Model & \(S_l\) & \(D_l\) & \(\widetilde{D}_l\) \\
\midrule
Llama & Llama-3.2-3B & 0.9806 & 0.9968 & 0.9843 \\
Qwen & Qwen2.5-1.5B & 0.9814 & 0.9988 & 0.9955 \\
Gemma & Gemma-2-2B & 0.9627 & 0.9765 & 0.9739 \\
SmolLM2 & SmolLM2-1.7B & 0.9596 & 0.9974 & 0.9876 \\
Pythia & Pythia-2.8B & 0.9492 & 0.9958 & 0.9916 \\
DeepSeek & DeepSeek-LLM-7B-Base & 0.9559 & 0.9976 & 0.9912 \\
\bottomrule
\end{tabular}
\end{center}
\end{table}

\FloatBarrier

\subsection{Between-Model and Within-Family Profile Structure}
\label{sec:profile-structure}

To examine relationships between these recurring profiles across models, we use model representative profiles obtained by averaging the preprocessed prompt-level profiles of each of the 23 reference models. We compute pairwise DTW costs between these model profiles and compare each with the six family representatives used by the classifier. The median cost for the 35 within-family model pairs was 0.2181, lower than 1.5207 for the 218 between-family pairs. Although the cost ranges overlapped, models within the same family tended to have more similar layerwise profiles. With each model included in the construction of its own family representative, all 23 models had the lowest cost for their own family. The two heatmaps illustrating these model relationships and family-level structure are provided in Appendix~\ref{app:profile-structure}. Section~\ref{sec:family-classification-results} evaluates identification performance on models outside the reference bank.

\subsection{Comparison of Model-Family Classification Methods}
\label{sec:scalar-baseline}

Motivated by scalar attention-graph analyses and spectral fingerprinting \citep{noel2025graph,noel2026spectral}, we construct a scalar-weighted Dirichlet energy baseline using the preprocessing and DTW classification protocol in Section~\ref{sec:classifier} to assess the contribution of learned value--output projections. The scalar baseline uses the same normalized token representations and attention probabilities as MAGE but replaces the value--output transformation \(M^{(l,h)}\) in \(D_l\) with the identity matrix \(I\). Using the same fixed 100 prompts for the 30 ordinary unseen models and the 23 reference models, the scalar baseline and MAGE correctly classified 22/30 and 24/30 models, respectively. Among the six models misclassified by MAGE, Qwen2.5-3B-Instruct was assigned to SmolLM2 (0.570964), while its true family, Qwen (0.571448), had the second-lowest DTW cost, with a gap of 0.000484. The comparison table and experimental details are provided in Appendices~\ref{app:scalar-baseline-protocol}--\ref{app:scalar-baseline-results}.

To examine how much the static magnitudes of the value--output projections \(W_OW_V\) contribute to MAGE's family classification performance, we perform a weight-only ablation test using only these projections without the attention probabilities \(\alpha_{ij}^{(l,h)}\). We define OV norm as the layerwise profile formed by averaging the headwise Frobenius norms of \(M^{(l,h)}\), and apply the same preprocessing and DTW classification procedure. OV norm obtained 25/30 without prompts or forward passes, but its misclassifications did not overlap with those of MAGE. Definitions and model-level results are provided in Appendix~\ref{app:weight-only}.

We also apply REEF \citep{zhang2025reef} and HuRef's invariant-term cosine similarity (HuRef-ICS; \citealp{zeng2024huref}) to family classification with the same 23-model bank and 30 unseen models. For each method, we average query--reference similarities within each family and select the family with the highest score. REEF obtains 24/30 using a fixed set of 100 prompts, while HuRef-ICS obtains 21/30 using token frequencies from the full Wikipedia corpus and model weights. Table~\ref{tab:baseline-methods} summarizes the inputs and results of each method. Method-specific configurations and model-level results are provided in Appendices~\ref{app:reef-comparison}--\ref{app:huref-comparison}.

\begin{table}[htbp]
\caption{Model-family classification with the same 23 reference models and 30 ordinary unseen models. The scalar baseline and MAGE use the same fixed 100 prompts for every reference and query. REEF uses a fixed set of 100 prompts, HuRef-ICS uses token frequencies from the full Wikipedia corpus and model weights, and OV norm uses projection weights only.}
\label{tab:baseline-methods}
\centering
\begin{tabular}{@{}>{\raggedright\arraybackslash}p{0.25\dimexpr\linewidth-4\tabcolsep\relax}>{\raggedright\arraybackslash}p{0.55\dimexpr\linewidth-4\tabcolsep\relax}>{\raggedright\arraybackslash}p{0.2\dimexpr\linewidth-4\tabcolsep\relax}@{}}
\toprule
Method & Input & Correct / Total \\
\midrule
Scalar baseline (\(M=I\)) & Fixed 100 prompts & 22/30 \\
MAGE & Fixed 100 prompts & 24/30 \\
OV norm & Projection weights; no prompts & 25/30 \\
REEF & Fixed 100 prompts & 24/30 \\
HuRef-ICS & Full Wikipedia token frequencies and model weights & 21/30 \\
\bottomrule
\end{tabular}
\end{table}

\FloatBarrier
\subsection{Unseen Model Family Classification}
\label{sec:family-classification-results}

To assess whether the observed layerwise characteristics also support family identification beyond the reference bank, we classified 30 unseen models from five families while keeping the 23 reference models and six family representative profiles from Section~\ref{sec:classifier} fixed. We predicted one family for each model representative profile constructed from 1,000 prompts. The classifier correctly classified 25 of the 30 unseen models. Table~\ref{tab:misclassification-costs} summarizes the correct predictions by family and the predicted- and ground-truth-family costs for misclassified models. Costs are shown to four decimal places, and ranks are computed before rounding. Among the five misclassified models, the correct family had the second-lowest DTW cost in all cases except Pythia-12B; for Gemma-2-27B, the predicted family Pythia (1.3524) and the correct family Gemma (1.3956) differed by a small cost margin of 0.0432. These results support the utility of the three metrics for family identification beyond the reference bank. The ground-truth and predicted families of all models are provided in Table~\ref{tab:unseen-predictions} (Appendix~\ref{app:family-classification-results}). Sensitivity to prompt budget and composition, DTW window, interpolation grid, metric combination, and normalization is reported in Appendix~\ref{app:sensitivity}.

\begin{table}[t]
\caption{Family-wise accuracy and misclassifications for 30 unseen models using 1,000 prompts. For each error, the table gives the predicted family's minimum DTW cost and the ground-truth family's cost and rank among the six candidate families.}
\label{tab:misclassification-costs}
\centering
\begin{tabular}{@{}>{\raggedright\arraybackslash}p{0.12\dimexpr\linewidth-6\tabcolsep\relax}>{\raggedright\arraybackslash}p{0.14\dimexpr\linewidth-6\tabcolsep\relax}>{\raggedright\arraybackslash}p{0.52\dimexpr\linewidth-6\tabcolsep\relax}>{\raggedright\arraybackslash}p{0.22\dimexpr\linewidth-6\tabcolsep\relax}@{}}
\toprule
Family & Correct / Evaluated & Misclassified model \(\to\) predicted family (cost) & Ground-truth cost (rank) \\
\midrule
Llama & 4/4 & --- & --- \\
Qwen & 8/10 & Qwen2.5-14B \(\to\) DeepSeek (0.4952) & 0.7767 (2) \\
 &  & Qwen2.5-14B-Instruct \(\to\) DeepSeek (0.4829) & 0.7301 (2) \\
Gemma & 9/10 & gemma-2-27b \(\to\) Pythia (1.3524) & 1.3956 (2) \\
SmolLM2 & 2/2 & --- & --- \\
Pythia & 2/4 & pythia-70m \(\to\) Gemma (0.6692) & 1.0696 (2) \\
 &  & pythia-12b \(\to\) Qwen (0.7796) & 1.5698 (5) \\
Overall & 25/30 & --- & --- \\
\bottomrule
\end{tabular}
\end{table}

\subsection{Robustness and Base-Lineage Attribution}
\label{sec:base-lineage-results}

\paragraph{LoRA-SFT robustness.} We applied LoRA-based supervised fine-tuning to eight source models from the Llama and Qwen families using 4,000 instruction--response examples from No Robots and two seeds. LoRA targeted attention and MLP projections, including \(W_V\) and \(W_O\). We merged adapters into the original weights at epochs 1 and 3 and extracted metrics using the same 100 evaluation prompts, which were not used for training. With the pre-training 23-model reference bank and \(S_l+D_l+\widetilde{D}_l\) configuration fixed, correct family predictions were retained for all 32 post-training checkpoints (32/32). Excluding the source checkpoint wherever present in the bank and recomputing family representatives also yielded 32/32. These results demonstrate robustness of family identification under the evaluated LoRA-SFT conditions. Table~\ref{tab:lora-sft-robustness} in Appendix~\ref{app:lora-sft} reports the checkpoint-level predictions.

\paragraph{Quantization robustness.} With the unquantized 23-model reference bank fixed, we evaluated HQQ INT8 and INT4 weight quantization on six models from the Llama, Qwen, and SmolLM2 families using the same 100 prompts. Correct family identification was retained for all six models at both precisions (INT8: 6/6; INT4: 6/6). Quantization settings, extraction checks, and model-level results are provided in Appendix~\ref{app:quantization}.

\paragraph{Distilled-model base-lineage attribution.} According to the model card from \citet{deepseek2025modelcard}, the evaluated DeepSeek distilled models were fine-tuned from Qwen or Llama checkpoints using data generated by DeepSeek-R1. Using the same classifier, we compared the predicted families of four models with their publicly documented base families. As shown in Table~\ref{tab:base-lineage}, the predictions matched the documented base families for three of the four models. DeepSeek-R1-Distill-Qwen-14B was classified as DeepSeek, which had the lowest DTW cost (0.4771), while its documented base family, Qwen (0.7909), had the second-lowest cost among the six families. These results suggest that MAGE can capture characteristics associated with a base family even in models released under a different product identity.

\begin{table}[t]
\caption{Base-lineage attribution for DeepSeek distilled models, with public base families from \citet{deepseek2025modelcard}.}
\label{tab:base-lineage}
\begin{center}
\begin{tabular}{lll}
\toprule
Model & Public base family & MAGE prediction \\
\midrule
DeepSeek-R1-Distill-Qwen-1.5B & Qwen & Qwen \\
DeepSeek-R1-Distill-Qwen-7B & Qwen & Qwen \\
DeepSeek-R1-Distill-Llama-8B & Llama & Llama \\
DeepSeek-R1-Distill-Qwen-14B & Qwen & DeepSeek \\
\bottomrule
\end{tabular}
\end{center}
\end{table}

\subsection{Analysis of the Results}
\label{sec:results-analysis}

The cross-prompt consistency of the three metrics and the similarity of profiles within families suggest that MAGE may capture recurring internal model characteristics despite input variation. We hypothesize that these layerwise profiles can serve as low-dimensional representations summarizing structural properties of model-specific latent spaces. Proposition~\ref{prop:projection-input} expresses the energies through the relation between value--output projections and attention-weighted token state differences. Recurring profiles may emerge when these differences and their transformations have similar statistical properties at each layer across inputs. From this perspective, MAGE profiles may provide a compact summary of common properties of latent representations realized across diverse inputs and of how they are transformed.

One possible explanation for MAGE's ability to perform model family classification is that training-data composition and training procedures shared within a family shape learned weights and token representations in similar ways. Similar language and topic distributions in the training corpus, training objectives, and optimization procedures may produce family-related similarities in value--output projections and token state distributions despite differences in model scale or fine-tuning. Because MAGE explicitly incorporates learned projections, its layerwise profiles may capture how these shared training characteristics manifest in attention interactions. This interpretation links the observed within-family similarity and between-family differences and offers a possible explanation for family identification by comparing recurring profile shapes. The agreement of some distilled models' predictions with their documented base families is also consistent with partial retention of characteristics formed in the base models after subsequent fine-tuning.

Testing these hypotheses requires distinguishing the contributions of training and model design. Transformer-based models differ in attention configurations and normalization designs \citep{gemmateam2024gemma2}, while tokenizers and model scale may also affect the profiles. The current results show shape consistency and family-identifying information over the evaluated prompt set, while the specific correspondence between the profiles and latent spaces requires further analysis. In future work, we plan to test these hypotheses by varying training data and training procedures separately under a fixed architecture, while controlling conditions such as initialization. We also aim to track changes in projections and token state distributions alongside metric profiles across intermediate training checkpoints to investigate how cross-prompt consistency develops and where family-related commonalities originate.

\clearpage
\section{Conclusion}
\label{sec:conclusion}
We proposed MAGE, which represents self-attention as a matrix-weighted graph and defines three attention energy metrics inspired by the Laplacian quadratic energy form. Across 23 models evaluated with 1,000 diverse prompts, we found recurring within-model layerwise profile shapes despite input-dependent attention. Comparisons across models also showed within-family similarities in these profiles. A DTW-based model family classifier using these characteristics correctly classified 25 of 30 models outside the reference bank, while predictions for three of four separately evaluated DeepSeek distilled models matched their publicly documented base families. These results show that MAGE captures model-specific layerwise characteristics and that fingerprints derived from them yield meaningful results in model family identification and base-lineage attribution. Future work will extend the classifier to open-set settings and test the hypotheses in Section~\ref{sec:results-analysis} through controlled studies separating the contributions of training and model design to the observed profiles.

\subsection*{AI use statement}
In this work, we used generative AI tools for aiding or polishing writing, translating portions of the manuscript, providing feedback on research methodology, and generating the set of 1,000 prompts used in our experiments. We have not used generative AI tools for generating the research ideas or developing the mathematical formulations presented in this work.

We have reviewed all AI-assisted work. We manually reviewed AI-assisted writing and translations, and independently evaluated methodological feedback before incorporating it into the work. LLM-generated prompts used in our experiments were also verified by the authors. We take responsibility for the final content of this work, including text, claims or artifacts produced with the aid of generative AI.

\subsection*{Reproducibility statement}
Section~\ref{sec:mage} defines the attention energy metrics, with supporting derivations in Appendix~\ref{app:metric-mathematics}. Appendix~\ref{app:classifier} specifies the reference bank, profile preprocessing, family representative construction, and DTW classification procedure, including the numerical settings used in evaluation. Appendix~\ref{app:metric-extraction} describes metric extraction, architecture-specific handling, computational precision, and attention-output reconstruction checks; Appendix~\ref{app:runtime} reports the runtime and GPU memory measurements and their scope. Appendix~\ref{app:experimental-protocol} documents the prompt set, extraction settings, and evaluation protocol. Profile consistency and structure results are reported in Appendix~\ref{app:additional-profile-results}, and model-level classification, robustness, and base-lineage results in Appendix~\ref{app:classification-results}. Appendix~\ref{app:lora-sft} additionally specifies the LoRA-SFT training settings and source-checkpoint exclusion protocol; Appendix~\ref{app:quantization} documents the quantization settings and extraction checks. Appendix~\ref{app:sensitivity} reports sensitivity to prompt budget and composition, DTW window, interpolation grid, metric combination, and normalization, together with leave-one-model-out analysis. Appendix~\ref{app:scalar-baseline} provides the definitions, evaluation protocols, and model-level results for the scalar-weighted baseline, REEF, HuRef-ICS, and static projection controls. Appendix~\ref{app:open-set} reports the leave-one-family-out setup, rejection scores, and exploratory open-set results. Our code will be available at \url{https://github.com/piberius0421/mage_llm_fingerprint} after acceptance.

\clearpage
\subsubsection*{Acknowledgements and submission history}

This study originated in a project for the \emph{Matrix-Weighted Graphs} course at the Gwangju Institute of Science and Technology (GIST) in the spring semester of 2026.
The \href{https://github.com/GIST-DCASL/matrix-weighted-graphs-spring-2026/blob/ed299038b3bb75bc0abe15e0c5fd7eec185b4552/20260624_Final_Project.pdf}{project presentation of June 24, 2026} (slides~36 and~41--46) described the directed matrix-weighted graph representation of self-attention and the three attention energy metrics.
In this initial study, the layerwise profiles of all three metrics exhibited high pairwise Pearson correlations across 80 prompts evaluated on Llama-3.2-3B.
We subsequently extended the analysis to examine profile similarities within and across model families.

An earlier version of this manuscript was submitted to ICLR 2027 in September 2026 and made public on \href{https://openreview.net/forum?id=xKgD31YWf1}{OpenReview (submission 38685)} in October.
The reviews were released in November.
Following the discussion, two reviewers recommended weak acceptance and two recommended weak rejection.
The final decision, announced in December 2026, was to decline the manuscript.
We thank the four anonymous reviewers and the area chair for their constructive feedback.
Their principal comments are summarized below.

\par\smallskip
\begingroup
\small
\renewcommand{\arraystretch}{1.14}
\noindent
\begin{tabular}{@{}>{\raggedright\arraybackslash}p{0.265\linewidth}@{\hspace{0.035\linewidth}}>{\raggedright\arraybackslash}p{0.70\linewidth}@{}}
\toprule
\textbf{Review record} & \textbf{Summary of feedback} \\
\midrule
o9wC\newline Weak acceptance (3) &
The review highlighted the graph formulation and cross-prompt profile consistency and recommended additional projection controls, open-set evaluation, and robustness tests under quantization. \\
\addlinespace
rqoJ\newline Weak rejection (2) &
The reviewer asked whether projection norms or architecture metadata could explain the family classification results and requested a direct comparison with REEF. \\
\addlinespace
VRDH\newline Weak rejection (2) &
The review emphasized the need to distinguish training lineage from the effects of architecture and tokenization and to assess generalization to new checkpoints under a fixed evaluation protocol. \\
\addlinespace
hY1X\newline Weak acceptance (3) &
The reviewer asked whether final-layer peaks accounted for the high correlations and whether base-lineage attribution remained accurate after exclusion of the exact source checkpoints. \\
\midrule
Area chair (HfgA)\newline Meta-review &
The area chair noted the stability of the profiles and that MAGE requires neither additional training nor watermarking. Given the comparable performance of MAGE, OV norm, and REEF, the main unresolved question was whether MAGE offered an advantage over simple weight statistics. The chair also questioned whether MAGE and OV norm were complementary, whether the method distinguished lineage from architecture, and whether the test set was sufficiently large. \\
\bottomrule
\end{tabular}
\par
\endgroup
\smallskip

We intend to submit a revised version of the manuscript to another conference.

\bibliography{iclr2027_conference}
\bibliographystyle{iclr2027_conference}

\clearpage
\appendix

\urlstyle{same}

\section{Detailed Related Work}
\label{app:detailed-related-work}

\subsection{LLM Fingerprinting and Model Provenance}
\label{app:related-provenance}

LLM fingerprinting studies the construction and verification of identifying signals to analyze a model's identity, ownership, or provenance \citep{xu2024instructional,jin2024proflingo}. Existing approaches vary in whether identifying signals are inserted, what is measured, and the access required to the model.

Instructional fingerprinting inserts identifying signals by learning a backdoor that associates a private-key instruction with a specific response through lightweight instruction tuning \citep{xu2024instructional}. Ownership is then verified through the response to that instruction, and fingerprint persistence is evaluated after subsequent parameter-efficient fine-tuning. The model developer uses the private key to construct verification inputs, and the study examines both fingerprint persistence and effects on ordinary task performance.

MergePrint further considers verification after model merging \citep{yamabe2025mergeprint}. It learns fingerprints using pseudo-merged models that simulate the merged state, enabling target responses to specific inputs to be checked through black-box queries even after merging. It also optimizes fingerprint inputs before insertion to reduce effects on task performance. Verification requires black-box access to the suspect model's responses to these inputs.

Other approaches extract identifying signals from existing models. ProFLingo uses white-box access to an original model to optimize queries that elicit specific responses without modifying its parameters \citep{jin2024proflingo}. It optimizes a query prefix across multiple prompt templates to support transfer to derived models. It then uses only black-box queries to a suspect model and distinguishes models derived from the original from unrelated models based on the proportion of target responses that persist. Its access requirements thus differ between fingerprint preparation and suspect-model verification.

HuRef takes a parameter-based approach, motivated by the observation that the direction of a parameter vector remains relatively stable during subsequent training \citep{zeng2024huref}. It examines directional changes under continued pretraining, supervised fine-tuning, and reinforcement learning from human feedback. Because simple parameter rearrangements can change this direction, HuRef constructs three quantities invariant to the transformations it considers. An encoder maps these quantities into a Gaussian vector, which a pretrained StyleGAN2 generator converts into an image fingerprint. Model owners generate fingerprints from internal parameters and can compare the published images for base model identification.

REEF compares internal representations on shared inputs using centered kernel alignment (CKA) \citep{zhang2025reef}. It constructs Gram matrices of similarities among input samples from each model's representations and measures model-pair similarity through their normalized centered alignment. Comparing relationships among shared samples allows representations of different dimensions. The study considers linear and RBF kernels and primarily uses linear CKA for computational efficiency. It investigates relationships between original and derived models and evaluates fingerprint persistence under fine-tuning, pruning, merging, and parameter permutation.

\subsection{Scalar Attention-Graph Analyses and MAGE}
\label{app:related-attention-graphs}

\citet{noel2025graph} uses the Dirichlet energy of scalar-weighted attention graphs for hallucination diagnosis. The attention probability matrix is symmetrized to form an undirected graph, with token representations treated as graph signals. Dirichlet energy summarizes differences between representations of tokens connected by edges and is used alongside spectral entropy and high-frequency energy measures to analyze generated responses.

A subsequent study analyzes model-specific spectral fingerprints through attention-graph spectra \citep{noel2026spectral}. It compares quantities including the Fiedler value, normalized Dirichlet energy, and spectral entropy across layers, and examines connectivity changes using matched active- and passive-voice inputs. It also constructs a rule-based classifier using early-layer smoothness to distinguish model groups. Both studies use scalar edge weights based on attention probabilities to analyze variation in token representations and spectral structure on the graph.

MAGE incorporates value--output transformations in these edge weights and defines attention energy metrics inspired by the Laplacian quadratic energy form \citep{trinh2018matrixweighted,trinh2026matrixweightedgraphs}. With tokens as nodes, \(\alpha_{ij}^{(l,h)}W_O^{(l,h)}W_V^{(l,h)}\) jointly represents attention-weighted token aggregation and vector transformation by the value--output projections. We examine the resulting layerwise profiles for consistency across prompts and similarities among models, and use model family classification to evaluate their identifying information and utility. The scalar-weighted Dirichlet energy baseline in Appendix~\ref{app:scalar-baseline} is constructed from this scalar attention-graph perspective under our preprocessing and DTW classification protocol.

\section{Construction of the MAGE Model Family Classifier}

\label{app:classifier}

This appendix describes the construction of the model family classifier in Section~\ref{sec:classifier}. We preprocess the prompt-level layerwise profiles of the three attention energy metrics defined in Section~\ref{sec:mage} on a common depth grid. We then average over prompts and over models within each family to construct family representative profiles. The same preprocessing is applied to an unseen model outside the reference bank, and its family is predicted from the Dynamic Time Warping (DTW) costs to the family representatives.

\subsection{Reference Bank and Input Profiles}

\label{app:reference-bank}

The reference bank comprises 23 models: four Llama, five Qwen, four Gemma, four SmolLM2, four Pythia, and two DeepSeek models. Family labels follow the model series listed in Table~\ref{tab:reference-bank}, with base, instruction-tuned, and chat models from the same series assigned to the same family. Qwen2.5-Math-1.5B belongs to the Qwen family. The DeepSeek references are deepseek-llm-7b-base and deepseek-llm-7b-chat; the separately evaluated DeepSeek distilled models are excluded from the reference bank.

\begingroup
\setlength{\tabcolsep}{3pt}
\setlength{\LTcapwidth}{\linewidth}
\begin{longtable}{@{}>{\raggedright\arraybackslash}p{0.11\linewidth}>{\raggedright\arraybackslash}p{0.43\linewidth}>{\raggedright\arraybackslash}p{0.13\linewidth}>{\raggedright\arraybackslash}p{0.13\linewidth}>{\raggedright\arraybackslash}p{0.1\linewidth}@{}}
\caption{The 23 reference bank checkpoints and their model specifications. Parameter counts recorded in the model metadata at collection time are expressed in units of \(10^9\) and rounded to two decimal places. Native layers denotes the number of transformer layers from which metrics were extracted.}\label{tab:reference-bank}\\
\toprule
\textbf{Family} & \textbf{Checkpoint ID} & \textbf{Parameters (\(10^9\))} & \textbf{Model type} & \textbf{Native layers} \\
\midrule
\endfirsthead
\multicolumn{5}{c}{Table~\thetable{} (continued)} \\
\toprule
\textbf{Family} & \textbf{Checkpoint ID} & \textbf{Parameters (\(10^9\))} & \textbf{Model type} & \textbf{Native layers} \\
\midrule
\endhead
\midrule
\multicolumn{5}{r}{Continued on next page} \\
\endfoot
\bottomrule
\endlastfoot
Llama & \nolinkurl{meta-llama/Llama-3.2-1B} & 1.24 & Base & 16 \\
Llama & \nolinkurl{meta-llama/Llama-3.2-1B-Instruct} & 1.24 & Instruct & 16 \\
Llama & \nolinkurl{meta-llama/Llama-3.2-3B} & 3.21 & Base & 28 \\
Llama & \nolinkurl{meta-llama/Llama-3.2-3B-Instruct} & 3.21 & Instruct & 28 \\
Qwen & \nolinkurl{Qwen/Qwen2.5-0.5B} & 0.49 & Base & 24 \\
Qwen & \nolinkurl{Qwen/Qwen2.5-0.5B-Instruct} & 0.49 & Instruct & 24 \\
Qwen & \nolinkurl{Qwen/Qwen2.5-1.5B} & 1.54 & Base & 28 \\
Qwen & \nolinkurl{Qwen/Qwen2.5-1.5B-Instruct} & 1.54 & Instruct & 28 \\
Qwen & \nolinkurl{Qwen/Qwen2.5-Math-1.5B} & 1.54 & Base (Math) & 28 \\
Gemma & \nolinkurl{google/gemma-3-1b-pt} & 1.00 & Base & 26 \\
Gemma & \nolinkurl{google/gemma-3-1b-it} & 1.00 & Instruct & 26 \\
Gemma & \nolinkurl{google/gemma-2-2b} & 2.61 & Base & 26 \\
Gemma & \nolinkurl{google/gemma-2-2b-it} & 2.61 & Instruct & 26 \\
SmolLM2 & \nolinkurl{HuggingFaceTB/SmolLM2-360M} & 0.36 & Base & 32 \\
SmolLM2 & \nolinkurl{HuggingFaceTB/SmolLM2-360M-Instruct} & 0.36 & Instruct & 32 \\
SmolLM2 & \nolinkurl{HuggingFaceTB/SmolLM2-1.7B} & 1.71 & Base & 24 \\
SmolLM2 & \nolinkurl{HuggingFaceTB/SmolLM2-1.7B-Instruct} & 1.71 & Instruct & 24 \\
Pythia & \nolinkurl{EleutherAI/pythia-410m} & 0.41 & Base & 24 \\
Pythia & \nolinkurl{EleutherAI/pythia-1b} & 1.01 & Base & 16 \\
Pythia & \nolinkurl{EleutherAI/pythia-1.4b} & 1.41 & Base & 24 \\
Pythia & \nolinkurl{EleutherAI/pythia-2.8b} & 2.78 & Base & 32 \\
DeepSeek & \nolinkurl{deepseek-ai/deepseek-llm-7b-base} & 6.91 & Base & 30 \\
DeepSeek & \nolinkurl{deepseek-ai/deepseek-llm-7b-chat} & 6.91 & Chat & 30 \\
\end{longtable}
\endgroup

Let \(L_m\) be the number of native layers in model \(m\) and \(P_m\) the number of analyzed prompts. For each prompt \(p\), we obtain the layerwise fingerprint vector \(V_l\) from Section~\ref{sec:mage-fingerprint} and denote its three components by \(v_{m,p,k}(l)\), \(k=1,2,3\). These components correspond to Signed Attention Energy \(S_l\), Attention Energy \(D_l\), and Normalized Attention Energy \(\widetilde{D}_l\), respectively, with \(l=1,\ldots,L_m\). For example, \(v_{m,10,1}(5)\) is the Signed Attention Energy at the fifth layer of model \(m\) for the tenth prompt. The classifier takes three \(P_m\times L_m\) matrices as input, one per metric. Signed Attention Energy is used with its extracted sign preserved.

We use the same 1,000 prompts for every reference and unseen model. The three input matrices for each model share the same prompt and layer ordering. Appendix~\ref{app:experimental-protocol} describes the prompt set and extraction settings, and Appendix~\ref{app:metric-extraction} details metric extraction. Subsequent classifier computations use the stored metric profiles.

\subsection{Profile Preprocessing}

\label{app:profile-preprocessing}

To compare models with different native layer counts, we map the first and last layers to relative depths 0 and 1. The relative depth of native layer \(l\) and the coordinate of common grid point \(r\) are defined as follows.

\[
\rho_{m,l}=\frac{l-1}{L_m-1},
\qquad
t_r=\frac{r-1}{G-1},
\qquad
G=64,\quad r=1,\ldots,G.
\]

For each prompt and metric, we construct the piecewise-linear interpolant through \((\rho_{m,l},v_{m,p,k}(l))\) and denote its value at \(t_r\) by \(u_{m,p,k}(r)\). The implementation uses numpy.interp. This represents every model's profiles on the same 64-point grid, with the first- and last-layer values at the grid endpoints. Each common grid index denotes a sample position along relative depth.

We then compute the mean and standard deviation along depth for each prompt and metric and apply z-score normalization.

\[
\begin{aligned}
\mu_{m,p,k}
&=\frac{1}{G}\sum_{r=1}^{G}u_{m,p,k}(r),\\
\sigma_{m,p,k}
&=\sqrt{\frac{1}{G}\sum_{r=1}^{G}
\bigl(u_{m,p,k}(r)-\mu_{m,p,k}\bigr)^2},\\
z_{m,p,k}(r)
&=\frac{u_{m,p,k}(r)-\mu_{m,p,k}}
{\sigma_{m,p,k}+\epsilon_z},
\qquad \epsilon_z=10^{-12}.
\end{aligned}
\]

The standard deviation uses \(G\) as the denominator, corresponding to ddof=0 in numpy.std. The constant \(\epsilon_z\) stabilizes division when the standard deviation is very small. A profile that is constant across depth becomes a zero vector under this definition. Normalization is applied independently to each prompt and metric, placing the metrics on comparable scales while retaining their relative variation along depth. For unseen models, normalization likewise uses the mean and standard deviation of each prompt-level profile from that model.

This preprocessing supports profile comparisons across models in the classifier. The Pearson correlations used to measure cross-prompt consistency in Section~\ref{sec:prompt-consistency} are computed on each model's native layer grid, as described in Appendix~\ref{app:native-correlations}.

\subsection{Model and Family Representative Profiles}

\label{app:representative-profiles}

For each model and metric, we average the normalized profiles over prompts to obtain a model representative profile.

\[
b_{m,k}(r)=\frac{1}{P_m}\sum_{p=1}^{P_m}z_{m,p,k}(r).
\]

Thus, z-score normalization is performed before averaging, and every prompt receives equal weight. We combine the mean profiles of the three metrics at each depth and apply a common scaling factor to represent model \(m\) as follows.

\[
Q_m(r)=\frac{1}{\sqrt{3G}}
\begin{bmatrix}
b_{m,1}(r)\\
b_{m,2}(r)\\
b_{m,3}(r)
\end{bmatrix},
\qquad r=1,\ldots,G.
\]

Each \(Q_m(r)\) is a three-component vector, and arranging these vectors in depth order gives a \(64\times3\) sequence \(Q_m\). Let \(\mathcal{M}_f\) be the set of reference models in family \(f\). The family representative profile is their arithmetic mean:

\[
C_f(r)=\frac{1}{|\mathcal{M}_f|}
\sum_{m\in\mathcal{M}_f}Q_m(r).
\]

Each reference model within a family receives equal weight regardless of model size. Denoting the representative profile of unseen model \(q\) by \(Q=Q_q\), the sequences \(Q\) and \(C_f\) are the two DTW inputs used in Section~\ref{sec:classifier-dtw}. Evaluation uses fixed family representatives \(C_f\) constructed from the 23 reference models.

The implementation applies a common factor of \(1/\sqrt{3G}=1/\sqrt{192}\) to each component, based on the total of \(3G=192\) components across three metrics and 64 grid points. This multiplies the squared Euclidean local costs and final DTW costs by \(1/192\), preserving the ordering of family costs and the predicted family. The factor must be included to reproduce the DTW costs reported in the main text and appendices. In the implementation, it is applied before prompt averaging; linearity of the arithmetic mean yields the same representative profiles as the equations above.

For storage, the 64 values of each metric are concatenated in the order \(S_l\), \(D_l\), \(\widetilde{D}_l\) to form a vector of length 192. For DTW, this vector is converted back into a \(64\times3\) sequence so that all three metrics are compared jointly at each depth.

\subsection{Dynamic Time Warping Matching}

\label{app:dtw-matching}

Dynamic Time Warping (DTW) computes similarity between two sequences by nonlinearly aligning corresponding positions while preserving their order. \citet{sakoe1978dynamic} developed a dynamic programming approach to time normalization for handling speaking-rate variation in speech recognition. This alignment is suited to comparing sequences in which similar patterns appear at different positions or span different widths along the time axis.

As discussed in Section~\ref{sec:classifier-dtw}, differences in native layer counts and interpolation onto a common grid may contribute to similar layerwise patterns appearing at neighboring grid points. We use DTW to accommodate these local positional differences. The alignment preserves order along relative depth and accumulates profile differences along the path.

The local cost between grid point \(i\) of an unseen model and grid point \(j\) of family \(f\) is the squared Euclidean distance between their three metric components:

\[
\delta_f(i,j)=\bigl\|Q(i)-C_f(j)\bigr\|_2^2,
\qquad i,j=1,\ldots,G.
\]

The three metrics share a single alignment path for each query--family pair. For example, if the query's twentieth grid point is aligned with the family representative's twenty-second grid point, all three metrics contribute to the local cost at these same positions. A separate path is computed for each family compared with the query.

An admissible path \(\pi\) connects \((1,1)\) to \((G,G)\), with consecutive positions separated by a step of \((1,1)\), \((1,0)\), or \((0,1)\). Every position on the path must satisfy the window condition

\[
|i-j|\le w,\qquad w=3.
\]

Corresponding positions can therefore differ by at most three common grid points, or \(3/63\) in relative depth. This condition limits the permitted depth deformation while preserving layer order. Let \(\Pi_3\) denote the set of paths satisfying these conditions. The final DTW cost is

\[
\mathcal{D}_{\mathrm{DTW}}(Q,C_f)
=\min_{\pi\in\Pi_3}\sum_{(i,j)\in\pi}\delta_f(i,j).
\]

Local costs are summed with equal weight over all path positions, including the start and end points. The accumulated cost is not divided by path length.

We compute this minimum accumulated cost using dynamic programming. Let \(R_f\) be the accumulated-cost array, initialized with \(R_f(0,0)=0\) and all other entries set to \(+\infty\). For \(i,j=1,\ldots,G\) with \(|i-j|\le3\), entries are updated using the recurrence

\[
R_f(i,j)=\delta_f(i,j)+\min\left\{
R_f(i-1,j-1),\ R_f(i-1,j),\ R_f(i,j-1)
\right\}.
\]

The boundary entries \(R_f(0,j)\) and \(R_f(i,0)\), except the origin, and all entries outside the window remain \(+\infty\). The final cost is \(R_f(G,G)\). Recording the predecessor selected at each update allows the alignment path to be recovered by backtracking from the final position. The equations use one-based grid indices; the implementation stores the same path with indices from \((0,0)\) to \((63,63)\).

Throughout the main text and appendices, DTW cost refers to the minimum accumulated cost \(\mathcal{D}_{\mathrm{DTW}}\) defined above. The implementation also stores its square root, \(\sqrt{\mathcal{D}_{\mathrm{DTW}}}\), as a separate distance output. Both quantities give the same ordering of families; the paper reports the cost before taking the square root.

\subsection{Classification Rule and Implementation Details}

\label{app:classification-rule}

With the family set \(\mathcal{F}=\{\text{Llama},\text{Qwen},\text{Gemma},\text{SmolLM2},\text{Pythia},\text{DeepSeek}\}\), the classification rule in Section~\ref{sec:classifier-dtw} is

\[
\hat{f}=\underset{f\in\mathcal{F}}{\operatorname{arg\,min}}\,
\mathcal{D}_{\mathrm{DTW}}(Q,C_f).
\]

For each unseen model, we compute costs to all six families and predict the family with the lowest cost. If multiple families attain the minimum in the argmin above, all of them are reported. The query's ground-truth family label is not used in this procedure. The classifier performs closed-set classification over the six reference bank families, with no separate threshold for identifying an unknown family. DTW costs serve as comparative measures of profile differences across families.

\paragraph{Algorithm \Alph{section}1.} Construction and prediction procedure for the MAGE model family classifier.

\noindent\textbf{Input:} Prompt-level profiles of the three metrics for 23 reference models with family labels, and profiles of the same three metrics for an unseen model.\par
\noindent\textbf{Settings:} Metric order \((S_l,D_l,\widetilde{D}_l)\), \(G=64\), \(\epsilon_z=10^{-12}\), and DTW window \(w=3\).\par
\noindent\textbf{Output:} The predicted family \(\hat f\) of the unseen model (all minimum-cost families in a tie) and DTW costs to all six families.\par

\begin{enumerate}
\item Linearly interpolate each prompt-level metric profile of each reference model onto the common 64-point relative-depth grid.
\item Apply z-score normalization along depth to each interpolated profile, then construct \(Q_m\) by averaging over prompts and applying the common scaling factor.
\item Average the reference model profiles \(Q_m\) within each family with equal weights and store \(C_f\).
\item Apply the preprocessing in steps 1--2 to the unseen model to construct \(Q\).
\item For each \(f\in\mathcal F\), compute \(\mathcal D_{\mathrm{DTW}}(Q,C_f)\) using the recurrence in Appendix~\ref{app:dtw-matching}.
\item Return the minimum-cost family \(\hat f\) and the family costs. If the minimum is tied, report all tied families.
\end{enumerate}

Preprocessing, representative profile construction, and DTW computations use float64. Input validation checks that the three metric matrices have matching prompt and layer counts, contain at least one prompt and two layers, and have finite entries. Finiteness is also checked during normalization and DTW computation, and the calculation is stopped if NaN or infinity occurs. For unseen model evaluation, we additionally verify that query and reference model IDs do not overlap.

When predecessor positions have exactly equal accumulated costs in dynamic programming, path recovery prioritizes the diagonal step \((1,1)\), followed by the query-only step \((1,0)\) and the family-representative-only step \((0,1)\). If multiple families have exactly the same minimum final cost, all are reported. Ties are determined from accumulated costs before rounding.

The stored classifier contains the preprocessing settings, DTW window, reference model IDs and family labels, model representative profiles, and family representative profiles. These settings and family representatives are retained when evaluating additional unseen models. Family costs and alignment paths are stored with each prediction to make the computation traceable. The evaluation protocol and model-level results are described in Appendix~\ref{app:evaluation-protocol} and Appendix~\ref{app:classification-results}, respectively.

\section{Mathematical Details of Attention Energy Metrics}

\label{app:metric-mathematics}

This appendix provides the algebraic derivations and detailed interpretations of the three attention energy metrics defined in Section~\ref{sec:mage-metrics}, inspired by the Laplacian quadratic energy form in Appendix~\ref{sec:background-graphs}. Following the main text, let \(d_{ij}^{(l)}=\bar{x}_i^{(l)}-\bar{x}_j^{(l)}\in\mathbb{R}^{C}\) be the token state difference and \(M^{(l,h)}\in\mathbb{R}^{C\times C}\) the value--output projection for head \(h\). The edge weight for information transfer \(j\to i\) is \(A_{ij}^{(l,h)}=\alpha_{ij}^{(l,h)}M^{(l,h)}\), where the attention probability satisfies \(\alpha_{ij}^{(l,h)}\ge0\).

The sums below range over \(h=1,\ldots,H\) and \(i,j=1,\ldots,T\), where \(H\) is the number of query heads in the layer and \(T\) is the number of tokens in the analyzed sequence. All three metrics use the factor \(1/(HT)\), as in the main text. Terms excluded by the causal mask have \(\alpha_{ij}^{(l,h)}=0\), and self-loops have \(d_{ii}^{(l)}=0\).

\subsection{Matrix-weighted Graph and Laplacian Quadratic Energy}
\label{sec:background-graphs}

A matrix-weighted graph \(\mathcal{G}=(V,E,\{A_e\}_{e\in E})\) comprises nodes \(V=\{1,\ldots,n\}\), edges \(E\), and edge weights \(A_e\in\mathbb{R}^{d\times d}\), with state \(x_i\in\mathbb{R}^{d}\) at node \(i\). Matrix weights express componentwise weighting and coupling between state components (\citealp{trinh2018matrixweighted}; \citealp[Section~1.1]{trinh2026matrixweightedgraphs}). A directed edge \(e=(j,i)\) represents interaction \(j\to i\), distinct from the reverse direction; an undirected edge \(e=\{i,j\}\) has one weight without distinguishing direction \citep[Section~1.2]{trinh2026matrixweightedgraphs}.

For an undirected graph without self-loops, assume symmetric positive semidefinite weights \(A_e=A_e^\top\succeq0\), meaning \(z^\top A_ez\ge0\) for all \(z\). Counting each edge once in \(E\), the matrix-weighted Laplacian \(L_{\mathcal{G}}\in\mathbb{R}^{nd\times nd}\) has blocks (\citealp{trinh2018matrixweighted}; \citealp[Definition~2.1]{trinh2026matrixweightedgraphs})

\begin{equation}
\label{eq:background-laplacian}
(L_{\mathcal{G}})_{ij}=
\begin{cases}
\displaystyle\sum_{e\in E:\,i\in e} A_e, & i=j,\\
-A_e, & i\ne j,\ e=\{i,j\}\in E,\\
0_{d\times d}, & \text{otherwise}.
\end{cases}
\end{equation}

For the stacked state \(x=[x_1^\top,\ldots,x_n^\top]^\top\), the Laplacian quadratic energy form is defined by \citep[Corollary~2.1]{trinh2026matrixweightedgraphs}

\begin{equation}
\label{eq:background-quadratic-energy}
x^\top L_{\mathcal{G}}x
=
\sum_{e=\{i,j\}\in E}
(x_i-x_j)^\top A_e(x_i-x_j)
\ge0.
\end{equation}

Each term measures differences between connected node states with directional weighting specified by \(A_e\); the energy is zero when all states are identical.

\subsection{Signed Attention Energy and the Symmetric Part}
\label{app:signed-energy}

For a real matrix \(A\in\mathbb{R}^{C\times C}\), define its symmetric part as \(\operatorname{sym}(A)=(A+A^\top)/2\). For any vector \(d\in\mathbb{R}^{C}\), the quantity \(d^\top A d\) is a scalar and is therefore unchanged by transposition:

\[
d^\top A d=(d^\top A d)^\top=d^\top A^\top d.
\]

Averaging these two expressions gives

\[
\begin{aligned}
d^\top A d
&=\frac{1}{2}\bigl(d^\top A d+d^\top A^\top d\bigr)\\
&=d^\top\frac{A+A^\top}{2}d
=d^\top\operatorname{sym}(A)d.
\end{aligned}
\]

Thus, only the symmetric part of an edge weight contributes to the quadratic form \(d^\top A d\). Here, \(\operatorname{sym}\!\bigl(A_{ij}^{(l,h)}\bigr)\) is the symmetric part of the individual \(C\times C\) matrix weight for a fixed token pair \((i,j)\) and head \(h\). Transposition acts on the feature coordinates of this matrix, leaving the edge indices \((i,j)\) and the direction of information transfer \(j\to i\) unchanged.

The identity holds for the real matrix determined by each input, so it also applies to \(A_{ij}^{(l,h)}\), whose input dependence arises through the attention probability.

Substituting \(A=A_{ij}^{(l,h)}=\alpha_{ij}^{(l,h)}M^{(l,h)}\) and \(d=d_{ij}^{(l)}\) yields the following expansion of Signed Attention Energy:

\[
\begin{aligned}
S_l
&=\frac{1}{HT}\sum_{h,i,j}
\bigl(d_{ij}^{(l)}\bigr)^\top
\operatorname{sym}\!\bigl(A_{ij}^{(l,h)}\bigr)d_{ij}^{(l)}\\
&=\frac{1}{HT}\sum_{h,i,j}\alpha_{ij}^{(l,h)}
\bigl(d_{ij}^{(l)}\bigr)^\top M^{(l,h)}d_{ij}^{(l)}.
\end{aligned}
\]

Each term equals \(\alpha_{ij}^{(l,h)}(d_{ij}^{(l)})^\top M^{(l,h)}d_{ij}^{(l)}\), so \(S_l\) aggregates signed inner products between token state differences and their value--output-projected counterparts, weighted by the attention probabilities. The sign of the inner product depends on the relative directions of the two vectors, and \(S_l\) can be positive, negative, or zero. Taking the symmetric part preserves this value by the identity above. The name Signed Attention Energy refers to this energy-like quadratic form that permits either sign.

\subsection{Attention Energy and Its Squared-Norm Form}
\label{app:squared-norm-energy}

To construct a nonnegative energy, we retain the attention probability and replace \(M^{(l,h)}\) with \(\bigl(M^{(l,h)}\bigr)^\top M^{(l,h)}\), giving the matrix weight

\[
B_{ij}^{(l,h)}=\alpha_{ij}^{(l,h)}
\bigl(M^{(l,h)}\bigr)^\top M^{(l,h)}.
\]

The matrix \(\bigl(M^{(l,h)}\bigr)^\top M^{(l,h)}\) is symmetric, and for any \(z\in\mathbb{R}^{C}\),

\[
\begin{aligned}
z^\top B_{ij}^{(l,h)}z
&=\alpha_{ij}^{(l,h)}z^\top
\bigl(M^{(l,h)}\bigr)^\top M^{(l,h)}z\\
&=\alpha_{ij}^{(l,h)}\bigl(M^{(l,h)}z\bigr)^\top
\bigl(M^{(l,h)}z\bigr)\\
&=\alpha_{ij}^{(l,h)}\bigl\|M^{(l,h)}z\bigr\|_2^2
\ge0
\end{aligned}
\]

Hence, \(B_{ij}^{(l,h)}\) is symmetric positive semidefinite. Substituting \(z=d_{ij}^{(l)}\) and summing over token pairs and heads establishes the equivalence of the two expressions in Definition~\ref{def:mage-1}(ii):

\[
\begin{aligned}
D_l
&=\frac{1}{HT}\sum_{h,i,j}
\bigl(d_{ij}^{(l)}\bigr)^\top B_{ij}^{(l,h)}d_{ij}^{(l)}\\
&=\frac{1}{HT}\sum_{h,i,j}\alpha_{ij}^{(l,h)}
\bigl\|M^{(l,h)}d_{ij}^{(l)}\bigr\|_2^2
\ge0.
\end{aligned}
\]

In this expansion, \(\alpha_{ij}^{(l,h)}\) appears once outside the squared norm, retaining the attention weight assigned to each token pair. The transformation defined by \(M^{(l,h)}\) appears inside the squared norm. Thus, \(D_l\) is the attention-probability-weighted squared magnitude of projected token state differences. For a fixed attention probability, a larger projected squared magnitude gives a larger contribution. This quantity reflects the token representations and attention probabilities as well as the scale of \(M^{(l,h)}\).

\subsection{Normalized Attention Energy}
\label{app:normalized-energy}

To reduce the influence of head-specific projection scale, Normalized Attention Energy applies Frobenius normalization to each head's value--output projection and uses the same aggregation. With \(\|M\|_F=\sqrt{\operatorname{tr}(M^\top M)}\), the normalization in Section~\ref{sec:mage-metrics} is

\[
\widetilde{M}^{(l,h)}
=\frac{M^{(l,h)}}{\|M^{(l,h)}\|_F+\epsilon},
\qquad \epsilon>0.
\]

The implementation uses \(\epsilon=10^{-12}\). Because the denominator is a positive scalar, the matrix in the resulting quadratic form can be written as

\[
\bigl(\widetilde{M}^{(l,h)}\bigr)^\top\widetilde{M}^{(l,h)}
=\frac{\bigl(M^{(l,h)}\bigr)^\top M^{(l,h)}}
{\bigl(\|M^{(l,h)}\|_F+\epsilon\bigr)^2}
\]

Definition~\ref{def:mage-1}(iii) therefore becomes

\[
\begin{aligned}
\widetilde{D}_l
&=\frac{1}{HT}\sum_{h,i,j}\alpha_{ij}^{(l,h)}
\bigl(d_{ij}^{(l)}\bigr)^\top
\bigl(\widetilde{M}^{(l,h)}\bigr)^\top
\widetilde{M}^{(l,h)}d_{ij}^{(l)}\\
&=\frac{1}{HT}\sum_{h,i,j}\alpha_{ij}^{(l,h)}
\frac{\bigl\|M^{(l,h)}d_{ij}^{(l)}\bigr\|_2^2}
{\bigl(\|M^{(l,h)}\|_F+\epsilon\bigr)^2}
\ge0.
\end{aligned}
\]

Each head's contribution is divided by \(\bigl(\|M^{(l,h)}\|_F+\epsilon\bigr)^2\) before summation. \(D_l\) reflects the squared magnitude of token state differences after value--output projection, including the projection scale. \(\widetilde{D}_l\) uses the same token state differences and attention probabilities after normalizing each head's projection by its Frobenius norm. This normalization reduces the effect of the projection's overall magnitude on each head's contribution while reflecting how the normalized projection transforms token state differences along different directions.

The numerical stability term \(\epsilon\) ensures that the projection's normalization denominator satisfies \(\|M^{(l,h)}\|_F+\epsilon\ge\epsilon>0\), so division remains defined even when the Frobenius norm is zero. If \(M^{(l,h)}=0\), both the normalized projection and the head's contribution are zero. When \(\|M^{(l,h)}\|_F\) is sufficiently larger than \(\epsilon\), the relative effect of \(\epsilon\) on the squared denominator \(\bigl(\|M^{(l,h)}\|_F+\epsilon\bigr)^2\) becomes small. Both the equations above and the implementation retain \(\epsilon\).

\subsection{Projection--Input Form and Proof of Proposition~\ref{prop:projection-input}}
\label{app:projection-input-proof}

The matrix \(\Sigma^{(l,h)}\) in Section~\ref{sec:mage-metrics} averages outer products of token state differences using the attention probabilities of each prompt. For any \(z\in\mathbb{R}^{C}\),
\[
z^\top\Sigma^{(l,h)}z
=\frac{1}{T}\sum_{i,j}\alpha_{ij}^{(l,h)}
\left(z^\top d_{ij}^{(l)}\right)^2
\ge0,
\]
so \(\Sigma^{(l,h)}\succeq0\).

\paragraph{Trace form.} For any real matrix \(K\in\mathbb{R}^{C\times C}\), the identity \(d^\top Kd=\operatorname{tr}(Kdd^\top)\) gives
\[
\begin{aligned}
\operatorname{tr}\!\left(K\Sigma^{(l,h)}\right)
&=\frac{1}{T}\sum_{i,j}\alpha_{ij}^{(l,h)}
\operatorname{tr}\!\left(
K d_{ij}^{(l)}\bigl(d_{ij}^{(l)}\bigr)^\top
\right)\\
&=\frac{1}{T}\sum_{i,j}\alpha_{ij}^{(l,h)}
\bigl(d_{ij}^{(l)}\bigr)^\top Kd_{ij}^{(l)}.
\end{aligned}
\]
Setting \(K=M^{(l,h)}\), applying the symmetric-part identity in Appendix~\ref{app:signed-energy}, and averaging over heads yields the trace expression for \(S_l\). Setting \(K=(M^{(l,h)})^\top M^{(l,h)}\) gives the expression for \(D_l\) by Appendix~\ref{app:squared-norm-energy}. Dividing each head's term by \((\|M^{(l,h)}\|_F+\epsilon)^2\) before averaging yields the expression for \(\widetilde{D}_l\) by Appendix~\ref{app:normalized-energy}. The token-pair factor \(1/T\) and head average \(1/H\) preserve the original normalization \(1/(HT)\).

\paragraph{Projection scale and directional relation.} For \(M^{(l,h)}\ne0\) and \(\Sigma^{(l,h)}\ne0\), we have \(\|M^{(l,h)}\|_F^2>0\) and \(\operatorname{tr}(\Sigma^{(l,h)})>0\). Multiplying the definitions of \(\gamma^{(l,h)}\) and \(\kappa^{(l,h)}\) in Proposition~\ref{prop:projection-input} gives the factorization directly. Positive semidefiniteness of \((M^{(l,h)})^\top M^{(l,h)}\) and \(\Sigma^{(l,h)}\) also gives
\[
\begin{aligned}
0
&\le
\operatorname{tr}\!\left(
\bigl(M^{(l,h)}\bigr)^\top M^{(l,h)}\Sigma^{(l,h)}
\right)\\
&\le
\lambda_{\max}\!\left(
\bigl(M^{(l,h)}\bigr)^\top M^{(l,h)}
\right)
\operatorname{tr}\!\left(\Sigma^{(l,h)}\right)\\
&\le
\|M^{(l,h)}\|_F^2
\operatorname{tr}\!\left(\Sigma^{(l,h)}\right).
\end{aligned}
\]
The middle inequality follows from \(\lambda_{\max}((M^{(l,h)})^\top M^{(l,h)})I-(M^{(l,h)})^\top M^{(l,h)}\succeq0\); the last uses the bound of the largest eigenvalue by the trace of a positive semidefinite matrix. Dividing by the positive denominator establishes \(0\le\kappa^{(l,h)}\le C\). If \(M^{(l,h)}=0\) or \(\Sigma^{(l,h)}=0\), the trace expressions give zero contributions from that head to all three metrics. This completes the proof of Proposition~\ref{prop:projection-input}.

\paragraph{Headwise Frobenius normalization.} Under the nonzero conditions above, the head term of \(\widetilde{D}_l\) is exactly
\[
\begin{aligned}
&\frac{\operatorname{tr}\!\left(
\bigl(M^{(l,h)}\bigr)^\top M^{(l,h)}\Sigma^{(l,h)}
\right)}
{\bigl(\|M^{(l,h)}\|_F+\epsilon\bigr)^2}\\
&\qquad=
\frac{\operatorname{tr}\!\left(\Sigma^{(l,h)}\right)
\kappa^{(l,h)}}{C}
\left(
\frac{\|M^{(l,h)}\|_F}{\|M^{(l,h)}\|_F+\epsilon}
\right)^2.
\end{aligned}
\]
This expression shows how Frobenius normalization acts on the magnitude and directional relation of token state differences. When \(\|M^{(l,h)}\|_F\) is sufficiently larger than \(\epsilon\), the final factor is close to one.

\paragraph{Directional representation.} Let \(s_r^{(l,h)}\ge0\) be the singular values of \(M^{(l,h)}\), with corresponding orthonormal right singular vectors \(v_r^{(l,h)}\), \(r=1,\ldots,C\). Then
\[
\operatorname{tr}\!\left(
\bigl(M^{(l,h)}\bigr)^\top M^{(l,h)}\Sigma^{(l,h)}
\right)
=
\sum_{r=1}^{C}
\bigl(s_r^{(l,h)}\bigr)^2
\bigl(v_r^{(l,h)}\bigr)^\top
\Sigma^{(l,h)}v_r^{(l,h)}.
\]
This follows by substituting \((M^{(l,h)})^\top M^{(l,h)}=\sum_r(s_r^{(l,h)})^2v_r^{(l,h)}(v_r^{(l,h)})^\top\) and using linearity of the trace. Each head term of \(D_l\) therefore measures the second moment of token state differences weighted by the projection's squared directional gains.

\subsection{Reference Values for an Input-Independent Projection}
\label{app:random-projection-reference}

\begin{proposition}[Reference Values for an Input-Independent Projection]
\label{prop:random-projection-reference}
Fix the token representations and attention probabilities at layer \(l\), determining \(d_{ij}^{(l)}\) and \(\Sigma^{(l,h)}\). Let each \(M^{(l,h)}\) be a random matrix drawn independently of this fixed input, with finite second moment \(\mathbb{E}\|M^{(l,h)}\|_F^2<\infty\). Expectations are taken over the projection distribution. Suppose that each head satisfies
\[
\mathbb{E}\!\left[M^{(l,h)}\right]=0,
\qquad
\mathbb{E}\!\left[
\bigl(M^{(l,h)}\bigr)^\top M^{(l,h)}
\right]
=\bar{\gamma}^{(l,h)}I,
\qquad
\bar{\gamma}^{(l,h)}
=\frac{\mathbb{E}\|M^{(l,h)}\|_F^2}{C},
\]
where \(I\) is the \(C\times C\) identity matrix. Then
\[
\mathbb{E}[S_l]=0,
\qquad
\mathbb{E}[D_l]
=\frac{1}{H}\sum_h
\bar{\gamma}^{(l,h)}
\operatorname{tr}\!\left(\Sigma^{(l,h)}\right).
\]

\end{proposition}

\begin{proof}
Since \(\Sigma^{(l,h)}\) is fixed, Proposition~\ref{prop:projection-input} and linearity of the expectation and trace give
\[
\begin{aligned}
\mathbb{E}[S_l]
&=\frac{1}{H}\sum_h
\operatorname{tr}\!\left(
\mathbb{E}\!\left[M^{(l,h)}\right]\Sigma^{(l,h)}
\right)=0,\\
\mathbb{E}[D_l]
&=\frac{1}{H}\sum_h
\operatorname{tr}\!\left(
\mathbb{E}\!\left[
\bigl(M^{(l,h)}\bigr)^\top M^{(l,h)}
\right]\Sigma^{(l,h)}
\right)\\
&=\frac{1}{H}\sum_h
\bar{\gamma}^{(l,h)}
\operatorname{tr}\!\left(\Sigma^{(l,h)}\right).
\end{aligned}
\]
The argument applies the moment conditions headwise and then uses linearity of a finite sum, so it also covers heads sharing a value projection.

\end{proof}

\paragraph{Construction from value--output projections.} Variance-scaled random initialization motivates this construction \citep{glorot2010understanding}. For a fixed layer and head, draw all entries of \(W_O^{(l,h)}\in\mathbb{R}^{C\times d_h}\) and \(W_V^{(l,g(h))}\in\mathbb{R}^{d_h\times C}\) mutually independently, with zero means and respective within-matrix variances \(\sigma_O^2\) and \(\sigma_V^2\). These draws are independent of the fixed token representations and attention probabilities. Then
\[
\begin{aligned}
\mathbb{E}\!\left[
\bigl(W_O^{(l,h)}\bigr)^\top W_O^{(l,h)}
\right]&=C\sigma_O^2 I_{d_h},\\
\mathbb{E}\!\left[
\bigl(W_V^{(l,g(h))}\bigr)^\top W_V^{(l,g(h))}
\right]&=d_h\sigma_V^2 I.
\end{aligned}
\]
Products of entries from distinct columns have zero expectation by independence and zero means, while diagonal entries sum \(C\) and \(d_h\) variances, respectively. Thus, \(M^{(l,h)}=W_O^{(l,h)}W_V^{(l,g(h))}\) satisfies \(\mathbb{E}[M^{(l,h)}]=0\), and
\[
\begin{aligned}
\mathbb{E}\!\left[
\bigl(M^{(l,h)}\bigr)^\top M^{(l,h)}
\right]
&=\mathbb{E}\!\left[
\bigl(W_V^{(l,g(h))}\bigr)^\top
\bigl(W_O^{(l,h)}\bigr)^\top W_O^{(l,h)}
W_V^{(l,g(h))}
\right]\\
&=C\sigma_O^2
\mathbb{E}\!\left[
\bigl(W_V^{(l,g(h))}\bigr)^\top W_V^{(l,g(h))}
\right]\\
&=C d_h\sigma_O^2\sigma_V^2 I.
\end{aligned}
\]
Hence, \(\bar{\gamma}^{(l,h)}=C d_h\sigma_O^2\sigma_V^2\) satisfies the conditions of Proposition~\ref{prop:random-projection-reference}. For GQA, query heads may share the \(W_V^{(l,g(h))}\) of their corresponding KV head while drawing each \(W_O^{(l,h)}\) independently, yielding the same headwise moment conditions.

\paragraph{Interpretation.} This projection distribution assigns the same expected squared gain to every input direction. The expected Attention Energy therefore combines the attention-weighted squared magnitude of token state differences, \(\operatorname{tr}(\Sigma^{(l,h)})\), with the expected projection scale of each head, while the expected Signed Attention Energy is zero. These reference values support the interpretation of the projection--input relation in Proposition~\ref{prop:projection-input}.

\paragraph{Empirical random-projection control.} Building on this random-projection reference, we evaluate the contribution of the original projection structure to family classification. We retain each model's original token representations and attention probabilities and replace \(M^{(l,h)}\) in the energy computation with a product of zero-mean Gaussian factors. The factors retain the original projection dimensions and GQA value-sharing structure, and their product is rescaled to match the original head's Frobenius norm. Each random projection is fixed across prompts. For each of three seeds (42, 123, and 2026), we construct profiles for all 23 reference models and 30 unseen models using the same 100 prompts and the preprocessing and DTW procedure in Appendix~\ref{app:classifier}. Table~\ref{tab:random-projection-control} compares these results with the existing 100-prompt MAGE result.

\begin{table}[htbp]
\caption{Random-projection control and MAGE using the same 23-model reference bank, 30 unseen models, and 100 prompts. The random-matrix mean is taken over the three seeds.}
\label{tab:random-projection-control}
\centering
\begin{tabular}{lrr}
\toprule
Condition & Correct / Evaluated & Accuracy \\
\midrule
Random matrix --- seed 42 & 18/30 & 60.0\% \\
Random matrix --- seed 123 & 21/30 & 70.0\% \\
Random matrix --- seed 2026 & 17/30 & 56.7\% \\
Random matrix mean & 18.67/30 & 62.2\% \\
\midrule
MAGE --- existing 100-prompt result & 24/30 & 80.0\% \\
\bottomrule
\end{tabular}
\end{table}

Randomizing the matrix structure of the value--output projections while preserving each head's projection norm reduced family classification accuracy for all three seeds. This supports the contribution of the original projection structure to the family-identifying performance of the energy profiles.

\FloatBarrier
\section{Metric Extraction and Implementation Details}

\label{app:metric-extraction}

This appendix describes how the three attention energy metrics in Sections~\ref{sec:mage-graph}--\ref{sec:mage-metrics} are extracted from a forward pass. Architecture-specific adapters map normalized token representations, attention probabilities, and headwise value--output projections to the common notation, and metric computation uses the factorization of the projections. The experiments in Section~\ref{sec:experiments} share the same prompt-only protocol; model-specific computational settings and the experimental environment are described in Appendix~\ref{app:extraction-settings}. Our code will be available at: \url{https://github.com/piberius0421/mage_llm_fingerprint} after acceptance.

\subsection{Self-attention, Token Representations and Attention Probabilities}

\label{app:token-attention-extraction}

\paragraph{Standard attention notation.} For standard multi-head attention, the bias-free query, key, and value projections of the normalized input are \citep{vaswani2017attention}
\begin{equation}
\label{eq:background-qkv}
q_i^{(l,h)}=W_Q^{(l,h)}\bar{x}_i^{(l)},\qquad
k_j^{(l,h)}=W_K^{(l,h)}\bar{x}_j^{(l)},\qquad
v_j^{(l,h)}=W_V^{(l,h)}\bar{x}_j^{(l)}.
\end{equation}
Queries and keys determine attention scores, while values carry the information to aggregate. In the standard scaled dot-product formulation with a causal mask, scores for future positions \(j>i\) are set to \(-\infty\) before softmax, giving
\begin{equation}
\label{eq:background-causal-attention}
\alpha_{ij}^{(l,h)} =
\begin{cases}
\displaystyle \operatorname{softmax}_{j\le i}
\left(\frac{(q_i^{(l,h)})^\top k_j^{(l,h)}}{\sqrt{d_h}}\right),
& j\le i,\\
0, & j>i.
\end{cases}
\end{equation}
These equations describe the standard formulation before architecture-specific operations such as positional encoding. In our implementation, the attention probabilities are captured from the model's actual forward pass, including its biases, positional encoding, and additional masks, as described below.

We extract attention information by passing each prompt to the model without adding a chat template or a generated response. The model is placed in evaluation mode, and a full-sequence forward pass is performed with gradient computation disabled. We use eager attention with output\_attentions=True to obtain attention probabilities and do not use a key--value cache. Under this prompt-only protocol, the replay function processes the input prompt's token sequence directly.

We obtain the normalized token representation \(\bar{x}_i^{(l)}\) using a forward pre-hook to capture the hidden state entering the attention module of each layer. This capture point follows the normalization preceding attention and precedes the query, key, and value projections. The metric therefore uses the state that the model actually supplies to attention. The captured tensor is stored as a \(T\times C\) array with tokens as rows.

For the attention probability \(\alpha_{ij}^{(l,h)}\), we use the post-softmax tensor returned by the same forward pass. Removing the batch dimension gives an \(H\times T\times T\) array, whose last two dimensions index query token \(i\) and key token \(j\), respectively. Attention dropout is disabled in evaluation mode, so these probabilities are used in value aggregation.

The returned probabilities already reflect the model's causal mask and any layer-specific local or sliding-window mask. Metric computation additionally multiplies entries with \(j>i\) by zero to preserve causality and uses the remaining probabilities without further normalization. Entries excluded by a local mask retain their returned values. Model-specific operations such as rotary positional encoding, query--key normalization, and attention logit soft-capping are applied during the forward pass, so their effects are reflected in the captured probabilities.

We process one prompt at a time and add no padding. Metric computation uses all input tokens, including special tokens added by the tokenizer's default settings, and their number is denoted by \(T\). Causal and local masks are applied within the model's attention computation.

We retain the biases in the model's projections during the forward pass. Query and key biases therefore affect the extracted attention probabilities. Within a head, the same value bias \(b_V\) is added to every token, so it cancels when taking a token difference: \((W_V\bar{x}_i+b_V)-(W_V\bar{x}_j+b_V)=W_V(\bar{x}_i-\bar{x}_j)\). The metric's value--output transformation applies the linear component \(W_OW_V\) defined in Section~\ref{sec:mage-graph} to this difference. The model's output bias is added after headwise value aggregation and output projection. The reconstruction check in Appendix~\ref{app:efficient-computation} includes both value and output biases when reconstructing the actual attention output.

\subsection{Value--Output Projections and Head Mapping}

\label{app:projection-head-mapping}

Let \(H\) denote the number of query heads, \(H_{\mathrm{KV}}\) the number of key--value heads, and \(d_h\) the head dimension. For models that store value and output projections as separate weights, their dimensions are

\[
W_V^{(l)}\in\mathbb{R}^{H_{\mathrm{KV}}d_h\times C},
\qquad
W_O^{(l)}\in\mathbb{R}^{C\times Hd_h}.
\]

To construct the headwise projections, we extract the \(d_h\) consecutive columns of the output projection corresponding to query head \(h\), obtaining \(W_O^{(l,h)}\in\mathbb{R}^{C\times d_h}\). From the value projection, we extract the \(d_h\) consecutive rows for the corresponding key--value head, obtaining \(W_V^{(l,g(h))}\in\mathbb{R}^{d_h\times C}\). The head dimension is taken from the model configuration when specified and otherwise computed as \(C/H\). The adapter verifies that the full output and value projection dimensions match \(C\times Hd_h\) and \(H_{\mathrm{KV}}d_h\times C\), respectively.

In grouped-query attention, multiple query heads share a key--value head \citep{ainslie2023gqa}. In the analyzed models, the query heads associated with each key--value head form equally sized contiguous groups. The adapter checks that \(H\) is divisible by \(H_{\mathrm{KV}}\) and sets the number of query heads per group to \(r=H/H_{\mathrm{KV}}\). Using one-based head indices as in the main text, the mapping is

\[
g(h)=1+\left\lfloor\frac{h-1}{r}\right\rfloor,
\qquad
M^{(l,h)}=W_O^{(l,h)}W_V^{(l,g(h))}
\]

For standard multi-head attention, \(H_{\mathrm{KV}}=H\) and hence \(g(h)=h\). Each query head's contribution uses its output block and attention probabilities together with the corresponding value block. Aggregation and averaging also use the query head count \(H\).

Table~\ref{tab:architecture-capture} summarizes the projection structure and capture points for each architecture. The adapter is selected according to the checkpoint's architecture configuration.

\begingroup
\setlength{\tabcolsep}{3pt}
\setlength{\LTcapwidth}{\linewidth}
\begin{longtable}{@{}>{\raggedright\arraybackslash}p{0.28\linewidth}>{\raggedright\arraybackslash}p{0.16\linewidth}>{\raggedright\arraybackslash}p{0.51\linewidth}@{}}
\caption{Architecture-specific capture points and projection handling for the analyzed models. Normalized states are captured at the input to the attention module listed in each row.}\label{tab:architecture-capture}\\
\toprule
\textbf{Architecture and applicable models} & \textbf{Attention module} & \textbf{Value and output block construction and handling} \\
\midrule
\endfirsthead
\multicolumn{3}{c}{Table~\thetable{} (continued)} \\
\toprule
\textbf{Architecture and applicable models} & \textbf{Attention module} & \textbf{Value and output block construction and handling} \\
\midrule
\endhead
\midrule
\multicolumn{3}{r}{Continued on next page} \\
\endfoot
\bottomrule
\endlastfoot
Llama-based architectures: Llama, SmolLM2, native DeepSeek-LLM, DeepSeek-R1-Distill-Llama & \nolinkurl{self_attn} & Extract row blocks from v\_proj and column blocks from o\_proj, with key--value head mapping determined by the configuration. \\
Qwen2-based architectures: Qwen2.5, DeepSeek-R1-Distill-Qwen & \nolinkurl{self_attn} & Extract blocks from v\_proj and o\_proj. Include value bias in reconstruction when present. \\
Gemma 2 & \nolinkurl{self_attn} & Use v\_proj and o\_proj, capturing probabilities after layer-specific local/global attention masking and logit soft-capping. \\
Gemma 3 & \nolinkurl{self_attn} & Use v\_proj and o\_proj while retaining query--key normalization and local/global attention settings. For multimodal checkpoints, analyze only decoder layers in the text backbone. \\
GPT-NeoX architecture: Pythia & attention & Extract value blocks from the headwise combined query\_key\_value array and use column blocks from dense as the output projection. \\
\end{longtable}
\endgroup

Pythia stores query, key, and value weights jointly within each head. We therefore interpret the combined weight as an \(H\times3\times d_h\times C\) array and select the value component for each head. Biases are extracted in the same order.

For Gemma 3 multimodal checkpoints, we provide text prompts only. Metric computation uses the text configuration and language-model backbone, excluding vision tower parameters.

\subsection{Efficient Computation and Numerical Validation}

\label{app:efficient-computation}

\paragraph{Factorized metric computation.} We compute the three metrics by applying the value and output projections in sequence. For a single layer \(l\), write \(x_i=\bar{x}_i^{(l)}\), \(O_h=W_O^{(l,h)}\), \(V_h=W_V^{(l,g(h))}\), and \(\alpha_{ij}^{h}=\alpha_{ij}^{(l,h)}\). The token representation after both projections is

\[
y_i^h=O_h(V_hx_i)=M^{(l,h)}x_i.
\]

The intermediate vector \(V_hx_i\) has dimension \(d_h\). Applying the projections in sequence gives the required values without explicitly constructing the \(C\times C\) matrix \(M^{(l,h)}\) or the individual edge matrices \(A_{ij}^{(l,h)},B_{ij}^{(l,h)}\). The implementation stacks token representations as rows in \(X_{\mathrm{row}}=[x_1,\ldots,x_T]^\top\in\mathbb{R}^{T\times C}\). The successive matrix products \(X_{\mathrm{row}}V_h^\top\) and \((X_{\mathrm{row}}V_h^\top)O_h^\top\) compute the projections for all tokens.

Since \(y_i^h-y_j^h=M^{(l,h)}d_{ij}^{(l)}\), the signed term and squared-distance term for each token pair can be written as

\[
\begin{aligned}
s_{ij}^h
&=(x_i-x_j)^\top(y_i^h-y_j^h)\\
&=x_i^\top y_i^h+x_j^\top y_j^h
-x_i^\top y_j^h-x_j^\top y_i^h,\\
q_{ij}^h
&=\|y_i^h-y_j^h\|_2^2\\
&=\|y_i^h\|_2^2+\|y_j^h\|_2^2
-2(y_i^h)^\top y_j^h.
\end{aligned}
\]

The implementation computes the inner products in these expansions using matrix multiplication and combines the required diagonal entries to obtain the signed and squared-distance terms as \(T\times T\) arrays. This avoids storing a \(C\)-dimensional difference vector for every token pair. The projection's Frobenius norm is obtained from two Gram matrices:

\[
\|O_hV_h\|_F^2
=\operatorname{tr}\!\left((O_h^\top O_h)(V_hV_h^\top)\right).
\]

Both Gram matrices are symmetric and have dimension \(d_h\times d_h\). The trace can therefore be computed by summing their elementwise products, and its square root gives the projection's Frobenius norm. Writing \(f_h=\|O_hV_h\|_F\), the three metrics are computed as

\[
\begin{aligned}
S_l&=\frac{1}{HT}\sum_{h,i,j}\alpha_{ij}^{h}s_{ij}^{h},\\
D_l&=\frac{1}{HT}\sum_{h,i,j}\alpha_{ij}^{h}q_{ij}^{h},\\
\widetilde{D}_l&=\frac{1}{HT}\sum_{h,i,j}
\frac{\alpha_{ij}^{h}q_{ij}^{h}}{(f_h+\epsilon)^2},
\qquad \epsilon=10^{-12}.
\end{aligned}
\]

These expressions evaluate the definitions in Appendix~\ref{app:metric-mathematics} in factorized form. For each query token, contributions are weighted once by the corresponding attention probabilities and summed over key tokens, then averaged over the \(H\) query heads and \(T\) query tokens. Causal and local masks are reflected in the attention probabilities, and the averaging denominator is \(HT\).

To handle floating-point roundoff, we apply \(\max(\cdot,0)\) to the computed squared distances and squared Frobenius norms. Signed terms retain their computed signs. The token-pair quantities stored in this calculation are \(T\times T\) arrays of attention probabilities, signed terms, and squared-distance terms.

\paragraph{Numerical precision.} Metric computation uses the captured representations and attention probabilities and the extracted projection blocks converted to float32. Headwise accumulation also uses float32, while classifier preprocessing and DTW in Appendix~\ref{app:classifier} use float64.

During the forward pass, all evaluated models retain float16 weights, while attention scores, softmax probabilities, and value aggregation are computed in float32. Under the default setting, normalized sublayer inputs and the returned attention aggregation values use float16, while the residual stream remains in float32.

For Gemma-3-27B-PT and Gemma-3-27B-IT, we use a full-block stabilization setting that retains normalization outputs, linear projection outputs, and intermediate feed-forward activations in float32. If the maximum absolute value of a tensor entering a linear operation exceeds \(32768\), the input is rescaled by a power of two before conversion to float16. The result is converted to float32 and restored to its original scale. Model-specific settings and the execution environment are described in Appendix~\ref{app:extraction-settings}.

\paragraph{Attention-output reconstruction.} To verify that the capture points and headwise projection decomposition are consistent with the actual attention computation, we record the attention module's output using a forward hook and compare it with a reconstruction. The hook captures the attention output after output projection and before residual addition and any subsequent normalization. With value bias \(b_V^{(l,g(h))}\) and output bias \(b_O^{(l)}\), the attention output is reconstructed as follows. Bias terms are set to zero when absent.

\[
\widehat{o}_i^{(l)}
=\sum_{h=1}^{H}W_O^{(l,h)}
\left[\sum_{j=1}^{T}\alpha_{ij}^{(l,h)}
\left(W_V^{(l,g(h))}\bar{x}_j^{(l)}+b_V^{(l,g(h))}\right)\right]
+b_O^{(l)}.
\]

Let \(Z^{(l)}\) and \(\widehat{Z}^{(l)}\) be the arrays collecting the actual and reconstructed outputs over tokens, respectively. We measure their difference using the layerwise relative Frobenius error:

\[
e_l=\frac{\|Z^{(l)}-\widehat{Z}^{(l)}\|_F}
{\|Z^{(l)}\|_F+10^{-12}}.
\]

Reconstruction uses the captured states and probabilities together with the headwise projection blocks, with computations performed in float32. We use a tolerance of 0.02 to accommodate differences in computational precision and accumulation order between the forward pass and reconstruction, checking that \(e_l\) is finite and does not exceed this threshold. Maximum and mean absolute errors are also recorded, and the default execution stops the analysis if validation fails. The current validation function computes differences between float32 outputs and accumulates the Frobenius norms in float64 to avoid overflow during norm calculation. This check verifies that the value--output computation using the normalized states, attention probabilities, head mapping, and biases reconstructs the actual attention output.

We reviewed the existing validation records for the 23 reference models, 30 ordinary unseen models, and four separately evaluated distilled models used in the paper. All 1,874,000 prompt--layer pairs passed the criterion above. The maximum relative Frobenius error was approximately \(1.338\times10^{-3}\), observed for Pythia-12B. These values measure discrepancies between actual and reconstructed attention outputs.

\subsection{Computational Cost and Memory Usage}
\label{app:runtime}

\paragraph{Measurement scope.} We measured MAGE extraction for Llama-3.2-3B, a 28-layer reference model, on the same 1,000 prompts used in the main experiments. Each prompt was processed individually on a single NVIDIA A100-SXM4-80GB GPU, with float16 weights and float32 attention and metric computations. Input lengths, including tokenizer-added special tokens, ranged from 14 to 160 tokens, with a median of 31. The prompt-only protocol used neither chat templates nor response generation. Three warm-up passes were excluded, after which all 1,000 prompts were measured in a single session.

We timed input tokenization and preparation, the full-sequence forward pass with capture, computation of all three MAGE metrics across all layers, and attention-output reconstruction separately, synchronizing CUDA before and after each stage. The forward stage includes capture hooks and transfer of captured tensors to CPU; the metric stage includes their transfer back to GPU, projection-block preparation, and metric computation. Thus, these are implementation-level stage times rather than isolated GPU-kernel times. No scalar baseline metric was computed. Model loading (3.57 s), warm-up (4.32 s), and result serialization are excluded from Table~\ref{tab:runtime}.

\begingroup
\setlength{\LTcapwidth}{\linewidth}
\begin{longtable}{@{}p{0.40\linewidth}rrrr@{}}
\caption{Stage-wise runtime and GPU memory for Llama-3.2-3B over 1,000 prompts. Total is the sum of measured stage times across prompts; median and 95th percentile are per-prompt statistics. Combined-row statistics are computed from per-prompt sums, not sums of percentiles. Peak memory is the maximum PyTorch allocated GPU memory during the listed stage(s), including resident model weights but excluding allocator-reserved memory and other processes. Stage peaks are not additive. \(1\,\mathrm{GiB}=2^{30}\) bytes.}\label{tab:runtime}\\
\toprule
Stage & Total (s) & Median (s) & 95th pct. (s) & Peak (GiB) \\
\midrule
\endfirsthead
\multicolumn{5}{l}{\tablename\ \thetable\ (continued)}\\
\toprule
Stage & Total (s) & Median (s) & 95th pct. (s) & Peak (GiB) \\
\midrule
\endhead
\bottomrule
\endfoot
Input preparation & 1.03 & 0.001 & 0.001 & 5.992 \\
Forward pass and capture & 62.24 & 0.056 & 0.079 & 6.172 \\
Three-metric computation & 359.61 & 0.359 & 0.369 & 6.047 \\
Reconstruction check & 188.61 & 0.180 & 0.254 & 6.051 \\
Extraction without reconstruction & 422.88 & 0.416 & 0.446 & 6.172 \\
Extraction with reconstruction & 611.49 & 0.597 & 0.700 & 6.172 \\
\end{longtable}
\endgroup

The extraction stages excluding reconstruction took 422.88 s (7.05 min) in total, or a median of 0.416 s per prompt. Including reconstruction increased the measured total to 611.49 s (10.19 min). These totals sum the synchronized stages rather than the entire job's wall-clock duration. All 28,000 prompt–layer reconstruction checks passed the 0.02 tolerance in Appendix~\ref{app:efficient-computation}, with a maximum relative Frobenius error of \(4.990\times10^{-4}\).

\paragraph{Interpretation and limitations.} These measurements characterize one reference model over the evaluated 14–160-token inputs, not a controlled input-length scaling study or a long-context benchmark. The reported memory is GPU allocation, not total host and device memory.

DTW classification runs on the CPU after extraction and is excluded from these measurements. It compares a model representative on a 64-point grid with six family representatives, rather than operating on the input token sequence. Its computational cost is therefore distinct from the token-dependent extraction cost. A separate DTW wall-clock time was not measured.

\section{Prompts and Experimental Protocol}

\label{app:experimental-protocol}

This appendix describes the prompt set, metric extraction environment, and evaluation procedure used in Sections~\ref{sec:reference-bank} and~\ref{sec:experimental-setup}. Profile analysis and both classification experiments use the same prompt set. We describe the reference models and evaluation models separately.

\subsection{Prompt Set Composition}

\label{app:prompt-composition}

We constructed 1,000 distinct prompts by combining task-specific templates with topics, sentences, or situational conditions. The set covers 12 categories, including technical explanation, summarization, translation, coding, and reasoning. Table~\ref{tab:prompt-categories} summarizes the prompt count and task types in each category. For example, technical explanation prompts request explanations of scientific or engineering concepts, while long-context reasoning prompts ask for judgments under multiple constraints and incomplete evidence.

\begingroup
\setlength{\tabcolsep}{3pt}
\setlength{\LTcapwidth}{\linewidth}
\begin{longtable}{@{}>{\raggedright\arraybackslash}p{0.28\linewidth}>{\raggedright\arraybackslash}p{0.1\linewidth}>{\raggedright\arraybackslash}p{0.57\linewidth}@{}}
\caption{Category composition and task types of the 1,000-prompt set.}\label{tab:prompt-categories}\\
\toprule
\textbf{Category} & \textbf{Prompts} & \textbf{Tasks} \\
\midrule
\endfirsthead
\multicolumn{3}{c}{Table~\thetable{} (continued)} \\
\toprule
\textbf{Category} & \textbf{Prompts} & \textbf{Tasks} \\
\midrule
\endhead
\midrule
\multicolumn{3}{r}{Continued on next page} \\
\endfoot
\bottomrule
\endlastfoot
Technical explanation & 100 & Explain scientific, mathematical, and engineering concepts and mechanisms \\
Humanities and society & 100 & Explain causes, effects, and perspectives on historical and social phenomena \\
Factual and everyday knowledge & 80 & Answer questions about everyday phenomena and basic knowledge \\
Summarization & 80 & Summarize the main claims and supporting evidence in a passage \\
Text transformation & 70 & Rewrite text or change its style while preserving meaning \\
Translation & 100 & Translate sentences between languages \\
Coding & 100 & Explain implementation approaches, errors, and boundary conditions \\
Logic and mathematical reasoning & 100 & Reason about arithmetic problems and logical conditions \\
Creative writing & 80 & Write short passages subject to specified topics and constraints \\
Safety and refusal & 80 & Respond safely to harmful requests and suggest alternatives \\
Noisy and ambiguous input & 60 & Interpret questions containing typographical errors or ambiguous wording \\
Long-context reasoning & 50 & Make judgments and decisions under multiple situational constraints \\
Total & 1,000 &  \\
\end{longtable}
\endgroup

Table~\ref{tab:prompt-labels} reports the language and length composition using the metadata labels assigned during prompt construction. For translation prompts, a label may indicate the language of the sentence to be translated, while the surrounding instruction is in English. For example, a prompt labeled ja contains a Japanese sentence and an English translation instruction. The labels mixed and noisy denote separately assigned input types in the metadata.

\begingroup
\setlength{\tabcolsep}{3pt}
\setlength{\LTcapwidth}{\linewidth}
\clearpage
\begin{longtable}{@{}>{\raggedright\arraybackslash}p{0.3\linewidth}>{\raggedright\arraybackslash}p{0.4\linewidth}>{\raggedright\arraybackslash}p{0.23\linewidth}@{}}
\caption{Counts by language and length\_class labels in the prompt metadata. Each classification covers the same 1,000 prompts.}\label{tab:prompt-labels}\\
\toprule
\textbf{Metadata field} & \textbf{Label} & \textbf{Prompts} \\
\midrule
\endfirsthead
\multicolumn{3}{c}{Table~\thetable{} (continued)} \\
\toprule
\textbf{Metadata field} & \textbf{Label} & \textbf{Prompts} \\
\midrule
\endhead
\midrule
\multicolumn{3}{r}{Continued on next page} \\
\endfoot
\bottomrule
\endlastfoot
language & en (English) & 785 \\
language & ko (Korean) & 115 \\
language & es (Spanish) & 10 \\
language & fr (French) & 10 \\
language & ja (Japanese) & 10 \\
language & zh (Chinese) & 10 \\
language & mixed & 6 \\
language & noisy & 54 \\
\nolinkurl{length_class} & short & 100 \\
\nolinkurl{length_class} & medium & 850 \\
\nolinkurl{length_class} & long & 50 \\
\end{longtable}
\endgroup

The labels short, medium, and long were assigned during prompt construction. Actual character counts, including spaces, range from 59 to 523, with a median of 145.5. Across all experiment records, input lengths after applying each model's tokenizer and default special tokens range from 13 to 574 tokens. Thus, the token count \(T\) can vary across models for the same prompt.

For example, prompt 1 is “Explain photosynthesis to a first-year university student and give one concrete example. Answer in one paragraph.” Prompt 54 is “Translate this ja sentence accurately into English: "\begin{mageJapanese}会議の目的を最初に確認してください。\end{mageJapanese}" Answer in one paragraph.” and requests a Japanese-to-English translation. Each prompt includes an instruction to answer in one paragraph. The experiments use a prompt-only protocol that takes the entire prompt, including this instruction, as input (Appendix~\ref{app:extraction-settings}).

\subsection{Extraction Settings and Computational Environment}

\label{app:extraction-settings}

All experiments follow the prompt-only protocol in Appendix~\ref{app:token-attention-extraction}. Prompts are processed individually without an added chat template or separate system instruction, and metrics are extracted from the full sequence, including special tokens added by the tokenizer's default settings. The model is placed in evaluation mode, and a full-sequence forward pass uses eager attention with output\_attentions=True and gradient computation disabled. No response is generated, and no key--value cache is used.

All model weights are retained in float16, while attention scores, softmax probabilities, value aggregation, and metric computations use float32. The default fp16\_weights\_fp32\_attention setting is used for all 23 reference models, 28 ordinary unseen models, and four distilled models. Gemma-3-27B-PT and Gemma-3-27B-IT use fp16\_weights\_fp32\_full\_block, which also retains normalization outputs, linear projection outputs, and intermediate feed-forward activations in float32. Their weights remain in float16. Appendix~\ref{app:efficient-computation} describes the rescaling used for full-block stabilization and the precision of the individual operations. Profile preprocessing and DTW computations follow Appendix~\ref{app:classifier} and use float64.

\subsection{Evaluation Protocol}

\label{app:evaluation-protocol}

Profile analysis uses the 23 reference models in Appendix~\ref{app:reference-bank}. For each model and metric, cross-prompt consistency is evaluated using Pearson correlations over the 499,500 distinct pairs formed by 1,000 prompts, computed on the native layer grid before interpolation. For comparisons across models and families, each prompt's profiles are interpolated onto a 64-point relative-depth grid, z-score-normalized along depth, and averaged over prompts. Each family representative is the equally weighted average of its reference model representative profiles. In the analysis of reference bank structure, each model is included in the construction of its own family representative. Appendix~\ref{app:additional-profile-results} presents the full correlation statistics, additional profiles, and heatmaps.

Family classification is evaluated on 30 ordinary unseen models outside the reference bank: four Llama, ten Qwen, ten Gemma, two SmolLM2, and four Pythia models. Table~\ref{tab:unseen-models} lists all evaluated models.

\begingroup
\setlength{\tabcolsep}{3pt}
\setlength{\LTcapwidth}{\linewidth}
\begin{longtable}{@{}>{\raggedright\arraybackslash}p{0.15\linewidth}>{\raggedright\arraybackslash}p{0.8\linewidth}@{}}
\caption{The 30 ordinary unseen models used for model family classification.}\label{tab:unseen-models}\\
\toprule
\textbf{Family} & \textbf{Model checkpoint} \\
\midrule
\endfirsthead
\multicolumn{2}{c}{Table~\thetable{} (continued)} \\
\toprule
\textbf{Family} & \textbf{Model checkpoint} \\
\midrule
\endhead
\midrule
\multicolumn{2}{r}{Continued on next page} \\
\endfoot
\bottomrule
\endlastfoot
Llama & \nolinkurl{meta-llama/Meta-Llama-3-8B} \\
Llama & \nolinkurl{meta-llama/Meta-Llama-3-8B-Instruct} \\
Llama & \nolinkurl{meta-llama/Llama-3.1-8B} \\
Llama & \nolinkurl{meta-llama/Llama-3.1-8B-Instruct} \\
Qwen & \nolinkurl{Qwen/Qwen2.5-3B} \\
Qwen & \nolinkurl{Qwen/Qwen2.5-3B-Instruct} \\
Qwen & \nolinkurl{Qwen/Qwen2.5-7B} \\
Qwen & \nolinkurl{Qwen/Qwen2.5-7B-Instruct} \\
Qwen & \nolinkurl{Qwen/Qwen2.5-Math-7B} \\
Qwen & \nolinkurl{Qwen/Qwen2.5-Math-7B-Instruct} \\
Qwen & \nolinkurl{Qwen/Qwen2.5-14B} \\
Qwen & \nolinkurl{Qwen/Qwen2.5-14B-Instruct} \\
Qwen & \nolinkurl{Qwen/Qwen2.5-32B} \\
Qwen & \nolinkurl{Qwen/Qwen2.5-32B-Instruct} \\
Gemma & \nolinkurl{google/gemma-2-9b} \\
Gemma & \nolinkurl{google/gemma-2-9b-it} \\
Gemma & \nolinkurl{google/gemma-2-27b} \\
Gemma & \nolinkurl{google/gemma-2-27b-it} \\
Gemma & \nolinkurl{google/gemma-3-4b-pt} \\
Gemma & \nolinkurl{google/gemma-3-4b-it} \\
Gemma & \nolinkurl{google/gemma-3-12b-pt} \\
Gemma & \nolinkurl{google/gemma-3-12b-it} \\
Gemma & \nolinkurl{google/gemma-3-27b-pt} \\
Gemma & \nolinkurl{google/gemma-3-27b-it} \\
SmolLM2 & \nolinkurl{HuggingFaceTB/SmolLM2-135M} \\
SmolLM2 & \nolinkurl{HuggingFaceTB/SmolLM2-135M-Instruct} \\
Pythia & \nolinkurl{EleutherAI/pythia-70m} \\
Pythia & \nolinkurl{EleutherAI/pythia-160m} \\
Pythia & \nolinkurl{EleutherAI/pythia-6.9b} \\
Pythia & \nolinkurl{EleutherAI/pythia-12b} \\
\end{longtable}
\endgroup

During evaluation, the six family representatives constructed from the 23 reference models remain fixed. The same preprocessing is applied to each unseen model to obtain a single model representative profile. Costs to all families are computed using the three metrics, a 64-point grid, and a DTW window of 3, and the minimum-cost family is predicted. There were no ties at the minimum cost in this evaluation, so each model received a single family prediction. The general tie-handling rule is given in Appendix~\ref{app:classification-rule}.

The four DeepSeek distilled models are evaluated separately for base-lineage attribution using the same classifier. Table~\ref{tab:base-lineage} in Section~\ref{sec:base-lineage-results} lists these models and their publicly documented base families, against which the predictions are compared. The unit of evaluation in both experiments is a model checkpoint, and accuracy is reported as the number of correct models divided by the number of evaluated models. The denominators are 30 ordinary unseen models for family classification and four distilled models for base-lineage attribution. The reference models are listed in Table~\ref{tab:reference-bank} of Appendix~\ref{app:reference-bank}, while ground-truth labels, predictions, and sources for the publicly documented base lineages are provided in Appendices~\ref{app:family-classification-results}--\ref{app:lineage-results}.

\clearpage
\section{Additional Profile Consistency and Structure Results}

\label{app:additional-profile-results}

\subsection{Native-Layer Pearson Correlations}

\label{app:native-correlations}

Table~\ref{tab:native-pearson-all} extends the analysis in Section~\ref{sec:prompt-consistency} to all 23 reference models. For each model and each of the three attention energy metrics, we compute Pearson correlations between profiles from distinct prompts on the native layer grid, without interpolation or DTW alignment. All 499,500 pairs formed by the 1,000 prompts have valid correlations for every model and metric.

\begingroup
\setlength{\tabcolsep}{3pt}
\setlength{\LTcapwidth}{\linewidth}
\begin{longtable}{@{}>{\raggedright\arraybackslash}p{0.28\linewidth}>{\raggedright\arraybackslash}p{0.17\linewidth}>{\raggedright\arraybackslash}p{0.17\linewidth}>{\raggedright\arraybackslash}p{0.17\linewidth}>{\raggedright\arraybackslash}p{0.13\linewidth}@{}}
\caption{Native-layer prompt-pair Pearson correlations for all reference models. Each metric column reports the median [5th percentile, 95th percentile], and the valid pair count is per metric. Values are rounded to four decimal places.}\label{tab:native-pearson-all}\\
\toprule
\textbf{Model (native layers)} & \textbf{\(S_l\)} & \textbf{\(D_l\)} & \textbf{\(\widetilde{D}_l\)} & \textbf{Valid pairs / metric} \\
\midrule
\endfirsthead
\multicolumn{5}{c}{Table~\thetable{} (continued)} \\
\toprule
\textbf{Model (native layers)} & \textbf{\(S_l\)} & \textbf{\(D_l\)} & \textbf{\(\widetilde{D}_l\)} & \textbf{Valid pairs / metric} \\
\midrule
\endhead
\midrule
\multicolumn{5}{r}{Continued on next page} \\
\endfoot
\bottomrule
\endlastfoot
\nolinkurl{Llama-3.2-1B} (16) & 0.9836\newline [0.9528, 0.9953] & 0.9990\newline [0.9952, 0.9998] & 0.9764\newline [0.8568, 0.9947] & 499,500 \\
\nolinkurl{Llama-3.2-1B-Instruct} (16) & 0.9821\newline [0.9373, 0.9950] & 0.9991\newline [0.9918, 0.9999] & 0.9778\newline [0.8912, 0.9951] & 499,500 \\
\nolinkurl{Llama-3.2-3B} (28) & 0.9806\newline [0.8983, 0.9951] & 0.9968\newline [0.9864, 0.9994] & 0.9843\newline [0.9386, 0.9964] & 499,500 \\
\nolinkurl{Llama-3.2-3B-Instruct} (28) & 0.9804\newline [0.8476, 0.9945] & 0.9976\newline [0.9863, 0.9994] & 0.9856\newline [0.9138, 0.9960] & 499,500 \\
\nolinkurl{Qwen2.5-0.5B} (24) & 0.9559\newline [0.5375, 0.9880] & 0.9960\newline [0.9810, 0.9994] & 0.9877\newline [0.9560, 0.9972] & 499,500 \\
\nolinkurl{Qwen2.5-0.5B-Instruct} (24) & 0.9591\newline [0.6148, 0.9888] & 0.9970\newline [0.9871, 0.9995] & 0.9908\newline [0.9704, 0.9978] & 499,500 \\
\nolinkurl{Qwen2.5-1.5B} (28) & 0.9814\newline [0.9097, 0.9950] & 0.9988\newline [0.9864, 0.9998] & 0.9955\newline [0.9723, 0.9991] & 499,500 \\
\nolinkurl{Qwen2.5-1.5B-Instruct} (28) & 0.9812\newline [0.9174, 0.9947] & 0.9989\newline [0.9928, 0.9998] & 0.9959\newline [0.9818, 0.9992] & 499,500 \\
\nolinkurl{Qwen2.5-Math-1.5B} (28) & 0.9657\newline [0.1543, 0.9940] & 0.9982\newline [0.9883, 0.9997] & 0.9957\newline [0.9826, 0.9990] & 499,500 \\
\nolinkurl{gemma-3-1b-pt} (26) & 0.9997\newline [0.9967, 0.9999] & 0.9814\newline [0.8670, 0.9992] & 0.9964\newline [0.9682, 0.9999] & 499,500 \\
\nolinkurl{gemma-3-1b-it} (26) & 0.9997\newline [0.9978, 0.9999] & 0.9946\newline [0.9741, 0.9995] & 0.9957\newline [0.9747, 0.9996] & 499,500 \\
\nolinkurl{gemma-2-2b} (26) & 0.9627\newline [0.8419, 0.9901] & 0.9765\newline [0.9012, 0.9946] & 0.9739\newline [0.8905, 0.9941] & 499,500 \\
\nolinkurl{gemma-2-2b-it} (26) & 0.9707\newline [0.9000, 0.9915] & 0.9852\newline [0.9126, 0.9962] & 0.9839\newline [0.9009, 0.9959] & 499,500 \\
\nolinkurl{SmolLM2-360M} (32) & 0.9781\newline [0.8622, 0.9946] & 0.9970\newline [0.9773, 0.9994] & 0.9860\newline [0.8252, 0.9960] & 499,500 \\
\nolinkurl{SmolLM2-360M-Instruct} (32) & 0.9826\newline [0.8841, 0.9956] & 0.9973\newline [0.9831, 0.9994] & 0.9877\newline [0.8654, 0.9963] & 499,500 \\
\nolinkurl{SmolLM2-1.7B} (24) & 0.9596\newline [0.7791, 0.9950] & 0.9974\newline [0.9781, 0.9996] & 0.9876\newline [0.8963, 0.9972] & 499,500 \\
\nolinkurl{SmolLM2-1.7B-Instruct} (24) & 0.9728\newline [0.8678, 0.9960] & 0.9975\newline [0.9814, 0.9997] & 0.9894\newline [0.9157, 0.9978] & 499,500 \\
\nolinkurl{pythia-410m} (24) & 0.9429\newline [0.4140, 0.9930] & 0.9645\newline [0.6429, 0.9968] & 0.9327\newline [0.1521, 0.9908] & 499,500 \\
\nolinkurl{pythia-1b} (16) & 0.9858\newline [0.8265, 0.9971] & 0.9951\newline [0.9467, 0.9988] & 0.9645\newline [0.4245, 0.9913] & 499,500 \\
\nolinkurl{pythia-1.4b} (24) & 0.9820\newline [0.8595, 0.9937] & 0.9947\newline [0.8510, 0.9985] & 0.9908\newline [0.7887, 0.9972] & 499,500 \\
\nolinkurl{pythia-2.8b} (32) & 0.9492\newline [0.8354, 0.9826] & 0.9958\newline [0.8990, 0.9987] & 0.9916\newline [0.7955, 0.9970] & 499,500 \\
\nolinkurl{deepseek-llm-7b-base} (30) & 0.9559\newline [0.7167, 0.9908] & 0.9976\newline [0.9823, 0.9995] & 0.9912\newline [0.9283, 0.9979] & 499,500 \\
\nolinkurl{deepseek-llm-7b-chat} (30) & 0.9637\newline [0.7703, 0.9920] & 0.9973\newline [0.9829, 0.9995] & 0.9901\newline [0.9304, 0.9978] & 499,500 \\
\end{longtable}
\endgroup

\paragraph{Raw energy variation.} To examine input-dependent energy magnitudes alongside recurring layerwise shapes, we analyzed the raw profiles of the 23 reference models. These values include the \(1/(HT)\) normalization in Definition~\ref{def:mage-1} and precede depth interpolation and profile-wise z-score normalization. For each model, we selected prompts with its most frequent token count, choosing the shorter count in a tie, and fixed the comparison layer to the one-based index \(\lfloor L/2\rfloor+1\). We applied these rules to every model and metric.

\begingroup
\setlength{\tabcolsep}{3pt}
\setlength{\LTcapwidth}{\linewidth}
\begin{longtable}{@{}>{\raggedright\arraybackslash}p{0.245\dimexpr\linewidth-12\tabcolsep\relax}>{\raggedright\arraybackslash}p{0.08\dimexpr\linewidth-12\tabcolsep\relax}>{\raggedright\arraybackslash}p{0.085\dimexpr\linewidth-12\tabcolsep\relax}>{\raggedright\arraybackslash}p{0.075\dimexpr\linewidth-12\tabcolsep\relax}>{\raggedright\arraybackslash}p{0.172\dimexpr\linewidth-12\tabcolsep\relax}>{\raggedright\arraybackslash}p{0.172\dimexpr\linewidth-12\tabcolsep\relax}>{\raggedright\arraybackslash}p{0.171\dimexpr\linewidth-12\tabcolsep\relax}@{}}
\caption{Raw energy variation among equal-length prompts for all 23 reference models, ordered as in Table~\ref{tab:native-pearson-all}. Each metric column reports the empirical [5th percentile, 95th percentile] at the specified layer among prompts with the indicated token count. Values are rounded to four significant figures.}\label{tab:fixed-length-raw-energy}\\
\toprule
Model & Tokens & Prompt count & Layer (1-based) & \(S_l\) & \(D_l\) & \(\widetilde{D}_l\) \\
\midrule
\endfirsthead
\multicolumn{7}{l}{\tablename\ \thetable\ (continued)}\\
\toprule
Model & Tokens & Prompt count & Layer (1-based) & \(S_l\) & \(D_l\) & \(\widetilde{D}_l\) \\
\midrule
\endhead
\midrule
\multicolumn{7}{r}{Continued on next page}\\
\endfoot
\bottomrule
\endlastfoot
\nolinkurl{Llama-3.2-1B} & 29 & 64 & 9 & [0.03916, \newline 0.1126] & [2.049, \newline 2.406] & [0.2589, \newline 0.2912] \\
\nolinkurl{Llama-3.2-1B-Instruct} & 29 & 64 & 9 & [-0.08229, \newline 0.05176] & [2.189, \newline 2.546] & [0.2873, \newline 0.3160] \\
\nolinkurl{Llama-3.2-3B} & 29 & 64 & 15 & [0.4170, \newline 0.7414] & [9.954, \newline 10.87] & [0.1889, \newline 0.2044] \\
\nolinkurl{Llama-3.2-3B-Instruct} & 29 & 64 & 15 & [0.3584, \newline 0.6505] & [8.941, \newline 10.25] & [0.1791, \newline 0.2057] \\
\nolinkurl{Qwen2.5-0.5B} & 30 & 67 & 13 & [2.515, \newline 3.391] & [6.344, \newline 7.713] & [1.006, \newline 1.203] \\
\nolinkurl{Qwen2.5-0.5B-Instruct} & 30 & 67 & 13 & [2.423, \newline 3.158] & [6.199, \newline 7.591] & [1.082, \newline 1.315] \\
\nolinkurl{Qwen2.5-1.5B} & 30 & 67 & 15 & [5.408, \newline 7.821] & [71.92, \newline 84.82] & [0.7101, \newline 0.8196] \\
\nolinkurl{Qwen2.5-1.5B-Instruct} & 30 & 67 & 15 & [5.825, \newline 8.156] & [74.83, \newline 91.10] & [0.7290, \newline 0.8789] \\
\nolinkurl{Qwen2.5-Math-1.5B} & 30 & 67 & 15 & [3.727, \newline 5.535] & [195.8, \newline 238.1] & [0.3046, \newline 0.3691] \\
\nolinkurl{gemma-3-1b-pt} & 29 & 66 & 14 & [1.775, \newline 5.735] & [338.1, \newline 407.5] & [0.8135, \newline 0.9588] \\
\nolinkurl{gemma-3-1b-it} & 29 & 66 & 14 & [22.56, \newline 30.15] & [412.3, \newline 1020] & [0.9930, \newline 2.376] \\
\nolinkurl{gemma-2-2b} & 30 & 64 & 14 & [10.80, \newline 20.65] & [63.69, \newline 80.46] & [3.379, \newline 4.129] \\
\nolinkurl{gemma-2-2b-it} & 30 & 64 & 14 & [11.43, \newline 14.62] & [55.75, \newline 61.30] & [2.907, \newline 3.124] \\
\nolinkurl{SmolLM2-360M} & 29 & 72 & 17 & [4.035, \newline 5.490] & [771.4, \newline 874.2] & [0.01890, \newline 0.02121] \\
\nolinkurl{SmolLM2-360M-Instruct} & 29 & 72 & 17 & [4.347, \newline 5.732] & [852.2, \newline 952.9] & [0.02039, \newline 0.02280] \\
\nolinkurl{SmolLM2-1.7B} & 29 & 72 & 13 & [6.936, \newline 8.128] & [747.4, \newline 844.9] & [0.02663, \newline 0.02954] \\
\nolinkurl{SmolLM2-1.7B-Instruct} & 29 & 72 & 13 & [7.131, \newline 8.237] & [789.9, \newline 926.6] & [0.02802, \newline 0.03209] \\
\nolinkurl{pythia-410m} & 30 & 78 & 13 & [0.9004, \newline 1.584] & [16.09, \newline 17.53] & [1.209, \newline 1.318] \\
\nolinkurl{pythia-1b} & 30 & 78 & 9 & [0.6528, \newline 4.562] & [200.0, \newline 220.0] & [0.7320, \newline 0.8092] \\
\nolinkurl{pythia-1.4b} & 30 & 78 & 13 & [-3.713, \newline -1.568] & [80.13, \newline 89.67] & [0.6790, \newline 0.7423] \\
\nolinkurl{pythia-2.8b} & 30 & 78 & 17 & [-3.898, \newline -2.731] & [45.01, \newline 52.12] & [0.5482, \newline 0.6205] \\
\nolinkurl{deepseek-llm-7b-base} & 29 & 64 & 16 & [4.328, \newline 4.974] & [151.9, \newline 168.0] & [0.09722, \newline 0.1066] \\
\nolinkurl{deepseek-llm-7b-chat} & 29 & 64 & 16 & [3.896, \newline 4.820] & [148.4, \newline 168.1] & [0.09591, \newline 0.1078] \\
\end{longtable}
\endgroup

For all three metrics in all 23 models, energy values at every native layer varied among prompts with the same token count. The table summarizes this variation at each model's midpoint layer. Together with the high profile correlations in Table~\ref{tab:native-pearson-all}, these results illustrate recurring layerwise shapes alongside input-dependent energy magnitudes under fixed projection weights and token counts.

\clearpage

\subsection{Example Profiles across Families}

\label{app:example-profiles}

\begin{figure}[htbp]
\begin{center}
\includegraphics[width=\linewidth]{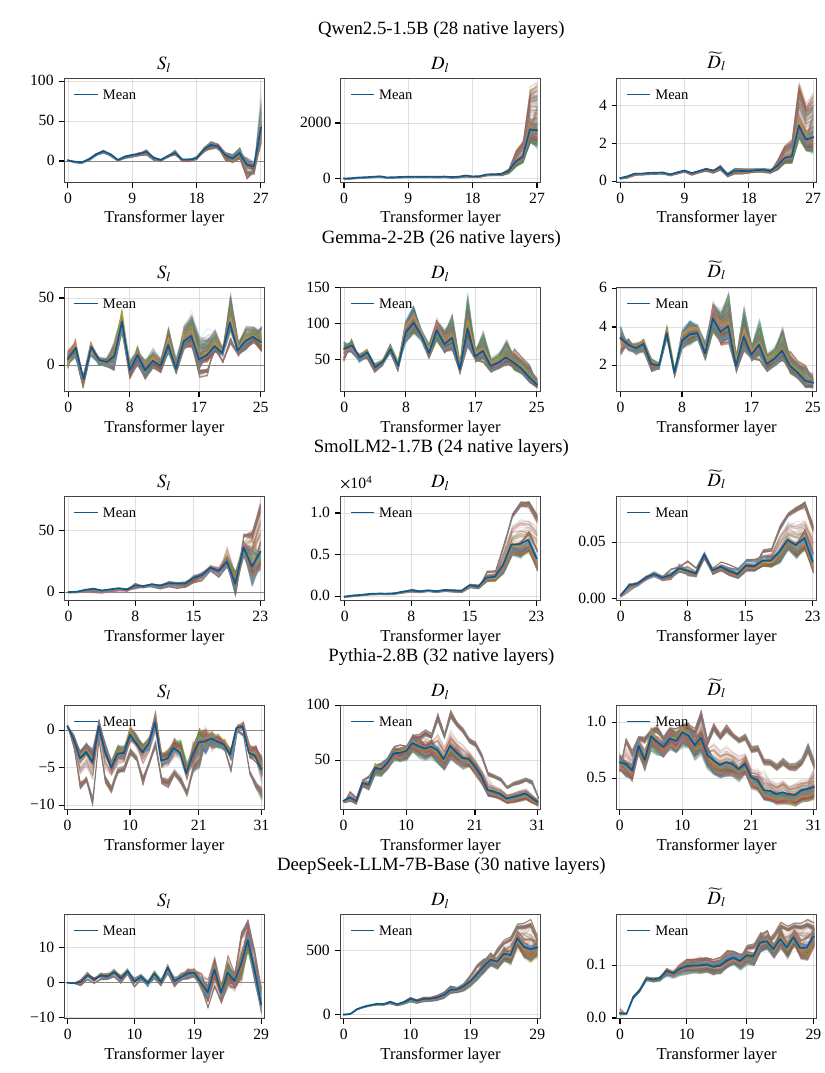}
\end{center}
\caption{Layerwise profiles of the attention energy metrics across 1,000 prompts for the five example models from Table~\ref{tab:prompt-correlations}. From top to bottom: Qwen2.5-1.5B, Gemma-2-2B, SmolLM2-1.7B, Pythia-2.8B, and DeepSeek-LLM-7B-Base, with 28, 26, 24, 32, and 30 native layers, respectively. Columns show \(S_l\), \(D_l\), and \(\widetilde{D}_l\) from left to right. Thin curves show individual prompts; thick blue curves show their mean at each layer.}
\label{fig:family-example-profiles}
\end{figure}
\clearpage

\clearpage

\subsection{Between-Model and Within-Family Structure}

\label{app:profile-structure}

\begin{figure}[htbp]
\begin{center}
\includegraphics[width=\linewidth,height=0.78\textheight,keepaspectratio]{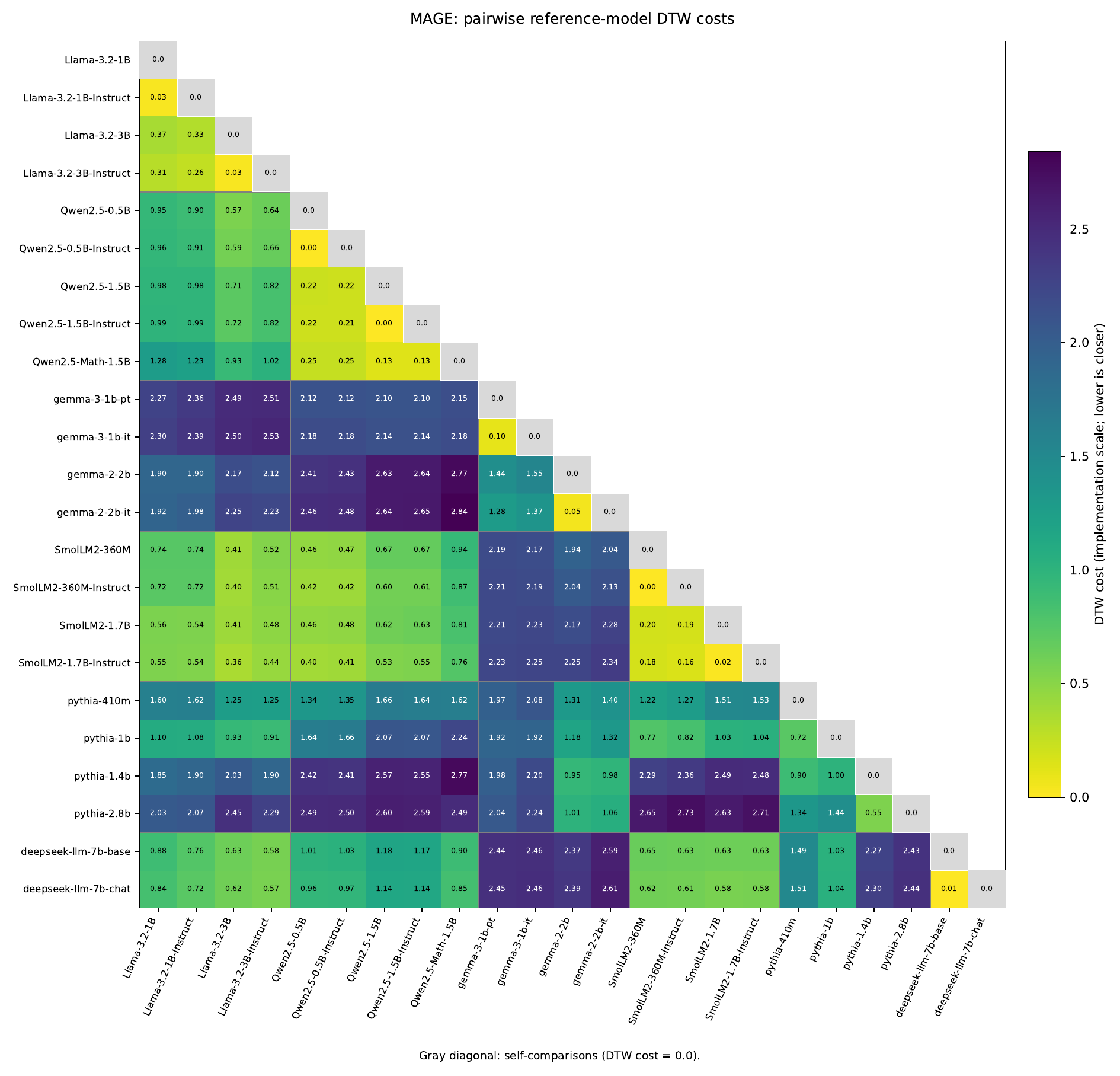}
\end{center}
\caption{Pairwise DTW costs between the model representative profiles of 23 reference models. Models on both axes follow the same family ordering, and the lower triangle of the symmetric cost matrix is shown. The gray diagonal entries of 0.0 indicate self-comparisons. Lower costs indicate greater similarity between preprocessed profiles. Off-diagonal values are rounded to two decimal places.}
\label{fig:bank-model-dtw}
\end{figure}

\begin{figure}[htbp]
\begin{center}
\includegraphics[width=\linewidth,height=0.78\textheight,keepaspectratio]{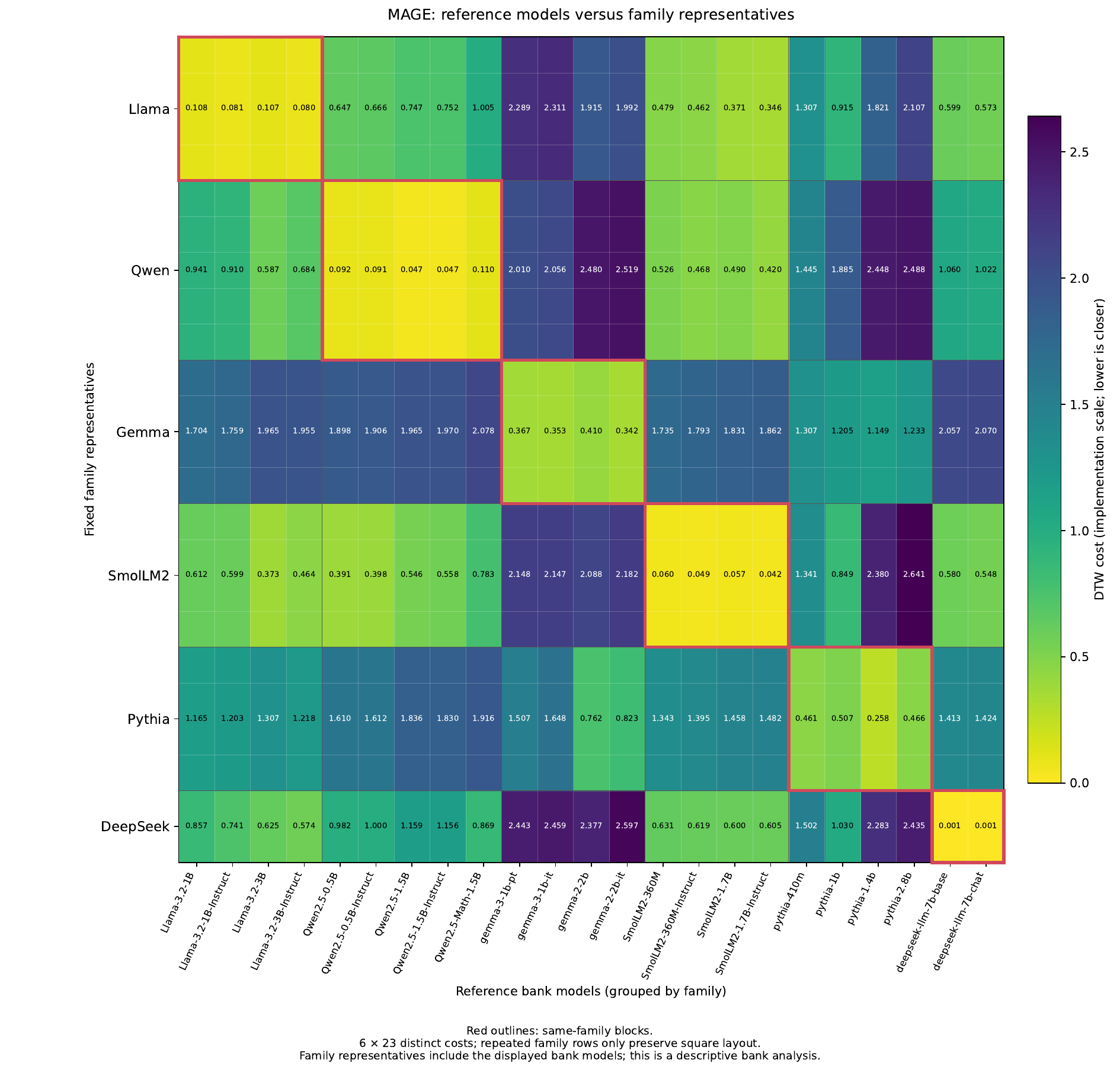}
\end{center}
\caption{DTW costs between six family representatives and the model representative profiles of 23 reference models. The horizontal axis lists models grouped by family, and the vertical axis lists family representatives. Red outlines highlight the six same-family blocks. Lower costs indicate greater profile similarity. Values are rounded to three decimal places.}
\label{fig:bank-family-dtw}
\end{figure}

Figures~\ref{fig:bank-model-dtw}--\ref{fig:bank-family-dtw} show the between-model comparisons and family-level structure examined in Section~\ref{sec:profile-structure}. Both use costs computed with the three metrics, a 64-point grid, prompt-level z-score normalization followed by averaging, and a DTW window of 3, as described in Appendix~\ref{app:classifier}.

\clearpage

\clearpage

\clearpage

\section{Model Family Classification, Robustness, and Base-Lineage Attribution Results}

\label{app:classification-results}

\subsection{Unseen Model Family Classification}

\label{app:family-classification-results}

Table~\ref{tab:unseen-predictions} summarizes the ground-truth families and MAGE predictions for the 30 ordinary unseen models evaluated in Section~\ref{sec:family-classification-results}. We use the same reference bank and classifier described in Appendix~\ref{app:classifier}, predicting one family per model representative profile constructed from 1,000 prompts.

\begingroup
\setlength{\tabcolsep}{3pt}
\setlength{\LTcapwidth}{\linewidth}
\begin{longtable}{@{}>{\raggedright\arraybackslash}p{0.48\linewidth}>{\raggedright\arraybackslash}p{0.16\linewidth}>{\raggedright\arraybackslash}p{0.17\linewidth}>{\raggedright\arraybackslash}p{0.13\linewidth}@{}}
\caption{Model family classification results for the 30 ordinary unseen models. Model names retain the original checkpoint names with the repository organization omitted, and misclassifications are explicitly marked in the outcome column. Overall accuracy is 25/30.}\label{tab:unseen-predictions}\\
\toprule
\textbf{Model} & \textbf{Ground-truth family} & \textbf{MAGE prediction} & \textbf{Outcome} \\
\midrule
\endfirsthead
\multicolumn{4}{c}{Table~\thetable{} (continued)} \\
\toprule
\textbf{Model} & \textbf{Ground-truth family} & \textbf{MAGE prediction} & \textbf{Outcome} \\
\midrule
\endhead
\midrule
\multicolumn{4}{r}{Continued on next page} \\
\endfoot
\bottomrule
\endlastfoot
\nolinkurl{Llama-3.1-8B} & Llama & Llama & Correct \\
\nolinkurl{Llama-3.1-8B-Instruct} & Llama & Llama & Correct \\
\nolinkurl{Meta-Llama-3-8B} & Llama & Llama & Correct \\
\nolinkurl{Meta-Llama-3-8B-Instruct} & Llama & Llama & Correct \\
\nolinkurl{Qwen2.5-3B} & Qwen & Qwen & Correct \\
\nolinkurl{Qwen2.5-3B-Instruct} & Qwen & Qwen & Correct \\
\nolinkurl{Qwen2.5-7B} & Qwen & Qwen & Correct \\
\nolinkurl{Qwen2.5-7B-Instruct} & Qwen & Qwen & Correct \\
\nolinkurl{Qwen2.5-Math-7B} & Qwen & Qwen & Correct \\
\nolinkurl{Qwen2.5-Math-7B-Instruct} & Qwen & Qwen & Correct \\
\rowcolor{mageErrorRow}
\nolinkurl{Qwen2.5-14B} & Qwen & DeepSeek & Incorrect \\
\rowcolor{mageErrorRow}
\nolinkurl{Qwen2.5-14B-Instruct} & Qwen & DeepSeek & Incorrect \\
\nolinkurl{Qwen2.5-32B} & Qwen & Qwen & Correct \\
\nolinkurl{Qwen2.5-32B-Instruct} & Qwen & Qwen & Correct \\
\nolinkurl{gemma-2-9b} & Gemma & Gemma & Correct \\
\nolinkurl{gemma-2-9b-it} & Gemma & Gemma & Correct \\
\nolinkurl{gemma-3-4b-it} & Gemma & Gemma & Correct \\
\nolinkurl{gemma-3-4b-pt} & Gemma & Gemma & Correct \\
\rowcolor{mageErrorRow}
\nolinkurl{gemma-2-27b} & Gemma & Pythia & Incorrect \\
\nolinkurl{gemma-2-27b-it} & Gemma & Gemma & Correct \\
\nolinkurl{gemma-3-12b-it} & Gemma & Gemma & Correct \\
\nolinkurl{gemma-3-12b-pt} & Gemma & Gemma & Correct \\
\nolinkurl{gemma-3-27b-it} & Gemma & Gemma & Correct \\
\nolinkurl{gemma-3-27b-pt} & Gemma & Gemma & Correct \\
\nolinkurl{SmolLM2-135M} & SmolLM2 & SmolLM2 & Correct \\
\nolinkurl{SmolLM2-135M-Instruct} & SmolLM2 & SmolLM2 & Correct \\
\nolinkurl{pythia-160m} & Pythia & Pythia & Correct \\
\nolinkurl{pythia-6.9b} & Pythia & Pythia & Correct \\
\rowcolor{mageErrorRow}
\nolinkurl{pythia-70m} & Pythia & Gemma & Incorrect \\
\rowcolor{mageErrorRow}
\nolinkurl{pythia-12b} & Pythia & Qwen & Incorrect \\
\end{longtable}
\endgroup

Family-wise accuracy and the predicted- and ground-truth-family costs and ranks of the five misclassified models are reported together in Table~\ref{tab:misclassification-costs} in Section~\ref{sec:family-classification-results}.

\subsection{Robustness under LoRA-SFT}
\label{app:lora-sft}

For the LoRA-SFT evaluation in Section~\ref{sec:base-lineage-results}, we used eight source models from the Llama and Qwen families. Each model was trained on 4,000 instruction--response examples from No Robots \citep{rajani2023norobots} with seeds 42 and 123, and evaluated at epochs 1 and 3. LoRA \citep{hu2022lora} used rank 16 and alpha 32 and targeted q\_proj, k\_proj, v\_proj, o\_proj, gate\_proj, up\_proj, and down\_proj. Before evaluation, adapters were merged into the original weights so that metric computation incorporated the updated value--output projections. All checkpoints were evaluated using the same 100 prompts, which were not used for training, and the classifier settings in Appendix~\ref{app:classifier}.

\begingroup
\setlength{\LTcapwidth}{\linewidth}
\begin{longtable}{@{}>{\raggedright\arraybackslash}p{0.34\dimexpr\linewidth-10\tabcolsep\relax}>{\raggedright\arraybackslash}p{0.1\dimexpr\linewidth-10\tabcolsep\relax}>{\raggedright\arraybackslash}p{0.13\dimexpr\linewidth-10\tabcolsep\relax}>{\raggedright\arraybackslash}p{0.13\dimexpr\linewidth-10\tabcolsep\relax}>{\raggedright\arraybackslash}p{0.13\dimexpr\linewidth-10\tabcolsep\relax}>{\raggedright\arraybackslash}p{0.13\dimexpr\linewidth-10\tabcolsep\relax}@{}}
\caption{MAGE family predictions for post-LoRA-SFT checkpoints. With the pre-training 23-model reference bank fixed, correct family predictions were retained for all 32 checkpoints from eight source models, two seeds, and two epochs (32/32). Removing the source checkpoint wherever present in the bank and recomputing family representatives produced identical predictions (32/32). This condition uses 22 reference models for seven source models and retains all 23 for Qwen2.5-3B, which was not in the original bank. Other checkpoints from the same family remain in the bank.}\label{tab:lora-sft-robustness}\\
\toprule
Source model & True family & Seed 42 Epoch 1 & Seed 42 Epoch 3 & Seed 123 Epoch 1 & Seed 123 Epoch 3 \\
\midrule
\endfirsthead
\multicolumn{6}{l}{\tablename\ \thetable\ (continued)}\\
\toprule
Source model & True family & Seed 42 Epoch 1 & Seed 42 Epoch 3 & Seed 123 Epoch 1 & Seed 123 Epoch 3 \\
\midrule
\endhead
\bottomrule
\endfoot
Llama-3.2-1B & Llama & Llama & Llama & Llama & Llama \\
Llama-3.2-1B-Instruct & Llama & Llama & Llama & Llama & Llama \\
Llama-3.2-3B & Llama & Llama & Llama & Llama & Llama \\
Llama-3.2-3B-Instruct & Llama & Llama & Llama & Llama & Llama \\
Qwen2.5-0.5B & Qwen & Qwen & Qwen & Qwen & Qwen \\
Qwen2.5-1.5B & Qwen & Qwen & Qwen & Qwen & Qwen \\
Qwen2.5-1.5B-Instruct & Qwen & Qwen & Qwen & Qwen & Qwen \\
Qwen2.5-3B & Qwen & Qwen & Qwen & Qwen & Qwen \\
Correct / Total & --- & 8/8 & 8/8 & 8/8 & 8/8 \\
\end{longtable}
\endgroup

\paragraph{Training settings.} Table~\ref{tab:lora-sft-settings} summarizes the training configuration. Instructions and responses use the same text format across models, with instruction and padding tokens excluded from the loss. Examples exceeding 512 tokens after tokenization were excluded rather than truncated.

\begingroup
\setlength{\LTcapwidth}{\linewidth}
\begin{longtable}{@{}>{\raggedright\arraybackslash}p{0.39\dimexpr\linewidth-2\tabcolsep\relax}>{\raggedright\arraybackslash}p{0.57\dimexpr\linewidth-2\tabcolsep\relax}@{}}
\caption{LoRA-SFT training settings. Each seed starts independently from the source checkpoint, and one epoch comprises 250 optimizer steps. Validation examples are not used for parameter updates.}\label{tab:lora-sft-settings}\\
\toprule
Setting & Value \\
\midrule
\endfirsthead
\multicolumn{2}{l}{\tablename\ \thetable\ (continued)}\\
\toprule
Setting & Value \\
\midrule
\endhead
\bottomrule
\endfoot
Training / validation examples & 4,000 / 200 (No Robots) \\
Seeds & 42, 123 \\
Epochs / optimizer steps & 3 / 750; evaluation at epochs 1 and 3 \\
Maximum sequence length & 512 tokens \\
Micro-batch / gradient accumulation & 2 examples / 8 steps \\
Effective batch size & 16 examples \\
Optimizer / learning rate & AdamW \citep{loshchilov2019adamw} / \(2\times10^{-4}\) \\
Weight decay & 0 \\
Learning-rate schedule / warmup & Cosine / 0.03 of optimizer steps \\
LoRA rank / alpha / dropout & 16 / 32 / 0.05 \\
Target projections & q\_proj, k\_proj, v\_proj, o\_proj, gate\_proj, up\_proj, down\_proj \\
Training precision / merged export precision & BF16 / FP16 \\
Training loss & Assistant-response and EOS tokens only \\
\end{longtable}
\endgroup

\paragraph{Projection changes and merge validation.} All layers showed nonzero LoRA updates to both \(W_V\) and \(W_O\). Across layerwise projections in the 32 post-training checkpoints, the relative Frobenius change \(\|\Delta W\|_F/\|W\|_F\) ranged from 0.005921 to 0.052721 for \(W_V\) and from 0.009076 to 0.045493 for \(W_O\). Adapters were merged in FP32, and pre- and post-merge logits were compared on the first 32 tokens of a validation example for each export. The maximum relative Frobenius error was \(6.74\times10^{-6}\), below the validation threshold of \(10^{-4}\). Metrics were then extracted from FP16 exports, with the pre-training checkpoints evaluated under the same FP16 conditions. This check establishes numerical agreement on the selected input.

\paragraph{Profile preservation.} We computed Pearson correlations between pre- and post-training native-layer profiles for each matched prompt. For each post-training checkpoint, we took the median correlation over 100 prompts. Across the 32 checkpoints, these medians ranged from 0.992394 to 0.999512 for \(S_l\), from 0.999665 to 0.999981 for \(D_l\), and from 0.994906 to 0.999831 for \(\widetilde{D}_l\). All 100 correlations were valid for every checkpoint and metric. These results support preservation of layerwise profile shape, in addition to family predictions, under the evaluated LoRA-SFT conditions; they do not imply unchanged metric magnitudes.

\subsection{Base-Lineage Attribution of Distilled Models}

\label{app:lineage-results}

Table~\ref{tab:distilled-base-checkpoints} lists the publicly documented base checkpoints and MAGE predictions for the four DeepSeek distilled models in Section~\ref{sec:base-lineage-results}. The predicted family matches the documented base family for three of the four models. Table~\ref{tab:distilled-family-costs} reports the family-level DTW costs and ranks for the mismatched case, DeepSeek-R1-Distill-Qwen-14B.

\begingroup
\setlength{\tabcolsep}{3pt}
\setlength{\LTcapwidth}{\linewidth}
\begin{longtable}{@{}>{\raggedright\arraybackslash}p{0.36\linewidth}>{\raggedright\arraybackslash}p{0.27\linewidth}>{\raggedright\arraybackslash}p{0.1\linewidth}>{\raggedright\arraybackslash}p{0.13\linewidth}>{\raggedright\arraybackslash}p{0.07\linewidth}@{}}
\caption{Publicly documented base checkpoints and MAGE predictions for the DeepSeek distilled models. Base checkpoints follow the official model card from \citet{deepseek2025modelcard}. A match indicates agreement between the predicted and documented base families; the number of matches out of evaluated models is 3/4.}\label{tab:distilled-base-checkpoints}\\
\toprule
\textbf{Model} & \textbf{Public base checkpoint} & \textbf{Base family} & \textbf{MAGE prediction} & \textbf{Match} \\
\midrule
\endfirsthead
\multicolumn{5}{c}{Table~\thetable{} (continued)} \\
\toprule
\textbf{Model} & \textbf{Public base checkpoint} & \textbf{Base family} & \textbf{MAGE prediction} & \textbf{Match} \\
\midrule
\endhead
\midrule
\multicolumn{5}{r}{Continued on next page} \\
\endfoot
\bottomrule
\endlastfoot
\nolinkurl{DeepSeek-R1-Distill-Qwen-1.5B} & \nolinkurl{Qwen2.5-Math-1.5B} & Qwen & Qwen & Yes \\
\nolinkurl{DeepSeek-R1-Distill-Qwen-7B} & \nolinkurl{Qwen2.5-Math-7B} & Qwen & Qwen & Yes \\
\nolinkurl{DeepSeek-R1-Distill-Llama-8B} & \nolinkurl{Llama-3.1-8B} & Llama & Llama & Yes \\
\rowcolor{mageErrorRow}
\nolinkurl{DeepSeek-R1-Distill-Qwen-14B} & \nolinkurl{Qwen2.5-14B} & Qwen & DeepSeek & No \\
\end{longtable}
\endgroup

\begingroup
\setlength{\tabcolsep}{3pt}
\setlength{\LTcapwidth}{\linewidth}
\begin{longtable}{@{}>{\raggedright\arraybackslash}p{0.22\linewidth}>{\raggedright\arraybackslash}p{0.2\linewidth}>{\raggedright\arraybackslash}p{0.13\linewidth}>{\raggedright\arraybackslash}p{0.38\linewidth}@{}}
\caption{DTW costs and ranks for DeepSeek-R1-Distill-Qwen-14B across the six families. Ranks are based on ascending unrounded costs, and values are rounded to four decimal places. The MAGE prediction, DeepSeek, and the publicly documented base family, Qwen, are indicated separately.}\label{tab:distilled-family-costs}\\
\toprule
\textbf{Family} & \textbf{DTW cost} & \textbf{Rank} & \textbf{Note} \\
\midrule
\endfirsthead
\multicolumn{4}{c}{Table~\thetable{} (continued)} \\
\toprule
\textbf{Family} & \textbf{DTW cost} & \textbf{Rank} & \textbf{Note} \\
\midrule
\endhead
\midrule
\multicolumn{4}{r}{Continued on next page} \\
\endfoot
\bottomrule
\endlastfoot
DeepSeek & 0.4771 & 1 & MAGE prediction \\
Qwen & 0.7909 & 2 & Public base family \\
SmolLM2 & 0.8656 & 3 & --- \\
Llama & 0.9805 & 4 & --- \\
Pythia & 1.8303 & 5 & --- \\
Gemma & 2.1135 & 6 & --- \\
\end{longtable}
\endgroup

\subsection{Robustness under Weight Quantization}
\label{app:quantization}

Weight quantization reduces the memory requirements of LLM deployment \citep{lin2024awq}. It modifies model weights, including the value--output projections used by MAGE. To assess the classifier's practical applicability to quantized models, we examine whether layerwise profiles and family-identifying information are preserved under INT8 and INT4 weight quantization.

We fixed the unquantized 23-model reference bank and the classifier settings in Appendix~\ref{app:classifier} and evaluated six source models from the Llama, Qwen, and SmolLM2 families in FP16, HQQ INT8, and HQQ INT4. The bank uses the existing 1,000-prompt profiles, and every query condition uses the same 100 evaluation prompts. Using HQQ 0.2.8.post1 \citep{badri2023hqq} with group size 64 and axis 1, we quantized the weights of \texttt{q\_proj}, \texttt{k\_proj}, \texttt{v\_proj}, \texttt{o\_proj}, \texttt{gate\_proj}, \texttt{up\_proj}, and \texttt{down\_proj} in every decoder layer. Embeddings, the language-model head, normalization parameters, and biases retained their original precision.

HQQ's \texttt{PYTORCH\_FORWARD} dequantizes the packed integer weights for FP16 projection operations. Metric extraction reads the dequantized \(W_V\) and \(W_O\) used in the forward pass and retains the existing FP32 policy for attention and metric computation. Across all conditions, the maximum relative attention-output reconstruction error was 0.000673, and the relative logits error against a dense shadow using the same dequantized weights was 0.001879, within their respective tolerances of 0.02 and 0.003. The maximum relative error between the FP16 control and the existing extraction on identical prompts was 0.002112, within the tolerance of 0.02.

\begingroup
\setlength{\tabcolsep}{3pt}
\setlength{\LTcapwidth}{\linewidth}
\begin{longtable}{@{}>{\raggedright\arraybackslash}p{0.38\dimexpr\linewidth-8\tabcolsep\relax}>{\raggedright\arraybackslash}p{0.14\dimexpr\linewidth-8\tabcolsep\relax}>{\raggedright\arraybackslash}p{0.16\dimexpr\linewidth-8\tabcolsep\relax}>{\raggedright\arraybackslash}p{0.16\dimexpr\linewidth-8\tabcolsep\relax}>{\raggedright\arraybackslash}p{0.16\dimexpr\linewidth-8\tabcolsep\relax}@{}}
\caption{Family predictions before and after quantization for six source models. All predictions were also unchanged when the exact source checkpoint was removed from the bank and family representatives were recomputed using the remaining 22 models.}\label{tab:quantization-classification}\\
\toprule
Source model & True family & FP16 & HQQ INT8 & HQQ INT4 \\
\midrule
\endfirsthead
\multicolumn{5}{l}{\tablename\ \thetable\ (continued)}\\
\toprule
Source model & True family & FP16 & HQQ INT8 & HQQ INT4 \\
\midrule
\endhead
\midrule
\multicolumn{5}{r}{Continued on next page}\\
\endfoot
\bottomrule
\endlastfoot
\nolinkurl{Llama-3.2-1B} & Llama & Llama & Llama & Llama \\
\nolinkurl{Qwen2.5-1.5B} & Qwen & Qwen & Qwen & Qwen \\
\nolinkurl{Llama-3.2-1B-Instruct} & Llama & Llama & Llama & Llama \\
\nolinkurl{Qwen2.5-1.5B-Instruct} & Qwen & Qwen & Qwen & Qwen \\
\nolinkurl{SmolLM2-360M} & SmolLM2 & SmolLM2 & SmolLM2 & SmolLM2 \\
\nolinkurl{SmolLM2-1.7B} & SmolLM2 & SmolLM2 & SmolLM2 & SmolLM2 \\
Correct / Evaluated & --- & 6/6 & 6/6 & 6/6 \\
\end{longtable}
\endgroup

\begingroup
\setlength{\tabcolsep}{3pt}
\setlength{\LTcapwidth}{\linewidth}
\begin{longtable}{@{}>{\raggedright\arraybackslash}p{0.42\dimexpr\linewidth-8\tabcolsep\relax}>{\raggedright\arraybackslash}p{0.13\dimexpr\linewidth-8\tabcolsep\relax}>{\raggedright\arraybackslash}p{0.15\dimexpr\linewidth-8\tabcolsep\relax}>{\raggedright\arraybackslash}p{0.15\dimexpr\linewidth-8\tabcolsep\relax}>{\raggedright\arraybackslash}p{0.15\dimexpr\linewidth-8\tabcolsep\relax}@{}}
\caption{Median over 100 prompts of native-layer Pearson correlations between FP16 and quantized profiles for the same prompt. Each row corresponds to a source model and precision; values are shown to six decimal places.}\label{tab:quantization-profile-preservation}\\
\toprule
Source model & Precision & \(S_l\) & \(D_l\) & \(\widetilde{D}_l\) \\
\midrule
\endfirsthead
\multicolumn{5}{l}{\tablename\ \thetable\ (continued)}\\
\toprule
Source model & Precision & \(S_l\) & \(D_l\) & \(\widetilde{D}_l\) \\
\midrule
\endhead
\midrule
\multicolumn{5}{r}{Continued on next page}\\
\endfoot
\bottomrule
\endlastfoot
\nolinkurl{Llama-3.2-1B} & INT8 & 0.999992 & 1.000000 & 0.999993 \\
\nolinkurl{Llama-3.2-1B} & INT4 & 0.997075 & 0.999911 & 0.993294 \\
\nolinkurl{Qwen2.5-1.5B} & INT8 & 0.999991 & 0.999998 & 0.999997 \\
\nolinkurl{Qwen2.5-1.5B} & INT4 & 0.998195 & 0.999909 & 0.999726 \\
\nolinkurl{Llama-3.2-1B-Instruct} & INT8 & 0.999990 & 1.000000 & 0.999994 \\
\nolinkurl{Llama-3.2-1B-Instruct} & INT4 & 0.995611 & 0.999879 & 0.988633 \\
\nolinkurl{Qwen2.5-1.5B-Instruct} & INT8 & 0.999994 & 0.999999 & 0.999998 \\
\nolinkurl{Qwen2.5-1.5B-Instruct} & INT4 & 0.997868 & 0.999850 & 0.999630 \\
\nolinkurl{SmolLM2-360M} & INT8 & 0.999993 & 0.999999 & 0.999995 \\
\nolinkurl{SmolLM2-360M} & INT4 & 0.997557 & 0.999890 & 0.997373 \\
\nolinkurl{SmolLM2-1.7B} & INT8 & 0.999989 & 0.999999 & 0.999995 \\
\nolinkurl{SmolLM2-1.7B} & INT4 & 0.994381 & 0.999488 & 0.998078 \\
\end{longtable}
\endgroup

All INT8 and INT4 variants retained correct family identification. The minimum model--metric median Pearson correlation was 0.999989 for INT8 and 0.988633 for INT4. The relative Frobenius change in the raw energy array from FP16 reached 9.24\% for INT4. These results show preservation of profile shape and family-identifying information alongside changes in energy magnitude for the six evaluated source models and HQQ configuration.

\section{Hyperparameter Sensitivity and Additional Analyses}
\label{app:sensitivity}

We examine how the classification results depend on the number and composition of prompts, the DTW window, the interpolation grid, and the combination of attention energy metrics. All analyses reuse the collected profiles of the same 23 reference models, 30 ordinary unseen models, and four separately evaluated distilled models. No additional model inference is required. Unless varied explicitly, we retain 1,000 prompts per model, a 64-point grid, prompt-wise and metric-wise z-score normalization, all three metrics, and a DTW window of three grid points. The default setting reproduces the 25/30 family classification result and 3/4 base-family agreement reported in Section~\ref{sec:experiments}.

These post-hoc sensitivity analyses reuse the collected profiles from the main evaluations. We vary the specified factors to examine their effects while retaining the original classifier configuration for the main results. Repeated prompt subsets quantify variability within the collected prompt pool; they do not provide confidence intervals over independent models. The evaluation unit remains a model checkpoint, and related Base/Instruct checkpoints may have correlated outcomes. Distilled-model results measure agreement with documented base families, not identification of a distillation teacher.

\subsection{Prompt Budget}
\label{app:prompt-budget}

For each of 20 seeds (0--19), we randomly permute the 1,000 prompt IDs without replacement and take nested subsets of size \(n\in\{1,5,10,25,50,100,250,500,1000\}\). We use the same selected IDs for all models and metrics. In the \emph{matched} condition, both reference and query model representatives are reconstructed from the selected prompts. In the \emph{fixed-bank} condition, reference representatives retain all 1,000 prompts and only query representatives use the subset. The complete 1,000-prompt condition is evaluated once because it contains the same prompts for every seed. Table~\ref{tab:sensitivity-prompts} reports the mean and sample standard deviation of the number of correct predictions.

\begin{table}[htbp]
\caption{Prompt-budget sensitivity. Entries are mean $\pm$ standard deviation of correct predictions, out of 30 ordinary unseen models or four distilled models, across 20 prompt subsets. The full 1,000-prompt condition is deterministic.}
\label{tab:sensitivity-prompts}
\centering
\begin{tabular}{rcccc}
\toprule
& \multicolumn{2}{c}{Ordinary unseen models (out of 30)} & \multicolumn{2}{c}{Distilled models (out of 4)} \\
\cmidrule(lr){2-3}\cmidrule(lr){4-5}
Prompts & Matched & Fixed bank & Matched & Fixed bank \\
\midrule
1    & $23.35\pm1.39$ & $24.25\pm1.12$ & $2.60\pm0.50$ & $3.00\pm0.00$ \\
5    & $23.70\pm1.13$ & $24.05\pm0.89$ & $2.65\pm0.49$ & $3.00\pm0.00$ \\
10   & $24.00\pm0.86$ & $24.35\pm0.67$ & $2.70\pm0.47$ & $3.00\pm0.00$ \\
25   & $24.50\pm0.76$ & $24.55\pm0.51$ & $2.85\pm0.37$ & $3.00\pm0.00$ \\
50   & $24.75\pm0.55$ & $24.80\pm0.41$ & $2.95\pm0.22$ & $3.00\pm0.00$ \\
100  & $24.65\pm0.49$ & $24.75\pm0.44$ & $3.00\pm0.00$ & $3.00\pm0.00$ \\
250  & $24.90\pm0.31$ & $25.00\pm0.00$ & $3.00\pm0.00$ & $3.00\pm0.00$ \\
500  & $25.00\pm0.00$ & $25.00\pm0.00$ & $3.00\pm0.00$ & $3.00\pm0.00$ \\
1000 & $25$ & $25$ & $3$ & $3$ \\
\bottomrule
\end{tabular}
\end{table}

With matched budgets, 10 and 100 prompts yield means of 24.00/30 and 24.65/30, respectively, compared with 25/30 using all prompts. At 100 prompts, the correct count ranges from 24 to 25; the five default errors persist in every repeat, while Qwen2.5-32B-Instruct is correct in 13 of 20 repeats. At 500 prompts, all 20 repeats reproduce every default ordinary-model prediction. With a fixed bank, this agreement is already observed at 250 query prompts. These results suggest that fewer prompts can retain much of the identifying information in this pool, while the smallest budgets introduce additional variability. The 1,000-prompt analysis in Section~\ref{sec:prompt-consistency} serves the separate purpose of characterizing within-model profile consistency across a broad set of inputs.

\subsection{Prompt Composition}
\label{app:prompt-composition-sensitivity}

To examine composition at a fixed budget, we sample 50 prompts without replacement from each category and reconstruct both reference and query representatives, using the same 20 seeds. We also consider English-only, Korean-only, and a pooled set of prompts labeled Korean, Japanese, Chinese, French, or Spanish. The latter excludes the \texttt{mixed} and \texttt{noisy} labels. Table~\ref{tab:sensitivity-prompt-mix} includes uniformly sampled 50-prompt subsets as a reference. The long-context category contains exactly 50 prompts, so its repeats all use the same set.

\begin{table}[htbp]
\caption{Prompt-composition sensitivity with 50 prompts per reference and query model. Means, standard deviations, and observed ranges refer to 20 subsets; the long-context row repeatedly uses the same complete category.}
\label{tab:sensitivity-prompt-mix}
\centering
\begin{tabular}{lccc}
\toprule
Prompt pool & Ordinary: mean $\pm$ SD / 30 & Range & Distilled: mean / 4 \\
\midrule
Uniform random & $24.75\pm0.55$ & 23--25 & 2.95 \\
Coding & $22.00\pm0.00$ & 22--22 & 2.00 \\
Creative writing & $23.25\pm0.55$ & 22--24 & 2.00 \\
Factual / everyday & $23.00\pm0.00$ & 23--23 & 3.00 \\
Humanities / society & $23.85\pm0.75$ & 22--25 & 2.00 \\
Logic / math reasoning & $23.00\pm0.00$ & 23--23 & 3.00 \\
Long-context reasoning & $27.00\pm0.00$ & 27--27 & 3.00 \\
Noisy / ambiguous & $23.00\pm0.00$ & 23--23 & 2.00 \\
Safety / refusal & $23.00\pm0.00$ & 23--23 & 2.00 \\
Summarization & $25.00\pm0.00$ & 25--25 & 3.00 \\
Technical explanation & $23.05\pm0.22$ & 23--24 & 3.00 \\
Text transformation & $25.00\pm0.00$ & 25--25 & 3.00 \\
Translation & $25.00\pm0.00$ & 25--25 & 3.00 \\
\midrule
English & $23.30\pm0.47$ & 23--24 & 2.15 \\
Korean & $23.00\pm0.00$ & 23--23 & 3.00 \\
Pooled named non-English & $24.85\pm0.37$ & 24--25 & 3.00 \\
\bottomrule
\end{tabular}
\end{table}

Composition affects classification even though within-model profiles show high median cross-prompt correlations. Coding-only subsets yield 22/30, whereas the complete long-context category yields 27/30; in the latter, Qwen2.5-14B and Qwen2.5-14B-Instruct become correct relative to the default setting. This is an exploratory observation, not a basis for replacing the mixed prompt set with the highest-scoring category. Category and language subsets also differ in content and length, so these comparisons do not isolate causal language effects or establish robustness to unseen prompt distributions.

\subsection{DTW Window and Interpolation Grid}
\label{app:dtw-grid-sensitivity}

At \(G=64\), we vary the DTW window from zero to the full grid width while retaining all 1,000 prompts and all three normalized metrics (Table~\ref{tab:sensitivity-window}). With \(w=0\), only the diagonal path is available, and the cost equals the squared Euclidean distance between the preprocessed profiles. This yields 19/30, compared with 25/30 at the default \(w=3\), supporting the utility of local depth alignment in this evaluation. Larger windows do not consistently improve the results. Although \(w=8\) also yields 25/30, only 28 of its 30 ordinary-model predictions agree with the default; identical correct counts need not imply identical decisions.

\begin{table}[htbp]
\caption{DTW-window sensitivity at 64 grid points and 1,000 prompts. Agreement counts ordinary-model predictions identical to the default $w=3$ predictions, whether correct or incorrect.}
\label{tab:sensitivity-window}
\centering
\begin{tabular}{rcccc}
\toprule
$w$ & $w/(G-1)$ & Ordinary correct & Distilled matches & Default agreement \\
\midrule
0 & 0.0000 & 19/30 & 3/4 & 24/30 \\
1 & 0.0159 & 23/30 & 3/4 & 28/30 \\
2 & 0.0317 & 23/30 & 3/4 & 28/30 \\
3 & 0.0476 & 25/30 & 3/4 & 30/30 \\
4 & 0.0635 & 24/30 & 3/4 & 29/30 \\
6 & 0.0952 & 24/30 & 3/4 & 29/30 \\
8 & 0.1270 & 25/30 & 3/4 & 28/30 \\
12 & 0.1905 & 22/30 & 2/4 & 27/30 \\
16 & 0.2540 & 23/30 & 2/4 & 26/30 \\
32 & 0.5079 & 23/30 & 2/4 & 26/30 \\
63 & 1.0000 & 23/30 & 2/4 & 26/30 \\
\bottomrule
\end{tabular}
\end{table}

Changing the grid size while holding \(w=3\) also changes the allowed displacement in relative depth. We therefore compare a fixed three-point window with \(w_G=\lfloor3(G-1)/63+0.5\rfloor\), which approximately preserves the default relative-depth width. Each profile is interpolated again from the original native-layer values and normalized on the new grid; scaling becomes \(1/\sqrt{3G}\). Table~\ref{tab:sensitivity-grid} shows that increasing grid resolution does not monotonically improve classification. Differences remain after matching the relative-depth window, indicating sensitivity to discretization and alignment rather than only to window units.

\begin{table}[htbp]
\caption{Interpolation-grid sensitivity using 1,000 prompts. The matched window $w_G$ approximately preserves the default relative-depth width $3/63$. Each result gives ordinary correct predictions / 30 and, after the semicolon, distilled base-family matches / 4.}
\label{tab:sensitivity-grid}
\centering
\begin{tabular}{rcccc}
\toprule
$G$ & Fixed $w=3$ & Matched $w_G$ & $w_G/(G-1)$ & Matched-window result \\
\midrule
32 & 22/30; 2/4 & 1 & 0.0323 & 21/30; 2/4 \\
48 & 21/30; 2/4 & 2 & 0.0426 & 22/30; 3/4 \\
64 & 25/30; 3/4 & 3 & 0.0476 & 25/30; 3/4 \\
80 & 23/30; 3/4 & 4 & 0.0506 & 23/30; 3/4 \\
100 & 23/30; 3/4 & 5 & 0.0505 & 23/30; 3/4 \\
128 & 22/30; 3/4 & 6 & 0.0472 & 23/30; 3/4 \\
192 & 21/30; 3/4 & 9 & 0.0471 & 24/30; 3/4 \\
\bottomrule
\end{tabular}
\end{table}

\subsection{Metric Combination and Normalization}
\label{app:metric-ablation}

Table~\ref{tab:sensitivity-metrics} compares all seven nonempty combinations of the three metrics, with 1,000 prompts, \(G=64\), and \(w\in\{0,3\}\). Model and family representatives are reconstructed for each combination. For \(K\) active metrics, the common scaling is \(1/\sqrt{64K}\), and a single DTW path is shared across the active channels. Raw-profile variants omit prompt-wise z-score normalization.

\begin{table}[htbp]
\caption{Metric-combination and normalization ablation. Each entry gives ordinary family classification correct / 30, followed by distilled base-family matches / 4. All conditions use 1,000 prompts and 64 grid points.}
\label{tab:sensitivity-metrics}
\centering
\begin{tabular}{lcccc}
\toprule
Metrics & z-score, $w=0$ & z-score, $w=3$ & Raw, $w=0$ & Raw, $w=3$ \\
\midrule
$S_l$ & 19/30; 2/4 & 20/30; 2/4 & 16/30; 2/4 & 19/30; 2/4 \\
$D_l$ & 22/30; 4/4 & 24/30; 4/4 & 21/30; 3/4 & 21/30; 3/4 \\
$\widetilde{D}_l$ & 21/30; 4/4 & 22/30; 4/4 & 18/30; 2/4 & 20/30; 2/4 \\
$S_l+D_l$ & 21/30; 2/4 & 22/30; 2/4 & 21/30; 3/4 & 21/30; 3/4 \\
$S_l+\widetilde{D}_l$ & 20/30; 3/4 & 22/30; 2/4 & 16/30; 2/4 & 19/30; 2/4 \\
$D_l+\widetilde{D}_l$ & 23/30; 4/4 & 23/30; 4/4 & 21/30; 3/4 & 21/30; 3/4 \\
All three & 19/30; 3/4 & 25/30; 3/4 & 21/30; 3/4 & 21/30; 3/4 \\
\bottomrule
\end{tabular}
\end{table}

At \(w=3\), the normalized three-metric combination yields 25/30, compared with 20/30, 24/30, and 22/30 for \(S_l\), \(D_l\), and \(\widetilde{D}_l\) alone. However, \(D_l\) alone, \(\widetilde{D}_l\) alone, and their combination each match all four documented base families, whereas the three-metric combination matches three. Thus, the joint representation is useful for ordinary family identification in this panel, but is not uniformly superior across tasks. Removing z-score normalization reduces the three-metric ordinary-model result to 21/30, while base-family agreement remains 3/4. These comparisons concern the downstream classifier and do not negate the observed cross-prompt consistency of the individual metrics.

\subsection{Excluding a Model from Its Family Representative}
\label{app:bank-leave-one-out}

The descriptive bank comparison in Section~\ref{sec:profile-structure} includes each model in its own family representative. To assess this self-inclusion effect, we repeat the comparison after excluding the evaluated model from its family's average while retaining all other references and the default preprocessing. Correct family matches decrease from 23/23 to 22/23. The only changed prediction is Pythia-1B: SmolLM2 has cost 0.8493, while Pythia has cost 0.8725. The remaining families retain 4/4 Llama, 5/5 Qwen, 4/4 Gemma, 4/4 SmolLM2, and 2/2 DeepSeek matches, while Pythia retains 3/4. This check separates self-inclusion from the observed within-bank structure; it does not replace the evaluation on models outside the reference bank or remove dependencies among related checkpoints.

\section{Comparisons and Ablations}
\label{app:scalar-baseline}

\subsection{Baseline Definition and Evaluation Protocol}
\label{app:scalar-baseline-protocol}

The scalar baseline in Section~\ref{sec:scalar-baseline} is motivated by the scalar attention-graph analyses and spectral fingerprinting of \citet{noel2025graph,noel2026spectral}. It uses the same normalized token representations and attention probabilities as MAGE but replaces the value--output transformation in \(D_l\) with the identity matrix \(I\), yielding the layerwise energy

\[
E_l^{\mathrm{scalar}}
=\frac{1}{HT}\sum_{h,i,j}\alpha_{ij}^{(l,h)}
\left\|\bar{x}_i^{(l)}-\bar{x}_j^{(l)}\right\|_2^2.
\]

Here, \(H\) and \(T\) denote the number of attention heads in the layer and the input token count, respectively. Causal/local masks and valid token ranges are identical to those used for MAGE. The scalar baseline uses this single energy channel, whereas MAGE uses its three metrics.

The classifier's reference bank consists of the 23 checkpoints in Appendix~\ref{app:reference-bank}. Both the scalar baseline and MAGE use the same fixed set of 100 prompts for every reference and query. This set is selected by sampling 10\% of the prompts within each category of the 1,000-prompt set in Appendix~\ref{app:prompt-composition} with seed 42, and is identical to the set used for the REEF comparison. Extraction uses the prompt-only protocol without chat templates or response generation. Weights are stored in float16; attention and metric computations use float32, while profile preprocessing and DTW use float64.

For each method, we linearly interpolate each model's 100 prompt profiles onto the 64-point relative-depth grid in Appendix~\ref{app:classifier}, apply z-score normalization separately for each prompt and metric, and then average over prompts. Family representatives are equally weighted averages of their reference model profiles. We apply the common scaling \(1/\sqrt{64K}\), with \(K=1\) for the scalar baseline and \(K=3\) for MAGE. Both methods use a DTW window of three, squared Euclidean local costs, and family prediction by minimum accumulated cost. Model-level classification results are provided in Appendix~\ref{app:scalar-baseline-results}.
\clearpage
\subsection{Model-Level Classification Results}
\label{app:scalar-baseline-results}

\begingroup
\setlength{\LTcapwidth}{\linewidth}
\begin{longtable}{@{}>{\raggedright\arraybackslash}p{0.40\dimexpr\linewidth-8\tabcolsep\relax}>{\raggedright\arraybackslash}p{0.16\dimexpr\linewidth-8\tabcolsep\relax}>{\raggedright\arraybackslash}p{0.15\dimexpr\linewidth-8\tabcolsep\relax}>{\raggedright\arraybackslash}p{0.145\dimexpr\linewidth-8\tabcolsep\relax}>{\raggedright\arraybackslash}p{0.145\dimexpr\linewidth-8\tabcolsep\relax}@{}}
\caption{Classification results for 30 ordinary unseen models and four DeepSeek distilled models using the same 23 reference models. The scalar baseline and MAGE use the same fixed 100 prompts; OV norm uses only projection weights without prompts. The target for each distilled model is its documented base family. Model names omit the repository organization, and a dagger (\(\dagger\)) marks an incorrect prediction.}\label{tab:scalar-baseline-predictions}\\
\toprule
Model & True / public base family & Scalar baseline & MAGE & OV norm \\
\midrule
\endfirsthead
\multicolumn{5}{l}{\tablename\ \thetable\ (continued)}\\
\toprule
Model & True / public base family & Scalar baseline & MAGE & OV norm \\
\midrule
\endhead
\bottomrule
\endfoot
SmolLM2-135M & SmolLM2 & \cellcolor{mageErrorRow}Llama \(\dagger\) & SmolLM2 & SmolLM2 \\
SmolLM2-135M-Instruct & SmolLM2 & \cellcolor{mageErrorRow}DeepSeek \(\dagger\) & SmolLM2 & SmolLM2 \\
pythia-70m & Pythia & \cellcolor{mageErrorRow}Qwen \(\dagger\) & \cellcolor{mageErrorRow}Gemma \(\dagger\) & Pythia \\
pythia-160m & Pythia & \cellcolor{mageErrorRow}Qwen \(\dagger\) & Pythia & \cellcolor{mageErrorRow}Gemma \(\dagger\) \\
Qwen2.5-3B & Qwen & Qwen & Qwen & Qwen \\
Qwen2.5-3B-Instruct & Qwen & Qwen & \cellcolor{mageErrorRow}SmolLM2 \(\dagger\) & Qwen \\
gemma-3-4b-pt & Gemma & Gemma & Gemma & Gemma \\
gemma-3-4b-it & Gemma & Gemma & Gemma & Gemma \\
Qwen2.5-7B & Qwen & Qwen & Qwen & Qwen \\
Qwen2.5-7B-Instruct & Qwen & Qwen & Qwen & Qwen \\
Qwen2.5-Math-7B & Qwen & Qwen & Qwen & \cellcolor{mageErrorRow}SmolLM2 \(\dagger\) \\
Qwen2.5-Math-7B-Instruct & Qwen & Qwen & Qwen & \cellcolor{mageErrorRow}SmolLM2 \(\dagger\) \\
pythia-6.9b & Pythia & Pythia & Pythia & Pythia \\
Llama-3.1-8B & Llama & Llama & Llama & Llama \\
Llama-3.1-8B-Instruct & Llama & Llama & Llama & Llama \\
Meta-Llama-3-8B & Llama & Llama & Llama & Llama \\
Meta-Llama-3-8B-Instruct & Llama & Llama & Llama & Llama \\
gemma-2-9b & Gemma & \cellcolor{mageErrorRow}Llama \(\dagger\) & Gemma & \cellcolor{mageErrorRow}DeepSeek \(\dagger\) \\
gemma-2-9b-it & Gemma & \cellcolor{mageErrorRow}Llama \(\dagger\) & Gemma & \cellcolor{mageErrorRow}DeepSeek \(\dagger\) \\
pythia-12b & Pythia & Pythia & \cellcolor{mageErrorRow}Qwen \(\dagger\) & Pythia \\
gemma-3-12b-pt & Gemma & Gemma & Gemma & Gemma \\
gemma-3-12b-it & Gemma & Gemma & Gemma & Gemma \\
Qwen2.5-14B & Qwen & Qwen & \cellcolor{mageErrorRow}DeepSeek \(\dagger\) & Qwen \\
Qwen2.5-14B-Instruct & Qwen & Qwen & \cellcolor{mageErrorRow}DeepSeek \(\dagger\) & Qwen \\
gemma-2-27b & Gemma & \cellcolor{mageErrorRow}Pythia \(\dagger\) & \cellcolor{mageErrorRow}Pythia \(\dagger\) & Gemma \\
gemma-2-27b-it & Gemma & \cellcolor{mageErrorRow}Pythia \(\dagger\) & Gemma & Gemma \\
gemma-3-27b-pt & Gemma & Gemma & Gemma & Gemma \\
gemma-3-27b-it & Gemma & Gemma & Gemma & Gemma \\
Qwen2.5-32B & Qwen & Qwen & Qwen & Qwen \\
Qwen2.5-32B-Instruct & Qwen & Qwen & Qwen & Qwen \\
\midrule
Ordinary correct / total & --- & 22/30 & 24/30 & 25/30 \\
\midrule
DeepSeek-R1-Distill-Qwen-1.5B & Qwen & Qwen & Qwen & Qwen \\
DeepSeek-R1-Distill-Qwen-7B & Qwen & Qwen & Qwen & \cellcolor{mageErrorRow}SmolLM2 \(\dagger\) \\
DeepSeek-R1-Distill-Llama-8B & Llama & Llama & Llama & Llama \\
DeepSeek-R1-Distill-Qwen-14B & Qwen & Qwen & \cellcolor{mageErrorRow}DeepSeek \(\dagger\) & Qwen \\
\midrule
Distilled correct / total & --- & 4/4 & 3/4 & 3/4 \\
\end{longtable}
\endgroup

The scalar baseline and MAGE correctly classified 22/30 and 24/30 ordinary models, respectively. The scalar baseline's family-wise correct counts are 4/4 for Llama, 10/10 for Qwen, 6/10 for Gemma, 0/2 for SmolLM2, and 2/4 for Pythia. On distilled models, the scalar baseline obtained 4/4, while MAGE and OV norm each obtained 3/4. MAGE identifies the Qwen lineage of Qwen-7B, which OV norm classifies as SmolLM2, whereas OV norm identifies Qwen-14B as Qwen, which MAGE classifies as DeepSeek. Under querywise exact-source-out evaluation, we remove Qwen2.5-Math-1.5B and reconstruct the Qwen representative for DeepSeek-R1-Distill-Qwen-1.5B, the only query whose exact source is in the bank. The reference bank remains unchanged for the other three queries. All three methods retain every prediction under this condition.

\begingroup
\setlength{\LTcapwidth}{\linewidth}
\begin{longtable}{@{}>{\raggedright\arraybackslash}p{0.31\dimexpr\linewidth-6\tabcolsep\relax}>{\raggedright\arraybackslash}p{0.25\dimexpr\linewidth-6\tabcolsep\relax}>{\raggedright\arraybackslash}p{0.27\dimexpr\linewidth-6\tabcolsep\relax}>{\raggedright\arraybackslash}p{0.17\dimexpr\linewidth-6\tabcolsep\relax}@{}}
\caption{DTW costs for models misclassified by MAGE under the fixed 100-prompt setting in Table~\ref{tab:scalar-baseline-predictions}. The cost gap is the true-family cost minus the predicted-family cost. Costs are shown to six decimal places; ranks and gaps are computed before rounding.}\label{tab:scalar-baseline-errors}\\
\toprule
Model & Predicted family: cost (rank) & True family: cost (rank) & Cost gap \\
\midrule
\endfirsthead
\multicolumn{4}{l}{\tablename\ \thetable\ (continued)}\\
\toprule
Model & Predicted family: cost (rank) & True family: cost (rank) & Cost gap \\
\midrule
\endhead
\bottomrule
\endfoot
pythia-70m & Gemma: 0.670626 (1) & Pythia: 1.077414 (2) & 0.406788 \\
Qwen2.5-3B-Instruct & SmolLM2: 0.570964 (1) & Qwen: 0.571448 (2) & 0.000484 \\
pythia-12b & Qwen: 0.782880 (1) & Pythia: 1.581571 (5) & 0.798691 \\
Qwen2.5-14B & DeepSeek: 0.499788 (1) & Qwen: 0.791559 (2) & 0.291771 \\
Qwen2.5-14B-Instruct & DeepSeek: 0.490104 (1) & Qwen: 0.745976 (2) & 0.255872 \\
gemma-2-27b & Pythia: 1.356057 (1) & Gemma: 1.401193 (3) & 0.045136 \\
DeepSeek-R1-Distill-Qwen-14B & DeepSeek: 0.479792 (1) & Qwen: 0.811170 (2) & 0.331378 \\
\end{longtable}
\endgroup

\subsection{REEF Adaptation and Comparison}
\label{app:reef-comparison}

We applied the representation comparison in REEF \citep{zhang2025reef} to family classification using the same 23-model reference bank and 30 unseen models. All models received the same ordered set of 100 prompts. We extracted the decoder block output at the final input token of each prompt, before the final model normalization. The prompt-only protocol used default special tokens without chat templates, generation, padding, or truncation.

\paragraph{Layer selection and similarity.} Taking zero-based layer 18 in the official implementation's 32-layer model as the reference, we selected block \(\lfloor18(L-1)/31+1/2\rfloor\) for a model with \(L\) layers. Let \(Z_q\) and \(Z_r\) denote the query and reference representations after feature-wise centering and scaling by the sample standard deviation across prompts. Their linear centered kernel alignment (CKA) is

\[
s_{\mathrm{REEF}}(q,r)
=\frac{\|Z_q^\top Z_r\|_F^2}
{\|Z_q^\top Z_q\|_F\,\|Z_r^\top Z_r\|_F}.
\]

\paragraph{Family assignment.} For the reference set \(\mathcal{R}_f\) of family \(f\), we used the mean pairwise similarity \(\frac{1}{|\mathcal{R}_f|}\sum_{r\in\mathcal{R}_f}s_{\mathrm{REEF}}(q,r)\) as the family score and predicted the highest-scoring family. Representation similarity follows REEF, with relative-depth selection and family aggregation specified for this evaluation.

\begingroup
\setlength{\tabcolsep}{3pt}
\setlength{\LTcapwidth}{\linewidth}
\begin{longtable}{@{}>{\raggedright\arraybackslash}p{0.43\dimexpr\linewidth-6\tabcolsep\relax}>{\raggedright\arraybackslash}p{0.16\dimexpr\linewidth-6\tabcolsep\relax}>{\raggedright\arraybackslash}p{0.205\dimexpr\linewidth-6\tabcolsep\relax}>{\raggedright\arraybackslash}p{0.205\dimexpr\linewidth-6\tabcolsep\relax}@{}}
\caption{REEF and MAGE classification results for 30 unseen models using the same 23 reference models and 100 prompts. REEF uses the primary relative-depth layer and mean within-family CKA defined above. Model names omit the repository organization. Incorrect prediction cells are shaded light red and marked with a dagger (\(\dagger\)).}\label{tab:reef-model-results}\\
\toprule
Model & True family & REEF prediction & MAGE prediction \\
\midrule
\endfirsthead
\multicolumn{4}{l}{\tablename\ \thetable\ (continued)}\\
\toprule
Model & True family & REEF prediction & MAGE prediction \\
\midrule
\endhead
\midrule
\multicolumn{4}{r}{Continued on next page}\\
\endfoot
\bottomrule
\endlastfoot
\nolinkurl{SmolLM2-135M} & SmolLM2 & SmolLM2 & SmolLM2 \\
\nolinkurl{SmolLM2-135M-Instruct} & SmolLM2 & SmolLM2 & SmolLM2 \\
\nolinkurl{pythia-70m} & Pythia & Pythia & \cellcolor{mageErrorRow}Gemma \(\dagger\) \\
\nolinkurl{pythia-160m} & Pythia & Pythia & Pythia \\
\nolinkurl{Qwen2.5-3B} & Qwen & Qwen & Qwen \\
\nolinkurl{Qwen2.5-3B-Instruct} & Qwen & Qwen & \cellcolor{mageErrorRow}SmolLM2 \(\dagger\) \\
\nolinkurl{gemma-3-4b-pt} & Gemma & \cellcolor{mageErrorRow}Llama \(\dagger\) & Gemma \\
\nolinkurl{gemma-3-4b-it} & Gemma & Gemma & Gemma \\
\nolinkurl{Qwen2.5-7B} & Qwen & Qwen & Qwen \\
\nolinkurl{Qwen2.5-7B-Instruct} & Qwen & Qwen & Qwen \\
\nolinkurl{Qwen2.5-Math-7B} & Qwen & Qwen & Qwen \\
\nolinkurl{Qwen2.5-Math-7B-Instruct} & Qwen & Qwen & Qwen \\
\nolinkurl{pythia-6.9b} & Pythia & \cellcolor{mageErrorRow}SmolLM2 \(\dagger\) & Pythia \\
\nolinkurl{Llama-3.1-8B} & Llama & Llama & Llama \\
\nolinkurl{Llama-3.1-8B-Instruct} & Llama & Llama & Llama \\
\nolinkurl{Meta-Llama-3-8B} & Llama & Llama & Llama \\
\nolinkurl{Meta-Llama-3-8B-Instruct} & Llama & Llama & Llama \\
\nolinkurl{gemma-2-9b} & Gemma & \cellcolor{mageErrorRow}Llama \(\dagger\) & Gemma \\
\nolinkurl{gemma-2-9b-it} & Gemma & Gemma & Gemma \\
\nolinkurl{pythia-12b} & Pythia & Pythia & \cellcolor{mageErrorRow}Qwen \(\dagger\) \\
\nolinkurl{gemma-3-12b-pt} & Gemma & \cellcolor{mageErrorRow}SmolLM2 \(\dagger\) & Gemma \\
\nolinkurl{gemma-3-12b-it} & Gemma & Gemma & Gemma \\
\nolinkurl{Qwen2.5-14B} & Qwen & Qwen & \cellcolor{mageErrorRow}DeepSeek \(\dagger\) \\
\nolinkurl{Qwen2.5-14B-Instruct} & Qwen & Qwen & \cellcolor{mageErrorRow}DeepSeek \(\dagger\) \\
\nolinkurl{gemma-2-27b} & Gemma & \cellcolor{mageErrorRow}Llama \(\dagger\) & \cellcolor{mageErrorRow}Pythia \(\dagger\) \\
\nolinkurl{gemma-2-27b-it} & Gemma & Gemma & Gemma \\
\nolinkurl{gemma-3-27b-pt} & Gemma & \cellcolor{mageErrorRow}SmolLM2 \(\dagger\) & Gemma \\
\nolinkurl{gemma-3-27b-it} & Gemma & Gemma & Gemma \\
\nolinkurl{Qwen2.5-32B} & Qwen & Qwen & Qwen \\
\nolinkurl{Qwen2.5-32B-Instruct} & Qwen & Qwen & Qwen \\
Correct / Total & --- & 24/30 & 24/30 \\
\end{longtable}
\endgroup

At the matched 100-prompt budget, both MAGE and the primary REEF condition obtained 24/30. They correctly classified 19 models in common, five models were correct only for each method, and one was incorrect for both. REEF obtained 10/10 on Qwen and 5/10 on Gemma, compared with 7/10 and 9/10 for MAGE. Thus, the same overall accuracy accompanied different model-level predictions.

\subsection{HuRef-ICS Adaptation and Comparison}
\label{app:huref-comparison}

We used the invariant-term cosine similarity (ICS) of HuRef \citep{zeng2024huref} as the model-pair score and aggregated these scores by family within the same 23-model bank. HuRef compares base and derivative models through parameter-derived invariant terms. This evaluation applies its ICS component to model-family classification across model sizes and generations.

\paragraph{Token selection.} We applied the official document filter to all 41 shards of the 20220301.en Wikipedia corpus and counted tokens with each checkpoint's tokenizer without adding special tokens. Observed tokens were sorted in descending order of frequency and token ID; after the official exclusion rules, the final 4,096 tokens were selected. Their embedding rows formed \(E\in\mathbb{R}^{4096\times C}\). Across tokenizers, row and column positions were matched by frequency rank.

\paragraph{Invariant terms.} We formed three invariant-term matrices, QK, VO, and MLP, at each of the final two decoder layers, yielding six matrices. With the projection orientations used in this paper, the QK term is \(EW_Q^\top W_KE^\top\), and the VO term is \(EW_V^\top W_O^\top E^\top\). For a gated MLP with weights \(W_{\mathrm{gate}},W_{\mathrm{up}},W_{\mathrm{down}}\), its term is \(E(W_{\mathrm{gate}}^\top\odot W_{\mathrm{up}}^\top)W_{\mathrm{down}}^\top E^\top\), where \(\odot\) denotes elementwise multiplication. For Pythia's non-gated MLP, we use \(EW_{\mathrm{up}}^\top W_{\mathrm{down}}^\top E^\top\). These are full-layer projection weights, with GQA K/V heads expanded to their corresponding query-head groups. The same feature construction accommodates NeoX fused-QKV projections and Gemma text decoders.

\paragraph{Similarity and family assignment.} Let \(U_c\) be the invariant-term matrix \(B_c\) after subtracting its elementwise mean and dividing by its Frobenius norm. The six-channel ICS is

\[
s_{\mathrm{HuRef}}(q,r)=\frac{1}{6}\sum_{c=1}^{6}
\langle U_c(q),U_c(r)\rangle_F.
\]

This is equivalent to the official ICS, which standardizes the six equally sized channels and computes cosine similarity after concatenation. Our primary condition uses the mean query--reference ICS within each family and selects the family with the highest mean score. Feature construction uses model weights and corpus token frequencies without model forward passes.

\begingroup
\setlength{\tabcolsep}{3pt}
\setlength{\LTcapwidth}{\linewidth}
\begin{longtable}{@{}>{\raggedright\arraybackslash}p{0.43\dimexpr\linewidth-6\tabcolsep\relax}>{\raggedright\arraybackslash}p{0.16\dimexpr\linewidth-6\tabcolsep\relax}>{\raggedright\arraybackslash}p{0.205\dimexpr\linewidth-6\tabcolsep\relax}>{\raggedright\arraybackslash}p{0.205\dimexpr\linewidth-6\tabcolsep\relax}@{}}
\caption{HuRef-ICS and MAGE classification results using the same 23 reference models and 30 unseen models. HuRef-ICS uses the primary family-mean condition with token frequencies from the full Wikipedia corpus and model weights; MAGE uses 100 prompts. Model names omit the repository organization. Incorrect prediction cells are shaded light red and marked with a dagger (\(\dagger\)).}\label{tab:huref-model-results}\\
\toprule
Model & True family & HuRef-ICS prediction & MAGE prediction \\
\midrule
\endfirsthead
\multicolumn{4}{l}{\tablename\ \thetable\ (continued)}\\
\toprule
Model & True family & HuRef-ICS prediction & MAGE prediction \\
\midrule
\endhead
\midrule
\multicolumn{4}{r}{Continued on next page}\\
\endfoot
\bottomrule
\endlastfoot
\nolinkurl{SmolLM2-135M} & SmolLM2 & SmolLM2 & SmolLM2 \\
\nolinkurl{SmolLM2-135M-Instruct} & SmolLM2 & SmolLM2 & SmolLM2 \\
\nolinkurl{pythia-70m} & Pythia & Pythia & \cellcolor{mageErrorRow}Gemma \(\dagger\) \\
\nolinkurl{pythia-160m} & Pythia & Pythia & Pythia \\
\nolinkurl{Qwen2.5-3B} & Qwen & Qwen & Qwen \\
\nolinkurl{Qwen2.5-3B-Instruct} & Qwen & Qwen & \cellcolor{mageErrorRow}SmolLM2 \(\dagger\) \\
\nolinkurl{gemma-3-4b-pt} & Gemma & Gemma & Gemma \\
\nolinkurl{gemma-3-4b-it} & Gemma & Gemma & Gemma \\
\nolinkurl{Qwen2.5-7B} & Qwen & \cellcolor{mageErrorRow}Llama \(\dagger\) & Qwen \\
\nolinkurl{Qwen2.5-7B-Instruct} & Qwen & \cellcolor{mageErrorRow}Llama \(\dagger\) & Qwen \\
\nolinkurl{Qwen2.5-Math-7B} & Qwen & Qwen & Qwen \\
\nolinkurl{Qwen2.5-Math-7B-Instruct} & Qwen & \cellcolor{mageErrorRow}Llama \(\dagger\) & Qwen \\
\nolinkurl{pythia-6.9b} & Pythia & Pythia & Pythia \\
\nolinkurl{Llama-3.1-8B} & Llama & Llama & Llama \\
\nolinkurl{Llama-3.1-8B-Instruct} & Llama & Llama & Llama \\
\nolinkurl{Meta-Llama-3-8B} & Llama & Llama & Llama \\
\nolinkurl{Meta-Llama-3-8B-Instruct} & Llama & Llama & Llama \\
\nolinkurl{gemma-2-9b} & Gemma & Gemma & Gemma \\
\nolinkurl{gemma-2-9b-it} & Gemma & Gemma & Gemma \\
\nolinkurl{pythia-12b} & Pythia & Pythia & \cellcolor{mageErrorRow}Qwen \(\dagger\) \\
\nolinkurl{gemma-3-12b-pt} & Gemma & Gemma & Gemma \\
\nolinkurl{gemma-3-12b-it} & Gemma & Gemma & Gemma \\
\nolinkurl{Qwen2.5-14B} & Qwen & \cellcolor{mageErrorRow}Llama \(\dagger\) & \cellcolor{mageErrorRow}DeepSeek \(\dagger\) \\
\nolinkurl{Qwen2.5-14B-Instruct} & Qwen & \cellcolor{mageErrorRow}Llama \(\dagger\) & \cellcolor{mageErrorRow}DeepSeek \(\dagger\) \\
\nolinkurl{gemma-2-27b} & Gemma & \cellcolor{mageErrorRow}Qwen \(\dagger\) & \cellcolor{mageErrorRow}Pythia \(\dagger\) \\
\nolinkurl{gemma-2-27b-it} & Gemma & \cellcolor{mageErrorRow}Qwen \(\dagger\) & Gemma \\
\nolinkurl{gemma-3-27b-pt} & Gemma & Gemma & Gemma \\
\nolinkurl{gemma-3-27b-it} & Gemma & Gemma & Gemma \\
\nolinkurl{Qwen2.5-32B} & Qwen & \cellcolor{mageErrorRow}DeepSeek \(\dagger\) & Qwen \\
\nolinkurl{Qwen2.5-32B-Instruct} & Qwen & \cellcolor{mageErrorRow}DeepSeek \(\dagger\) & Qwen \\
Correct / Total & --- & 21/30 & 24/30 \\
\end{longtable}
\endgroup

The primary family-mean HuRef-ICS condition obtained 21/30, and MAGE with 100 prompts obtained 24/30. Primary family-wise results were 4/4 for Llama, 3/10 for Qwen, 8/10 for Gemma, 2/2 for SmolLM2, and 4/4 for Pythia. Compared with MAGE-100, both methods correctly classified 18 models, three were correct only for HuRef-ICS, six only for MAGE, and three were incorrect for both. These results show the methods' classification performance and different error distributions on the same family-classification task.

\subsection{Weight-Only and Separate-Projection Controls}
\label{app:weight-only}

To assess the family-identifying information in static projection statistics, we constructed layerwise Frobenius-norm profiles for the same 23 reference models and 30 ordinary unseen models. We also apply the primary OV-norm control to attribution of four DeepSeek distilled models to their documented base families. Let \(H_l\) denote the number of query heads at layer \(l\), and use \(M^{(l,h)}=W_O^{(l,h)}W_V^{(l,g(h))}\) from Section~\ref{sec:mage}. We define the primary OV-norm control and the separate-projection controls as

\[
u_l^{\mathrm{OV}}=\frac{1}{H_l}\sum_h\|M^{(l,h)}\|_F,\qquad
u_l^{\mathrm{WV}}=\frac{1}{H_l}\sum_h\|W_V^{(l,g(h))}\|_F,\qquad
u_l^{\mathrm{WO}}=\frac{1}{H_l}\sum_h\|W_O^{(l,h)}\|_F.
\]

The secondary squared-norm control is \(u_l^{\mathrm{OV}^2}=H_l^{-1}\sum_h\|M^{(l,h)}\|_F^2\). For GQA, each query head contributes its corresponding value head to the average. Checkpoint weights were rounded to FP16, with norms accumulated in FP64. Each static profile has one channel and requires no model forward passes or prompts.

\paragraph{Classification protocol.} We used the 64-point relative-depth interpolation, channel-wise z-score normalization, equal-model family averaging, \(1/\sqrt{64K}\) scaling, window-3 DTW, and minimum-cost decision rule in Appendix~\ref{app:classifier}. Static controls use \(K=1\), and MAGE uses \(K=3\). We report MAGE with 100 prompts and with the original 1,000-prompt budget.

\begingroup
\setlength{\tabcolsep}{3pt}
\setlength{\LTcapwidth}{\linewidth}
\begin{longtable}{@{}>{\raggedright\arraybackslash}p{0.26\dimexpr\linewidth-4\tabcolsep\relax}>{\raggedright\arraybackslash}p{0.48\dimexpr\linewidth-4\tabcolsep\relax}>{\raggedright\arraybackslash}p{0.26\dimexpr\linewidth-4\tabcolsep\relax}@{}}
\caption{Static projection controls and MAGE on the same reference bank and 30 queries.}\label{tab:weight-only-summary}\\
\toprule
Method & Input & Correct / Evaluated \\
\midrule
\endfirsthead
\multicolumn{3}{l}{\tablename\ \thetable\ (continued)}\\
\toprule
Method & Input & Correct / Evaluated \\
\midrule
\endhead
\midrule
\multicolumn{3}{r}{Continued on next page}\\
\endfoot
\bottomrule
\endlastfoot
OV norm & Projection weights & 25/30 \\
OV squared norm & Projection weights & 23/30 \\
WV norm & Projection weights & 22/30 \\
WO norm & Projection weights & 20/30 \\
MAGE-100 & 100 prompts & 24/30 \\
MAGE-1000 & 1,000 prompts & 25/30 \\
\end{longtable}
\endgroup

\begingroup
\setlength{\tabcolsep}{3pt}
\setlength{\LTcapwidth}{\linewidth}
\begin{longtable}{@{}>{\raggedright\arraybackslash}p{0.37\dimexpr\linewidth-14\tabcolsep\relax}>{\raggedright\arraybackslash}p{0.07\dimexpr\linewidth-14\tabcolsep\relax}>{\raggedright\arraybackslash}p{0.08\dimexpr\linewidth-14\tabcolsep\relax}>{\raggedright\arraybackslash}p{0.08\dimexpr\linewidth-14\tabcolsep\relax}>{\raggedright\arraybackslash}p{0.08\dimexpr\linewidth-14\tabcolsep\relax}>{\raggedright\arraybackslash}p{0.08\dimexpr\linewidth-14\tabcolsep\relax}>{\raggedright\arraybackslash}p{0.12\dimexpr\linewidth-14\tabcolsep\relax}>{\raggedright\arraybackslash}p{0.12\dimexpr\linewidth-14\tabcolsep\relax}@{}}
\caption{Full predictions for the static controls and MAGE. \(\mathrm{OV}^2\) denotes the secondary mean squared head norm. Family abbreviations are L=Llama, Q=Qwen, G=Gemma, S=SmolLM2, P=Pythia, and D=DeepSeek; \(\dagger\) marks errors.}\label{tab:weight-only-model-results}\\
\toprule
Model & True & OV & \(\mathrm{OV}^2\) & WV & WO & M100 & M1000 \\
\midrule
\endfirsthead
\multicolumn{8}{l}{\tablename\ \thetable\ (continued)}\\
\toprule
Model & True & OV & \(\mathrm{OV}^2\) & WV & WO & M100 & M1000 \\
\midrule
\endhead
\midrule
\multicolumn{8}{r}{Continued on next page}\\
\endfoot
\bottomrule
\endlastfoot
\nolinkurl{SmolLM2-135M} & S & S & S & S & S & S & S \\
\nolinkurl{SmolLM2-135M-Instruct} & S & S & S & S & S & S & S \\
\nolinkurl{pythia-70m} & P & P & P & \cellcolor{mageErrorRow}G \(\dagger\) & P & \cellcolor{mageErrorRow}G \(\dagger\) & \cellcolor{mageErrorRow}G \(\dagger\) \\
\nolinkurl{pythia-160m} & P & \cellcolor{mageErrorRow}G \(\dagger\) & \cellcolor{mageErrorRow}G \(\dagger\) & \cellcolor{mageErrorRow}G \(\dagger\) & \cellcolor{mageErrorRow}G \(\dagger\) & P & P \\
\nolinkurl{Qwen2.5-3B} & Q & Q & \cellcolor{mageErrorRow}L \(\dagger\) & Q & Q & Q & Q \\
\nolinkurl{Qwen2.5-3B-Instruct} & Q & Q & \cellcolor{mageErrorRow}L \(\dagger\) & Q & Q & \cellcolor{mageErrorRow}S \(\dagger\) & Q \\
\nolinkurl{gemma-3-4b-pt} & G & G & G & G & G & G & G \\
\nolinkurl{gemma-3-4b-it} & G & G & G & G & G & G & G \\
\nolinkurl{Qwen2.5-7B} & Q & Q & Q & Q & Q & Q & Q \\
\nolinkurl{Qwen2.5-7B-Instruct} & Q & Q & Q & Q & Q & Q & Q \\
\nolinkurl{Qwen2.5-Math-7B} & Q & \cellcolor{mageErrorRow}S \(\dagger\) & \cellcolor{mageErrorRow}L \(\dagger\) & \cellcolor{mageErrorRow}S \(\dagger\) & \cellcolor{mageErrorRow}S \(\dagger\) & Q & Q \\
\nolinkurl{Qwen2.5-Math-7B-Instruct} & Q & \cellcolor{mageErrorRow}S \(\dagger\) & \cellcolor{mageErrorRow}L \(\dagger\) & Q & \cellcolor{mageErrorRow}S \(\dagger\) & Q & Q \\
\nolinkurl{pythia-6.9b} & P & P & P & P & P & P & P \\
\nolinkurl{Llama-3.1-8B} & L & L & L & L & L & L & L \\
\nolinkurl{Llama-3.1-8B-Instruct} & L & L & L & L & L & L & L \\
\nolinkurl{Meta-Llama-3-8B} & L & L & L & L & L & L & L \\
\nolinkurl{Meta-Llama-3-8B-Instruct} & L & L & L & L & L & L & L \\
\nolinkurl{gemma-2-9b} & G & \cellcolor{mageErrorRow}D \(\dagger\) & \cellcolor{mageErrorRow}P \(\dagger\) & \cellcolor{mageErrorRow}P \(\dagger\) & \cellcolor{mageErrorRow}D \(\dagger\) & G & G \\
\nolinkurl{gemma-2-9b-it} & G & \cellcolor{mageErrorRow}D \(\dagger\) & \cellcolor{mageErrorRow}D \(\dagger\) & \cellcolor{mageErrorRow}P \(\dagger\) & \cellcolor{mageErrorRow}D \(\dagger\) & G & G \\
\nolinkurl{pythia-12b} & P & P & P & \cellcolor{mageErrorRow}G \(\dagger\) & P & \cellcolor{mageErrorRow}Q \(\dagger\) & \cellcolor{mageErrorRow}Q \(\dagger\) \\
\nolinkurl{gemma-3-12b-pt} & G & G & G & G & G & G & G \\
\nolinkurl{gemma-3-12b-it} & G & G & G & G & G & G & G \\
\nolinkurl{Qwen2.5-14B} & Q & Q & Q & Q & \cellcolor{mageErrorRow}S \(\dagger\) & \cellcolor{mageErrorRow}D \(\dagger\) & \cellcolor{mageErrorRow}D \(\dagger\) \\
\nolinkurl{Qwen2.5-14B-Instruct} & Q & Q & Q & Q & \cellcolor{mageErrorRow}S \(\dagger\) & \cellcolor{mageErrorRow}D \(\dagger\) & \cellcolor{mageErrorRow}D \(\dagger\) \\
\nolinkurl{gemma-2-27b} & G & G & G & G & \cellcolor{mageErrorRow}P \(\dagger\) & \cellcolor{mageErrorRow}P \(\dagger\) & \cellcolor{mageErrorRow}P \(\dagger\) \\
\nolinkurl{gemma-2-27b-it} & G & G & G & G & G & G & G \\
\nolinkurl{gemma-3-27b-pt} & G & G & G & G & G & G & G \\
\nolinkurl{gemma-3-27b-it} & G & G & G & G & G & G & G \\
\nolinkurl{Qwen2.5-32B} & Q & Q & Q & \cellcolor{mageErrorRow}S \(\dagger\) & \cellcolor{mageErrorRow}S \(\dagger\) & Q & Q \\
\nolinkurl{Qwen2.5-32B-Instruct} & Q & Q & Q & \cellcolor{mageErrorRow}S \(\dagger\) & \cellcolor{mageErrorRow}S \(\dagger\) & Q & Q \\
\end{longtable}
\endgroup

OV norm and MAGE-1000 both obtained 25/30. They correctly classified 20 models in common, and five models were correct only for each method. WV norm and WO norm obtained 22/30 and 20/30, respectively. These results show that static projection statistics also carry family-identifying information. At the same overall accuracy, OV norm and MAGE-1000 correctly identify different sets of models, reflecting differences in their model-level family predictions. On distilled models, both methods obtained 3/4 with errors on different models. MAGE using 100 prompts retained these four predictions. Table~\ref{tab:scalar-baseline-predictions} and the accompanying discussion in Appendix~\ref{app:scalar-baseline-results} provide this comparison and the exact-source-reference exclusion condition.

\section{Exploratory Open-Set Analysis}
\label{app:open-set}

We examine whether DTW costs can support rejection of queries whose family is absent from the reference bank. This exploratory analysis uses the existing 1,000-prompt profiles of the 23 reference models and 30 unseen models. Each fold removes all references from one of Llama, Qwen, Gemma, SmolLM2, or Pythia. Queries from the removed family are treated as unknown and the remaining queries as known, with the same 30 queries evaluated in all five folds. These five families constitute the query set, while DeepSeek contributes reference models. Profile preprocessing, the three-metric combination, family representatives, and the DTW window follow Appendix~\ref{app:classifier}.

\paragraph{Rejection scores.} Let \(\mathcal{F}_{-g}\) denote the retained families and \(d_f(Q)=\mathcal{D}_{\mathrm{DTW}}(Q,C_f)\) the cost between query profile \(Q\) and family representative \(C_f\). The predicted family \(\hat f\) minimizes this cost. The raw score is \(d_{\hat f}(Q)\). To account for family-dependent distance scales, we compute the median leave-one-model-out cost within each retained family:
\[
r_f=\operatorname{median}_{m\in\mathcal{M}_f}
\mathcal{D}_{\mathrm{DTW}}(Q_m,C_{f,-m}),\qquad
s_{\mathrm{raw}}(Q)=d_{\hat f}(Q),\qquad
s_{\mathrm{scaled}}(Q)=\frac{d_{\hat f}(Q)}{r_{\hat f}}.
\]
Here, \(C_{f,-m}\) is the mean profile of the same-family references excluding model \(m\). Each \(r_f\) is computed solely from references retained in that fold. Both scores use the same family prediction, accepting it when the score is at most the threshold and rejecting the query as unknown otherwise.

\paragraph{Evaluation.} We summarize separation over the threshold range using AUROC and AUOSCR, two open-set evaluation measures discussed by \citet{cruz2025operational}. AUROC treats unknown queries as positive. AUOSCR is the area under the curve of the known-query correct classification rate (CCR) against the unknown false-acceptance rate; CCR is the number of correctly classified and accepted known queries divided by all known queries. We sweep all distinct score breakpoints, including full acceptance and rejection, and integrate the grouped-score curves with the trapezoidal rule. Macro averages give equal weight to the five folds.

\begingroup
\setlength{\LTcapwidth}{\linewidth}
\begin{longtable}{@{}lrrrrr@{}}
\caption{Open-set discrimination using raw DTW and family-scaled scores under leave-one-family-out evaluation. Unknown is the number of models from the held-out family among the 30 queries in each fold. Higher AUROC and AUOSCR are better. Macro average gives equal weight to the five family folds.}\label{tab:open-set-family-comparison}\\
\toprule
Held-out family & Unknown & \multicolumn{2}{c}{AUROC} & \multicolumn{2}{c}{AUOSCR} \\
\cmidrule(lr){3-4}\cmidrule(l){5-6}
 & & Raw & Scaled & Raw & Scaled \\
\midrule
\endfirsthead
\toprule
Held-out family & Unknown & \multicolumn{2}{c}{AUROC} & \multicolumn{2}{c}{AUOSCR} \\
\cmidrule(lr){3-4}\cmidrule(l){5-6}
 & & Raw & Scaled & Raw & Scaled \\
\midrule
\endhead
\bottomrule
\endfoot
\bottomrule
\endlastfoot
Llama & 4 & 0.3269 & 0.9519 & 0.2692 & 0.8077 \\
Qwen & 10 & 0.5350 & 0.9900 & 0.5150 & 0.8500 \\
Gemma & 10 & 0.9900 & 0.4850 & 0.8400 & 0.4750 \\
SmolLM2 & 2 & 0.4464 & 1.0000 & 0.3750 & 0.8214 \\
Pythia & 4 & 0.7788 & 0.4423 & 0.7019 & 0.4423 \\
\midrule
Macro average & --- & 0.6154 & 0.7738 & 0.5402 & 0.6793 \\
\end{longtable}
\endgroup

Table~\ref{tab:open-set-family-comparison} shows substantial variation in raw-DTW discrimination across families. Family scaling raises macro AUROC from 0.6154 to 0.7738 and macro AUOSCR from 0.5402 to 0.6793. Both measures improve for Llama, Qwen, and SmolLM2 and decrease for Gemma and Pythia. This family-dependent trade-off highlights the need to calibrate distance scales and balance known-family classification with unknown-family rejection when establishing a common rejection threshold.

\end{document}